\documentclass[twoside,british,3p,11pt]{elsarticle}
\usepackage[T1]{fontenc}
\usepackage[utf8]{inputenc}
\usepackage{babel}

\usepackage{amsmath}    % Core math environments and commands (e.g., \text)
\usepackage{amssymb}    % Extra math symbols (e.g., \mathbb, \mathfrak)
\usepackage{amsthm}     % Theorem/Proof environments
\usepackage{algorithm}  % Algorithm environment
\usepackage{algorithmic} % Algorithmic command styles
\usepackage{esvect}     % Fancy vector notation (e.g., \vv)
\usepackage{bbding}     % Symbols like \Checkmark, \XSolidBrush
\usepackage{units}      % Correct spacing for units (e.g., \unit{10}{m})
\usepackage{textcomp}   % Additional text symbols (e.g., \textdegree)
\usepackage{bm}         % Bold math symbols, including Greek letters
\usepackage[table,xcdraw]{xcolor}

\usepackage{graphicx}   % Graphics inclusion
\DeclareGraphicsExtensions{.pdf,.jpeg,.png,.eps} % file extensions
\usepackage{longtable}  % Tables spanning multiple pages 
\usepackage{booktabs}   % Professional-looking horizontal rules
\usepackage{multirow}   % Spanning cells across multiple rows
\usepackage{array}      % Enhancing array and tabular environments
\usepackage{tabularx}   % Fixed-width table columns
\usepackage{dcolumn}    % Aligning table columns on decimal points
\usepackage{threeparttable} % Notes below a table
\usepackage{pbox}       % Breaks inside table cells
\usepackage{makecell}   % Line breaks and padding in table cells
\usepackage{setspace}   % Used later for \doublespacing
\usepackage{subcaption}

\newcolumntype{C}[1]{>{\centering\arraybackslash}p{#1}}
\usepackage{placeins}

\usepackage{multicol}   % Multi-column text
\usepackage{rotating}   
\usepackage{lscape}     
\usepackage{pdflscape}  
\usepackage{pagecolor}  % To change the background color of a page
\usepackage{pdfcolmk}   % Related to color marking in PDFs
\usepackage{adjustbox}

\usepackage{csquotes}   % Context sensitive (for better quotation marks)
\PassOptionsToPackage{normalem}{ulem}
\usepackage{ulem}       % Underlining/striking out 
\usepackage{blindtext}  % Placeholder text utility
\usepackage{enumitem}   % Customizing lists (itemize, enumerate)
\usepackage{natbib}     % Citation management

\usepackage{hyperref}   % Hyperlinks 
\hypersetup{
    colorlinks=true,
    linkcolor=blue,
    filecolor=magenta,
    urlcolor=cyan,
    pdfborderstyle={/S/U}
}
\bibpunct{(}{)}{;}{a}{,}{,} % Natbib configuration

\usepackage{caption}    % Customizing captions
\usepackage{subcaption} % Sub-figures and sub-tables
\usepackage{tikz}       % Graphics package
\usetikzlibrary{shapes,arrows,positioning,fit,backgrounds,shadows}


\theoremstyle{definition}

\journal{European Journal of Operational Research}
\begin{document}

\begin{frontmatter}

\title{Post-hoc Pareto selection of trees for fairness-aware random forests}

\author[1]{Guilherme Dean Pelegrina}
\ead{guipelegrina@gmail.com}

\author[2]{Edward Abel}
\ead{abel@sdu.dk}

\author[3]{Sajid Siraj\corref{cor1}}
\ead{s.siraj@leeds.ac.uk}

\cortext[cor1]{Corresponding author}

\affiliation[1]{organization={Mackenzie Presbyterian University},
            city={S\~{a}o Paulo},
            country={Brazil}}

\affiliation[2]{organization={University of Southern Denmark},
            city={Odense},
            country={Denmark}}

\affiliation[3]{organization={Leeds University Business School, University of Leeds},
            city={Leeds},
            postcode={LS2 9JT},
            country={United Kingdom}}

\begin{abstract}
Random forests support decisions about people, where accuracy must be balanced against fairness between groups. The right fairness measure, and how much accuracy to give up, often become clear only after seeing the options, but most fairness methods fix these choices in advance and give one model for each choice. FairFront treats the trees of a trained forest as candidate models: it scores each tree on accuracy and on a group fairness measure chosen by the decision maker, sorts the trees into Pareto fronts and builds smaller forests from the first fronts. One training run gives a set of forests to choose from, for any group fairness measure, for 1\% to 7\% extra computing time. Group thresholds need the sensitive attribute at prediction time, and reweighing and the reductions approach need a new training run; FairFront needs neither. We tested it on five datasets and seven measures, with 150 train-test splits per dataset. The selected forests were fairer on average than random subsets of the same size in 32 of 35 dataset-measure combinations, significantly in eight, so the choice of trees matters and not only their number. On Adult and LSAC, the first front reduced several violations by 10\% to 33\% at a cost of 0.2 to 0.6 accuracy points, and in the main analysis no selected forest was significantly less fair than the full forest on the targeted measure. Gains were largest where the fairness scores of single trees carried over to new data, which can be checked beforehand.
\end{abstract}


\end{frontmatter}

\section{Introduction\label{sec:intro}}

Machine learning classifiers increasingly support decision-making in
high-impact domains such as criminal justice, credit scoring, lending,
and education. Although predictive performance remains a central
criterion in these applications, the decisions generated by these
models may affect demographic groups differently. Algorithmic fairness
has therefore become an important consideration in the design and
deployment of classification systems \citep{Mehrabi2022ALearning, Pessach2022ALearning}. However, fairness is not a single, universally accepted property, since different measures capture different aspects of how groups are treated, and improving fairness may involve a trade-off with predictive performance \citep{Kleinberg2017InherentScores}. The choice of a classification model is therefore also a multi-objective decision problem, in which the relative importance of performance and fairness depends on the application.

Random forests \citep{Breiman2001RandomForests} are widely used classification methods
because they combine multiple decision trees to achieve robust
predictive performance. Their training, however, does not explicitly account for group fairness. The trees of a forest differ in accuracy and in how they treat the groups, but all of them vote in the final prediction, so trees can instead be selected by how well they balance predictive performance and fairness. From a multi-objective
perspective, Pareto dominance provides a natural basis for this
selection, distinguishing solutions for which no alternative performs
at least as well on both objectives and strictly better on one.

Existing approaches change the training procedure, correct the predictions of a trained model, or train many models to explore the trade-off (Section~\ref{sec:background}). They can require changes to the learning algorithm, a new training run for each balance, or a commitment to one fairness measure. Methods that build ensembles from Pareto-optimal models show that combining models can give good trade-offs, but each candidate model must first be trained or optimised. A trained random forest already contains many models, so its trees can serve as the candidates, without training any tree again.

For many prediction tasks several models reach similar accuracy but treat groups of people differently \citep{Black2022ModelSolutions}, so a decision maker has a reason to look for a fairer one, usually by training or optimising further models. For a random forest this raises two questions: can fairer forests with similar accuracy be found among the trees of a forest that is already trained, and when do they exist?

This paper proposes FairFront, a post-hoc, multi-objective framework
for selecting trees from an existing random forest based on predictive
performance and a chosen group-fairness measure. Each tree is evaluated individually, and the trees are sorted into Pareto fronts, which give subsets with different balances between performance and fairness. Two
selection strategies are investigated. The Front Strategy controls
ensemble composition through the number of Pareto fronts included,
whereas the Percentage Strategy specifies the proportion of trees to
retain and, when necessary, selects trees spread along a partially
included front by max-min distance. The selected trees are aggregated by majority vote, and the same procedure can be used with different fairness measures.

This paper makes three contributions. First, we treat a trained random forest as a source of alternative models, and propose FairFront, which finds fairer forests inside it by scoring each tree once and selecting trees by Pareto dominance. It needs no retraining, no weight between accuracy and fairness, and no sensitive attribute at prediction time. Second, we measure what this search can achieve on five datasets and seven fairness measures, with 150 train-test splits per dataset, against the full forest, random subsets of the same size, other selection rules and three established fairness methods. Fairer forests with little loss of accuracy were found for several measures on two datasets, and in the main analysis the selected forests were not significantly less fair than the full forest on the targeted measure in any case. A weighted score of the two objectives finds similar forests, so the result does not depend on one selection rule; Pareto fronts are a practical default because no weight has to be chosen. Third, we examine when such forests can be found. The gain is largest where the full forest has a violation to reduce and the fairness scores of single trees carry over to new data, and selection for one measure can make another worse.

The remainder of the paper is organised as follows. Section~\ref{sec:background} reviews
the literature on algorithmic fairness and multi-objective approaches
to model selection. Section~\ref{sec:method} presents the proposed framework and its
selection strategies. Section~\ref{sec:experiments} describes the experimental design,
datasets, and evaluation criteria. Section~\ref{sec:results} reports the experimental results, Section~\ref{sec:discussion} discusses what they mean for the requirements of Section~\ref{sec:background} and for decision makers, together with the limits of the study and directions for future work, and Section~\ref{sec:concl} concludes.

\section{Background and literature review\label{sec:background}}

\subsection{Fairness as a decision problem\label{sec:lr-decision}}

There is no single correct definition of a fair classifier. \citet{Kleinberg2017InherentScores} show that two natural conditions, calibration within groups and equal error rates across groups, cannot in general hold at the same time when the groups have different base rates. Different base rates are the normal case in lending, hiring and criminal justice. The use of a classifier in these settings therefore implies a choice about which kind of unfairness to accept and how much accuracy to give up to reduce it. Surveys of the field list many fairness measures and make clear that the choice between them depends on the application \citep{Mehrabi2022ALearning, Pessach2022ALearning}.

Operational research has long studied choices of this type, and \citet{Karsu2015InequityResearch} review how OR models balance equity against efficiency in problems such as resource allocation and facility location. A main message of their review is that the right balance depends on the context and on the people who decide, and \citet{Bertsimas2011PriceFairness} measure how much efficiency is lost when a fair allocation is required, the price of fairness. Multi-objective optimisation also tells us when the decision maker can state their preferences: before any solution is computed (a priori), after a set of solutions has been generated (a posteriori), or step by step during the search (interactive) \citep{Miettinen1998NonlinearOptimization}. For fairness, the a posteriori approach is often the most realistic. A decision maker may not be able to say in advance how much accuracy they are willing to lose, but they can usually choose once they see the options. Recent work in OR has started to treat fairness in machine learning in this way; for example, \citet{Fermanian2025MachineClassifiers} use outranking (PROMETHEE II) and stochastic multicriteria acceptability analysis to compare classifiers on accuracy and fairness together.

From this view, a fairness method should do more than return one fair model. We suggest three requirements:
\begin{enumerate}
    \item[(R1)] \textbf{A set of alternatives.} The method should give the decision maker several models along the accuracy--fairness trade-off, not a single one.
    \item[(R2)] \textbf{Cheap to change.} Preferences and rules change over time. Moving to another point on the trade-off, or to another fairness measure, should not require training a new model.
    \item[(R3)] \textbf{Any fairness measure.} Since no measure is right for every case, the method should work with whichever measure the decision maker chooses, rather than being built around one.
\end{enumerate}
In the rest of this section we review existing methods against these three requirements. We group them by what they change: the training of the model, a model after training, the number of models trained, or the members of an ensemble.

\subsection{Changing how the model is trained\label{sec:lr-training}}

Fairness methods are usually grouped by the stage at which they act: before training, by changing the data; during training, by changing the learning algorithm; or after training, by changing a model that already exists \citep{Mehrabi2022ALearning, Pessach2022ALearning}. A well known example of the first group is to repair the input features so that they carry less information about the sensitive attribute \citep{Feldman2015CertifyingImpact}. \citet{Kozodoi2022FairnessScoring} compare methods from all three groups on credit scoring data. They find that several fairness criteria can be met approximately at the same time, and that methods acting during training give a good balance between profit and fairness. For tree-based models, most work belongs to the second group.

\citet{Kamiran2010DiscriminationLearning} change the splitting rule of a decision tree. Their rule rewards splits that separate the classes but penalises splits that separate the sensitive groups, and they also change how the tree is pruned. \citet{Raff2018FairBias} add a fairness term to the way trees are grown, and apply it to both single trees and random forests; their method also handles sensitive attributes with more than two values or with continuous values. \citet{Zhang2019FAHT:Classifier} bring the same idea to Hoeffding trees for data streams, with a fair version of information gain. \citet{Zhang2021FARF:Classifier} build the first fair random forest for data streams. They use fairness-aware sampling and replace trees over time, and one parameter sets the balance between accuracy and statistical parity. \citet{Aghaei2019FairTrees} learn optimal decision trees with fairness constraints by mixed-integer optimisation. \citet{Carrizosa2021OptimizationTrees} review how mathematical optimisation is used to build classification and regression trees, including sparse optimal trees \citep{Blanquero2020SparsityTrees}. \citet{Carrizosa2025OnEnsembles} show how tree ensembles can be trained so that explainability and fairness are part of the training problem, possibly at some cost in accuracy.

These methods can reduce unfairness well, but they do not meet our requirements. Each training run gives one model at one point of the trade-off, so R1 is not met. The balance is fixed by a parameter chosen before training, such as the weight on the sensitive attribute or the parameter of \citet{Zhang2021FARF:Classifier}. To see or use a different balance, the model must be trained again, so R2 is not met either. Several of these methods are also designed around one fairness measure.

\subsection{Changing a model after training\label{sec:lr-post}}

Post-processing methods change a trained model without training it again; the best known is by \citet{Hardt2016EqualityLearning}, who choose a separate decision threshold for each group on the scores of an existing classifier, so that the result satisfies equalised odds or equal opportunity. The method works with any classifier and is cheap to run again. \citet{Kamiran2012DecisionClassification} propose two related ideas. The first, reject option classification, changes the labels of predictions that fall in a band of low confidence near the decision boundary. The second uses an ensemble of classifiers and changes the labels of cases on which the members disagree. \citet{Bagriacik2025Fairness-GuidedTrees} work inside a single trained decision tree and prune parts of it to improve fairness while keeping accuracy. Two methods modify the trees of a trained forest to reach a required level of fairness: EiFFFeL changes the labels of selected leaves \citep{Abebe2022EiFFFeL}, and FairRepair uses a constraint solver to change decision paths \citep{Zhang2022FairRepair}. FairFront, in contrast, leaves every tree as it was trained and only chooses which trees vote.

These methods meet R2 much better than those in Section~\ref{sec:lr-training}, since a change of target does not require new training. However, they correct a given model rather than choose among its members. The threshold methods only change the final output, and the methods that prune or repair trees change the trees themselves. The ensemble method of \citet{Kamiran2012DecisionClassification} comes closest to using the ensemble structure, but it still acts case by case at prediction time; the ensemble itself stays the same. None of these methods uses the fact that an ensemble is made of many models, each of which could be kept or removed. They also give one corrected model for each setting, not a set to choose from, so R1 is met only if the method is run many times, and each supports only some fairness criteria (R3).

\subsection{Training many models\label{sec:lr-pareto}}

A third line of work takes the multi-objective view of Section~\ref{sec:lr-decision} directly and produces a whole set of models along the trade-off. \citet{Valdivia2021HowFairness} use NSGA-II to search over the hyperparameters of decision trees. Each point they evaluate is a newly trained tree, and the result is a Pareto front of trees that trade accuracy against a fairness measure. Fairness-aware hyperparameter search does the same with Bayesian optimisation \citep{Perrone2021FairBayesian} or with bandit-based search \citep{Cruz2021PromotingFairness}. \citet{Wei2022TheFront} study the same front for neural networks. They show that the common approach of adding a weighted fairness penalty to the loss cannot reach the non-convex parts of the front, and they propose Chebyshev scalarisation instead. Two studies go one step further and combine the models they find. \citet{Guardieiro2023EnforcingModels} generate Pareto-optimal models with the MONISE algorithm, keep those above a validation accuracy threshold, and let them vote. \citet{Zhang2023MitigatingLearning} use multi-objective evolutionary learning to optimise accuracy and several fairness measures at once, and build ensembles from the resulting Pareto-optimal models. Outside the fairness literature, \citet{DeSantis2026Pareto-optimalClassification} obtain Pareto-optimal classification trees by solving a bi-objective mixed-integer quadratic programme that trades off two classification criteria, and combine them by majority vote into a Pareto forest, which in their experiments outperforms a standard random forest. Here too, every tree in the forest is the product of solving an optimisation problem.

This group meets R1 in full: the decision maker gets a real set of alternatives, as the a posteriori view asks, but not R2, because every point on the front is the result of its own training run or search step, so the set is costly to build, and costly to rebuild when the data or the fairness measure changes. The studies that combine models show that an ensemble built from Pareto-optimal models can be a good final model, but each of those models must first be trained or optimised.

A related line of work starts from model multiplicity: for many tasks, several models reach similar accuracy but differ in other ways, including how they treat groups of people \citep{Black2022ModelSolutions}. If a fairer model with similar accuracy exists, the decision maker has a reason to look for it. In lending this is known as the search for a less discriminatory alternative, which \citet{Gillis2024OperationalizingLending} carry out for linear classifiers with a mixed-integer programme. \citet{Dai2025BeSet} study how much unfairness can be removed by choosing among models of similar accuracy, and find that choosing deliberately for fairness does much better than taking an arbitrary model of similar accuracy. \citet{Laufer2025WhatAlgorithm} show that such a search is hard to judge without held-out data. In one experiment they retrain a random forest many times on resampled data and keep the forest with the lowest disparity on separate evaluation data. On Adult this lowered the disparity on test data without a loss of accuracy, while on German credit, where the starting disparity was very small, the change was not significant. \citet{Xin2022ExploringRashomon} enumerate the whole set of nearly optimal sparse decision trees, the Rashomon set, which also gives a set of models to choose from. These methods give the decision maker alternatives, but each alternative is trained or optimised separately. FairFront searches among the trees of one trained forest, so the alternatives need no further training, and we test on held-out data whether the gain carries over.

\subsection{Choosing the members of an ensemble\label{sec:lr-selection}}

A cheaper source of models is the ensemble itself, since training an ensemble already produces many models at once. \citet{Zhou2002EnsemblingAll} showed, in a paper titled ``many could be better than all'', that a carefully chosen subset of an ensemble can be more accurate than the full ensemble. They used a genetic algorithm to pick the subset. This result helped to establish ensemble selection, or pruning, as a research area in which the members of a trained ensemble are the candidates and the task is to choose among them. \citet{Caruana2004EnsembleSelection} add, one at a time, the model that most improves the ensemble on a validation set. \citet{MartinezMunoz2009OrderedAggregation} order the members of a bagging ensemble and keep the first ones in this order. \citet{Qian2015ParetoPruning} treat pruning as a bi-objective problem, the error of the ensemble against its size, and solve it with an evolutionary Pareto optimisation method, which gives subsets along size and error but not along fairness. These methods judge each candidate subset as a whole, which needs a search over subsets. The method we propose scores each tree once, which is much cheaper.

More recently, \citet{Bian2026ImprovingBounds} applies this idea to fairness with a single measure, discriminative risk, and derives bounds showing that combining learners can reduce unfairness. Ensembles built by bagging and by boosting are then pruned with a Pareto dominance rule (POAF) to find sub-ensembles that are both accurate and fair. This is the closest work to ours in mechanism, but it differs on two of our requirements. First, discriminative risk is the share of cases whose prediction changes when the sensitive attribute in the input is flipped, so it can only be computed for a model that uses the sensitive attribute as a feature. For a model that does not, as in our setting and in many credit decisions, it is zero for every subset, and the pruning becomes pruning for accuracy alone. The method is therefore built around one measure and one kind of model, while R3 asks for a method that works with whichever measure the decision maker needs. Second, like ensemble selection in general, it is used to find one better subset, not to give the decision maker a set of alternatives (R1). For the first reason we do not include it in the experiments, since in our setting it would select trees for accuracy only.

\subsection{The gap\label{sec:lr-gap}}

Table~\ref{tab:lr-gap} summarises the review. Methods that change training give one model per run and must be trained again for each new balance. Methods that change a model after training are cheap to change, but they act on one model and ignore the structure of an ensemble. Methods that train many models, or search among them, give a real set of alternatives, but each alternative costs a training run. Ensemble selection is cheap and uses the members of an ensemble as candidates, but so far it has been used to find one subset, and its closest use for fairness is built around a single measure.

\begin{table}[htbp]
\centering
\caption{Existing approaches against the three requirements of Section~\ref{sec:lr-decision}.}
\label{tab:lr-gap}
\small
\begin{tabularx}{\textwidth}{>{\raggedright\arraybackslash}X *{3}{>{\centering\arraybackslash}p{2.9cm}}}
\toprule
Approach & R1: set of alternatives & R2: change without new training & R3: any fairness measure \\
\midrule
Change training (Section~\ref{sec:lr-training}) & No & No & Partly \\
Change a model after training (Section~\ref{sec:lr-post}) & Partly & Yes & Partly \\
Train many models or search among them (Section~\ref{sec:lr-pareto}) & Yes & No & Partly \\
Choose ensemble members (Section~\ref{sec:lr-selection}) & No & Yes & No \\
Proposed method (Section~\ref{sec:method}) & Yes & Yes & Yes (gain varies by measure) \\
\bottomrule
\end{tabularx}
\end{table}

None of these approaches meets all three requirements, although a standard random forest already contains what is needed. It is a population of trees that are trained independently, as a side effect of normal training. Unlike the trees of a Pareto forest \citep{DeSantis2026Pareto-optimalClassification}, which are optimised one by one, these trees come at no extra cost. Each tree can be scored on accuracy and on any fairness measure at very low cost. And the trees can be combined in any subset by the same majority vote the forest already uses. FairFront uses Pareto dominance to select trees from an existing forest, gives the decision maker a set of ensembles along the trade-off, lets them move between these ensembles without any new training, and works with any fairness measure.

% ============================================================
% SECTION 3: PROPOSED METHOD
% ============================================================

\section{Proposed method\label{sec:method}}

%section{Proposed Method}

This section presents FairFront, a post-hoc method that treats the trees of a trained random forest as candidate solutions of a two-objective problem, predictive performance and fairness. It scores every tree, finds the Pareto fronts of the trees, and builds the final forest from the trees on the first fronts, without changing the training procedure or training any tree again.

\subsection{Problem formulation\label{sec:problem}}

Let $\mathcal{D} = \{(\mathbf{x}_i, y_i, s_i)\}_{i=1}^{n}$ denote a labelled
dataset, where $\mathbf{x}_i \in \mathbb{R}^{p}$ is a feature vector, $y_i
\in \{-1, +1\}$ is a binary class label, and $s_i \in \{0, 1\}$ is a binary
sensitive attribute indicating group membership. The sensitive attribute is extracted from the raw
data prior to feature encoding and is never presented to the classifier as a
predictor, so the classifier cannot use it directly, although other features may still carry information about it. It is used only to score the trees and to evaluate fairness.

We denote the two subpopulations as $\mathcal{G}_0 = \{i : s_i = 0\}$ and
$\mathcal{G}_1 = \{i : s_i = 1\}$. A fairness measure $\phi$ is a
non-negative scalar function of the classifier's predictions, the true labels,
and the sensitive attribute, with $\phi = 0$ indicating perfect fairness.
Formally, we seek a classifier $h : \mathbb{R}^{p} \to \{-1, +1\}$ that
simultaneously maximises predictive accuracy $\alpha(h)$ and minimises the fairness violation $\phi(h)$, yielding the bi-objective problem:
\begin{equation}
  \max_{h} \;\alpha(h), \quad \min_{h} \;\phi(h).
  \label{eq:biobjective}
\end{equation}
Since $\alpha$ and $\phi$ generally conflict, there is no single optimal solution to (\ref{eq:biobjective}). In FairFront, $h$ is the majority vote of a subset $S$ of the $K$ trees of a trained forest, so (\ref{eq:biobjective}) becomes a choice of $S$ among the $2^K - 1$ non-empty subsets. Instead of searching over subsets, FairFront scores each tree once and builds $S$ from the Pareto fronts of the trees. This is cheap, and a greedy search over whole subsets did not significantly improve on it in our experiments (Section~\ref{sec:res-extra}). A forest trained for accuracy alone tends to have many accurate trees and fewer fair ones (Figure~\ref{fig:pareto_compas}), so selecting by accuracy alone would keep that composition. Pareto selection can also keep trees that are less accurate when they are much fairer.

\subsection{Fairness measures\label{sec:metrics}}

Any group measure computed from the predictions in each group, such as those in Table~\ref{tab:metrics}, can be used as the objective to be minimised. Let $\text{TPR}_g$, $\text{FPR}_g$,
$\text{PPV}_g$, $\text{NPV}_g$, and $\text{PR}_g$ denote the true positive
rate, false positive rate, positive predictive value (precision), negative
predictive value, and positive prediction rate of group $g \in \{0,1\}$,
respectively. Table~\ref{tab:metrics} summarises seven measures often used in the literature, including demographic parity \citep{Feldman2015CertifyingImpact}, equal opportunity and equalised odds \citep{Hardt2016EqualityLearning}, and predictive equality and predictive parity \citep{Chouldechova2017FairInstruments}.

\begin{table}[htbp]
  \centering
  \small
  \caption{Fairness measures implemented in FairFront. All are non-negative;
           lower values indicate better fairness.}
  \label{tab:metrics}
  \begin{tabular}{lll}
    \toprule
    \textbf{Measure} & \textbf{Definition} & \textbf{Fairness concept} \\
    \midrule
    Accuracy difference   & $|\text{Acc}_1 - \text{Acc}_0|$
                          & Group accuracy parity \\
    Statistical parity    & $|\text{PR}_1 - \text{PR}_0|$
                          & Demographic parity \\
    Equal opportunity     & $|\text{TPR}_1 - \text{TPR}_0|$
                          & Equal opportunity \\
    Equalised odds        & $\max(|\text{TPR}_1-\text{TPR}_0|,|\text{FPR}_1-\text{FPR}_0|)$
                          & Equalised odds \\
    FPR difference        & $|\text{FPR}_1 - \text{FPR}_0|$
                          & Predictive equality \\
    Precision difference  & $|\text{PPV}_1 - \text{PPV}_0|$
                          & Predictive parity \\
    NPV difference        & $|\text{NPV}_1 - \text{NPV}_0|$
                          & Negative predictive parity \\
    \bottomrule
  \end{tabular}
\end{table}

The choice of a fairness measure is a domain decision reflecting the normative
context of the application \citep{Verma2018FairnessExplained}. The framework does not prescribe a single measure; the decision maker chooses the measure that fits the application.

\subsection{Access to the individual trees\label{sec:forest}}

A standard random forest \citep{Breiman2001RandomForests} trains $K$ decision trees, each on a bootstrap sample $B_k \subseteq \{1,\ldots,n\}$ drawn with replacement. At every split of a tree, a new random set of $m = \lfloor\sqrt{p}\rfloor$ candidate features is drawn. Predictions are obtained by majority vote over all trees.

FairFront needs the prediction of every tree on the training rows, and the bootstrap sample of every tree for the out-of-bag scores of Section~\ref{sec:res-oob}. Standard implementations such as scikit-learn \citep{Pedregosa2011Scikit-learn:Python} give access to the fitted trees, but their forest prediction always uses all of them. We therefore use a small class, \texttt{RandomForestTransparent}, that trains the forest in the standard way with scikit-learn decision trees, keeps each tree $t_k$ with its bootstrap sample, and computes the matrix of tree predictions once, so that the vote of any subset of trees is found without predicting again. The predicted label of tree $k$ for instance $\mathbf{x}$ is $\hat{y}_k(\mathbf{x}) = t_k(\mathbf{x})$. The full-forest majority vote over all $K$ trees serves as the baseline throughout our experiments. 

\subsection{Per-Tree evaluation\label{sec:pertree}}

The trees are chosen using the training data $D_{\mathrm{train}}$ only, and the test set $D_{\mathrm{test}}$ is used only for the final evaluation.

Given the training set $D_{\mathrm{train}}$, each tree $t_k$ is evaluated independently to obtain a score vector
\begin{equation}
v_k = (a_k,f_k),
\end{equation}
where $a_k$ is the performance measure and $f_k$ is the value of the selected fairness measure $\phi$, both computed from the predictions of $t_k$ on $D_{\mathrm{train}}$. Thus, the same evaluation dataset is used for all trees, ensuring a common basis for comparing their performance and fairness.

The use of the complete training set, rather than the bootstrap sample associated with each tree, is important for this comparison. Although each tree $t_k$ is fitted on its own bootstrap sample $B_k$, these samples differ, so they do not give a common basis for comparing the trees. Each tree has seen about two thirds of the training rows while it was fitted; Section~\ref{sec:res-oob} repeats the analysis with each tree scored only on the rows it did not see. Those scores are not inflated by fitting, but they give up the common basis.

The score matrix $\mathbf{V} \in \mathbb{R}^{K\times 2}$,
with row $k$ equal to $v_k=(a_k,f_k)$, constitutes the input to the Pareto selection step.

\subsection{Multi-Objective Pareto selection\label{sec:pareto}}

Accuracy (or another performance measure) is maximised and the fairness violation is minimised. Tree $t_j$ \emph{dominates} tree $t_k$ if:
\begin{equation}
  a_j \geq a_k \;\;\text{and}\;\; f_j \leq f_k,
  \quad\text{with at least one strict inequality.}
\end{equation}
The first Pareto front $F^{(1)}$ is the set of non-dominated trees:
\begin{equation}
  F^{(1)} = \bigl\{k \in \{1,\ldots,K\} :
    \nexists\, j \text{ such that } t_j \text{ dominates } t_k\bigr\}.
\end{equation}

Subsequent fronts are obtained by sequential peeling, the non-dominated sorting of NSGA-II \citep{Deb2002FastElitist}. The sorting itself is standard in multi-objective optimisation; what FairFront adds is to apply it to the members of a trained forest, so that the fronts give forests to choose from. Specifically, $F^{(l)}$ is the set of non-dominated trees among those remaining after removing fronts $F^{(1)},\ldots,F^{(l-1)}$. The resulting sequence
\begin{equation}
F^{(1)},F^{(2)},\ldots,F^{(M)}
\end{equation}
partitions the $K$ trees into $M$ Pareto fronts.

\subsection{Ensemble selection strategies\label{subsec:strategies}}

The Pareto fronts do not say how many trees to keep. We consider two ways for the decision maker to set this, the \emph{Front Strategy} and the \emph{Percentage Strategy}. Both use the same trees and the same fronts; they differ only in how the size of the selected forest is set.

\subsubsection{Front Strategy}

The Front Strategy uses the number of Pareto fronts included in the ensemble as the decision parameter. Let $L \in \{1,\ldots,M\}$ denote the maximum number of Pareto fronts considered. The selected set of trees is defined as
\begin{equation}
S^{(L)} =
\bigcup_{l=1}^{L} F^{(l)}.
\end{equation}

Setting $L=1$ retains only the non-dominated trees and therefore corresponds to the most restrictive Pareto-based selection. Increasing $L$ progressively admits trees that are dominated by trees belonging to earlier fronts. The resulting ensemble becomes larger and gradually incorporates trees with less favourable performance-fairness trade-offs. The parameter $L$ therefore lets the decision maker move along the performance-fairness trade-off. Small values of $L$ keep only the trees with the best balances, whereas larger values keep more trees and come closer to the full forest.

When $L = M$, every front is included, $S^{(L)} = \{1,\ldots,K\}$, and the selected forest is the full forest.

\subsubsection{Percentage Strategy}
\label{subsubsec:percentage_strategy}

In the Percentage Strategy the decision maker sets the proportion of trees to keep instead of the number of Pareto fronts. Let $\rho \in (0,1]$ denote the desired proportion of the original forest to be selected. The target ensemble size is therefore
\begin{equation}
K_{\rho} = \max\left\{1,\ \operatorname{round}(\rho K)\right\},
\end{equation}
where $\operatorname{round}(\cdot)$ denotes rounding to the nearest integer.

The Pareto fronts are considered sequentially, starting with $F^{(1)}$. Complete fronts are included as long as their inclusion does not exceed the target ensemble size. If the target size is reached exactly at the end of a Pareto front, the procedure terminates. Otherwise, the target size is reached within a Pareto front, and only a subset of the trees belonging to that front must be selected.

Let $F^{(l)}$ denote the partially included front and let $r$, with $0<r<|F^{(l)}|$, be the number of trees still required. These $r$ trees are chosen so that they spread along the front rather than cluster in one part of it. The two objectives are on different scales, so without normalisation the distance would be dominated by one of them; the objective values are therefore first normalised independently within $F^{(l)}$. For performance, which is maximised, the normalised value of tree $k \in F^{(l)}$ is
\begin{equation}
\tilde{a}_k =
\frac{a_k-\min_{j \in F^{(l)}} a_j}
{\max_{j \in F^{(l)}} a_j-\min_{j \in F^{(l)}} a_j},
\end{equation}
and the fairness violation is normalised in the same way,
\begin{equation}
\tilde{f}_k =
\frac{f_k-\min_{j \in F^{(l)}} f_j}
{\max_{j \in F^{(l)}} f_j-\min_{j \in F^{(l)}} f_j}.
\end{equation}
If all trees in the front share the same value of an objective, the normalised values for that objective are set to zero. The distance between two trees $k$ and $j$ of the front is then
\begin{equation}
\delta_{kj} =
\sqrt{
(\tilde{a}_k-\tilde{a}_j)^2+
(\tilde{f}_k-\tilde{f}_j)^2
}.
\end{equation}

The subset $R \subseteq F^{(l)}$ of size $r$ is built greedily by max-min selection. It is initialised with the two extreme trees of the front, namely the tree with the highest performance and the tree with the lowest fairness violation. Trees are then added one at a time, each time choosing the remaining tree whose distance to the nearest tree already in $R$ is largest,
\begin{equation}
k^{*} = \operatorname*{arg\,max}_{k \in F^{(l)} \setminus R}\ \min_{j \in R}\ \delta_{kj},
\end{equation}
until $|R|=r$. If only one tree is required ($r=1$), the first tree of the front in the order in which the trees were grown is retained. Thus, when the desired percentage falls inside a Pareto front, the retained trees cover the range of performance-fairness trade-offs available in that front, from its most accurate tree to its fairest one, rather than favouring a single compromise.

\subsection{Ensemble aggregation\label{sec:aggregation}}

Regardless of the selection strategy, predictions from the selected subset of
trees are aggregated by majority vote. Let $S$ denote either $S^{(L)}$ produced
by the Front Strategy or $S^{(\rho)}$ produced by the Percentage Strategy. The
ensemble prediction for an instance $x$ is
\begin{equation}
  \hat{y}(\mathbf{x}) = \operatorname*{arg\,max}_{c \in \{-1,+1\}}
  \sum_{k \in S}
  \mathbf{1}\!\left[\hat{y}_k(\mathbf{x}) = c\right].
  \label{eq:vote}
\end{equation}
When $S$ has an even number of trees and the vote is tied, the prediction of the first tree in $S$ is used, which concerned 0.6\% to 3.4\% of the test rows on average in our main analysis.

Only the selection step is new, and the training of the trees and the vote are those of a standard random forest.

%\subsection{Intersectional Fairness Extension\label{sec:intersectional}}

%\textcolor{red}{Sajid,Ed; I don't think this subsection is worth it. I'd remove it.}

%Standard group-based fairness measures compare a single protected group against
%the remainder of the population, which may obscure compound discrimination
%experienced by subgroups defined by the intersection of multiple sensitive
%characteristics \citep{Foulds2020AnFairness,Kearns2018PreventingFairness}.
%FairFront accommodates intersectional sensitive attributes by treating the
%compound group as the protected group in the binary attribute $s_i$, requiring
%no structural modification to the framework.

%As a case study, we include the ACS Income dataset \citep{Ding2021RetiringLearningb},
%in which the sensitive attribute is defined as the intersection of race and
%sex: Black or African-American women ($\text{RAC1P} = 2$ and $\text{SEX} = 2$
%in the ACS Public Use Microdata Sample). This compound group constitutes
%approximately 2.5\% of the Californian working-age population in the 2018
%one-year survey, a minority subgroup that single-axis race or sex criteria may
%fail to protect adequately. By constructing $s_i = 1$ for members of this
%intersectional group prior to training, the full pipeline proceeds without
%alteration, demonstrating the plug-and-play character of the framework.

%The choice between the Front Strategy and the Percentage Strategy is independent
%of the definition of the sensitive group. Consequently, the same selection
%mechanisms apply to both conventional and intersectional fairness settings.

\subsection{Algorithm and computational complexity\label{sec:algorithm}}

Algorithm~\ref{alg:randomfair} summarises the proposed FairFront framework. The procedure first
trains a random forest and evaluates all its trees on the training set. The resulting performance-fairness scores are then used to
construct the Pareto fronts. Finally, the decision maker selects either the
Front Strategy or the Percentage Strategy.

\begin{algorithm}[t]
\caption{FairFront}
\label{alg:randomfair}
\begin{algorithmic}[1]

\REQUIRE Training set $D_{\mathrm{train}}$, test set $D_{\mathrm{test}}$,
number of trees $K$, selection strategy, fairness criterion $\phi$

\ENSURE Predictions of the selected ensemble on $D_{\mathrm{test}}$

\STATE \textbf{Train:} For $k=1,\ldots,K$, draw bootstrap sample $B_k$
and fit $t_k$, drawing $m$ candidate features at each split.

\STATE \textbf{Score:} For each $k$, compute
$a_k \leftarrow \alpha(t_k,D_{\mathrm{train}})$ and
$f_k \leftarrow \phi(t_k,D_{\mathrm{train}})$.

\STATE \textbf{Pareto decomposition:} Compute
$F^{(1)},\ldots,F^{(M)}$ by sequential Pareto-front peeling.

\IF{Front Strategy}
    \STATE \textbf{Select:} Given $L$, set
    $S \leftarrow \bigcup_{l=1}^{L}F^{(l)}$.
\ELSE
    \STATE \textbf{Select:} Given $\rho$, set
    $K_{\rho}\leftarrow\max\{1,\operatorname{round}(\rho K)\}$.
    \STATE Include complete Pareto fronts while $|S|$ does not exceed $K_{\rho}$.
    \STATE If necessary, normalise the two objectives within the next front
    and start from its two extreme trees.
    \STATE Add the tree farthest from its nearest selected tree until
    $|S|=K_{\rho}$.
\ENDIF

\STATE \textbf{Predict:} For each $x\in D_{\mathrm{test}}$, output
$\hat{y}(x)$ by majority vote over $S$.

\RETURN $\hat{y}(x)$
\end{algorithmic}
\end{algorithm}

%\begin{algorithm}
%\caption{FairFront}
%\label{FairFront}
%\begin{algorithmic}[1]
%\REQUIRE Training set $\mathcal{D}_{\text{train}}$, test set
%         $\mathcal{D}_{\text{test}}$, number of trees $K$, number of fronts
%         $L$, fairness criterion $\phi$
%\ENSURE  Fair ensemble predictions on $\mathcal{D}_{\text{test}}$
%\STATE \textbf{Train:} For $k = 1,\ldots,K$, draw bootstrap sample
%       $B_k$ and feature subset $\mathcal{F}_k$; fit $t_k$.
%\STATE \textbf{Score:} For each $k$, compute $a_k \leftarrow
%       \alpha(t_k, \mathcal{D}_{\text{train}})$ and $f_k \leftarrow
%       \phi(t_k, \mathcal{D}_{\text{train}})$.
%\STATE \textbf{Select:} Set $\mathcal{S} \leftarrow \emptyset$,
%       $R \leftarrow \{1,\ldots,K\}$.
%\FOR{$l = 1$ \TO $L$}
%  \STATE $\mathcal{F}^{(l)} \leftarrow \{k \in R : \nexists\,j \in R
%         \text{ s.t.\ } t_j \text{ dominates } t_k\}$
%  \STATE $\mathcal{S} \leftarrow \mathcal{S} \cup \mathcal{F}^{(l)}$;\quad
%         $R \leftarrow R \setminus \mathcal{F}^{(l)}$
%\ENDFOR
%\STATE \textbf{Predict:} For each $\mathbf{x}$, output $\hat{y}(\mathbf{x})$
%       via~\eqref{eq:vote} over $\mathcal{S}$.
%\RETURN $\hat{\mathbf{y}}$
%\end{algorithmic}
%\end{algorithm}

Training $K$ trees on $n$ samples requires
$O(K\cdot n\cdot m\cdot\log n)$ time, as in a standard random forest.
Per-tree evaluation on the training set requires $O(Knd)$ operations, where $d$ is the depth of the trees, since every tree predicts every training row.
Pareto-front identification requires $O(K^2)$ operations per front under
the direct pairwise implementation, yielding $O(LK^2)$ when the first $L$
fronts are required explicitly.

For the Percentage Strategy, the additional normalisation and max-min
selection over the partially included front require $O(q^2)$ operations for a
front of $q$ trees, since the distance from each remaining tree to its nearest
selected tree can be updated as trees are added. As $q\le K$, this does not
change the dominant order of the Pareto-selection procedure. In practice, most of the added time is the scoring of the trees, which needs a prediction from every tree on every training row; the Pareto decomposition and the selection take a few milliseconds. The total remains small relative to forest training for the forest sizes considered in this study (Section~\ref{sec:res-time}).

% ============================================================
% SECTION 4: EXPERIMENTAL DESIGN
% ============================================================

\section{Experimental design\label{sec:experiments}}

\subsection{Research questions\label{sec:rqs}}

The experiments are structured around five research questions:

\begin{description}
    \item \textbf{RQ1:} Does restricting the ensemble to Pareto-based subsets reduce fairness violations relative to the full forest and to random subsets of the same size?

\item \textbf{RQ2:} What is the accuracy cost of Pareto-based tree selection, and is it small enough to be acceptable?

\item \textbf{RQ3:} How do the Front Strategy and the Percentage Strategy balance accuracy and fairness as more trees are kept?

\item \textbf{RQ4:} Is the proposed approach robust across datasets, fairness measures and tree settings?

\item \textbf{RQ5:} What is the computational overhead of Pareto-based tree
selection relative to training the full forest?

\end{description}

\subsection{Datasets\label{sec:datasets}}

We evaluate FairFront on five benchmark datasets: COMPAS \citep{Angwin2016MachineBias}, Adult \citep{Becker1996Adult}, HMDA \citep{ConsumerFinancialProtectionBureau2018HomeData}, LSAC \citep{Wightman1998LSACStudy} and the Taiwanese credit data, TCRED \citep{Yeh2009TheClients}. Table~\ref{tab:datasets} summarises them after preprocessing.

\begin{table}[htbp]
  \centering
  \small
  \setlength{\tabcolsep}{4.5pt}
  \caption{Benchmark datasets used in the experiments. $n$: number of instances after preprocessing; $p$: number of features after one-hot encoding; Majority: accuracy (\%) of always predicting the more frequent class.}
  \label{tab:datasets}
  \begin{tabular}{llrrllr}
    \toprule
    \textbf{Dataset} & \textbf{Domain} & $n$ & $p$ & \textbf{Protected group} & \textbf{Target} & \textbf{Majority} \\
    \midrule
    COMPAS & Criminal justice & 6{,}167 & 14 & Race: African-American & Recidivism & 55.4 \\
    Adult  & Income           & 45{,}222 & 26 & Sex: female & Income $> \$50$K & 75.2 \\
    HMDA   & Mortgage lending & 26{,}027 & 36 & Race: non-White & Mortgage origination & 77.9 \\
    LSAC   & Education        & 18{,}692 & 14 & Race: minority & Bar exam pass & 90.2 \\
    TCRED  & Credit           & 29{,}163 & 27 & Sex: female & Credit default & 77.7 \\
    \bottomrule
  \end{tabular}
\end{table}

The datasets cover income, criminal justice, education, credit and mortgage lending, all areas where decisions affect people directly. The protected groups are defined by sex or race, and the datasets range from 6,167 to 45,222 instances. Adult and COMPAS are the most used benchmarks in the fairness literature, but both have known problems. Adult comes from the 1994 census and uses an income threshold that is now dated \citep{Ding2021RetiringLearningb}, and the COMPAS data contain measurement errors, so results on them say little about real criminal justice decisions \citep{Bao2021COMPASlicated}. We keep them for comparison with earlier work, together with three datasets from education, credit and mortgage lending. The datasets were chosen to cover different areas of decision making, not for the size of their fairness violations. They therefore include cases where the full forest already has small violations, which lets us examine when selection helps and when it does not.

Preprocessing follows established conventions for each dataset. Categorical
features are one-hot encoded; the sensitive attribute is extracted prior to
encoding and excluded from the feature matrix presented to the classifier.
Binary labels are encoded as $\{-1, +1\}$. Rows with missing values in
required fields are removed. %The ACS Income dataset is an exception: all
%ten features are returned by the \texttt{folktables} survey API as integer
%census codes and are retained in that form without one-hot expansion
%($p = 10$). Decision trees partition on thresholds, so integer-coded
%features are handled correctly; however, the encoding treats ordinal-coded
%variables such as occupation (\texttt{OCCP}) and place of birth
%(\texttt{POBP}) as numeric rather than nominal.

\subsection{Evaluation protocol\label{sec:protocol}}

We adopt a Monte Carlo cross-validation scheme. For each split, the dataset is partitioned into a training set (80\%) and a test set (20\%) by a random stratified split, so that the resulting estimates reflect variability over different train-test partitions rather than a single potentially atypical split. Split $i$ uses the fixed random state $s+i$, where $s$ is a base seed, for both the split and the forest, so rerunning the code reproduces every number exactly. For each split, a fresh forest is trained on $D_{\mathrm{train}}$, per-tree performance and fairness scores are computed on $D_{\mathrm{train}}$, and Pareto selection is applied to construct the FairFront ensemble. The selected ensemble is then evaluated on the test set $D_{\mathrm{test}}$.

The illustrative analyses in Section~\ref{sec:res-time} and in Figure~S1 of the Supplementary Material use the base seed 20260930 and $R=30$ splits and report means over the splits, with forests of 20 to 200 trees on COMPAS for the effect of ensemble size and forests of 200 trees on all five datasets for the computing times. Figure~\ref{fig:pareto_compas} in Section~\ref{sec:res-pareto} shows the trees of a single forest of 200 trees, the forest of the first of these splits. The main comparison in Sections~\ref{sec:res-random} to~\ref{sec:res-extra} uses all five datasets and forests of 200 trees, with five base seeds, $20260930 + 1000j$ for $j = 0, \ldots, 4$, and $R=30$ splits for each. This gives 150 different train-test splits per dataset. The illustrative analyses use the same 30 splits as the first base seed of the main comparison, but with a fixed tree setting instead of the tuned one.

\subsection{Main baseline\label{sec:baseline}}

The main baseline is the full forest, the standard random forest in which all $K$ trees vote ($S = \{1,\ldots,K\}$). It uses the same trees, training data, test set and vote as FairFront in every split, so the only difference is which trees vote. Section~\ref{sec:design-v2} adds further comparisons.

\subsection{Hyperparameter configuration\label{sec:hyperparams}}

We evaluate both strategies of Section~\ref{subsec:strategies}: the Front Strategy with $L\in\{1,2,3\}$ (Front~1, Fronts~1--2 and Fronts~1--3), and the Percentage Strategy with $\rho\in\{0.10,0.30,0.50\}$, which we call Top~10\%, Top~30\% and Top~50\%.

The same fairness measures are used for both strategies. Pareto selection is done separately for each of the seven measures in Table~\ref{tab:metrics}, and the selected forest is evaluated on the same measure.

The trees of a random forest can be grown fully or limited by a minimum leaf size or a maximum depth, and this choice changes the behaviour of the selection (Supplementary Material). The two parts of the experiments treat it differently. In the illustrative analyses (Section~\ref{sec:res-time} and Figure~S1 of the Supplementary Material), the trees are grown with a minimum leaf size of 5 and no limit on depth, for both the full forest and the FairFront configurations, so that differences in the results can be attributed to the ensemble-selection procedure rather than to differences in tree growth. The forest in Figure~\ref{fig:pareto_compas} uses the same setting.

In the main comparison, the tree setting is chosen for each split by a tuning rule. For each split, we fit the full forest with eight settings (no limit; minimum leaf size 5, 25 or 100; maximum depth 3, 5 or 10; maximum depth 5 with minimum leaf size 5) and keep the setting with the highest out-of-bag accuracy on the training rows; ties go to the first setting in this list. The rule uses no test data and no fairness information, so it is the choice a practitioner would make before thinking about fairness. Table~\ref{tab:tuned} shows the settings it chooses. All methods in the main comparison are compared on the tuned forest of each split, and the Supplementary Material gives the results for each fixed setting.

\begin{table}[htbp]
\centering
\footnotesize
\caption{Tree setting chosen by the tuning rule (highest out-of-bag accuracy of the full forest), as the number of the 150 splits per dataset.}
\label{tab:tuned}
\begin{adjustbox}{max width=\textwidth}
\begin{tabular}{lrrrrrrrr}
\toprule
Dataset & No limit & Leaf 5 & Leaf 25 & Leaf 100 & Depth 3 & Depth 5 & Depth 10 & Depth 5, leaf 5 \\
\midrule
COMPAS & 0 & 84 & 52 & 6 & 0 & 1 & 1 & 6 \\
Adult & 0 & 149 & 0 & 0 & 0 & 0 & 1 & 0 \\
HMDA & 92 & 58 & 0 & 0 & 0 & 0 & 0 & 0 \\
LSAC & 0 & 3 & 60 & 5 & 0 & 21 & 48 & 13 \\
TCRED & 0 & 0 & 8 & 41 & 0 & 54 & 12 & 35 \\
\bottomrule
\end{tabular}
\end{adjustbox}
\end{table}

\subsection{Comparisons and statistical tests\label{sec:design-v2}}

In the main comparison, besides the full forest, we use three kinds of comparison. The first is random subsets of the same size: Front~1 keeps far fewer trees than the full forest, and a smaller ensemble votes differently even without any selection. For each split we draw 100 random subsets with as many trees as Front~1 from the same forest and use the same vote. The second is two other same-size subsets, the trees with the best accuracy score and the trees with the best fairness score. The third is three established methods applied to the same forest: group-specific thresholds on the forest's vote share \citep{Hardt2016EqualityLearning}, fitted on out-of-bag vote shares with the \texttt{fairlearn} implementation \citep{Weerts2023Fairlearn}, reweighing of the training rows \citep{Kamiran2012DataPreprocessing}, and the reductions approach of \citet{Agarwal2018Reductions}, also from \texttt{fairlearn}, with its default bound of 0.01 on the violation and at most 50 iterations. Reweighing and the reductions approach refit the forest with the same bootstrap samples and tree seeds. Thresholds are available only for statistical parity, equal opportunity, equalised odds and FPR difference, and the reductions approach for these four and accuracy difference. Thresholds also use the sensitive attribute at prediction time and give randomised predictions, which FairFront does not. The reductions approach asks the decision maker to choose the fairness measure, and how strictly to limit it, before training, and it returns one model for that choice. FairFront asks for these choices after training and offers several forests for every measure. We therefore compare the one model of the reductions approach with the whole set of forests that one FairFront run offers for the same measure: the six selection rules of Section~\ref{subsec:strategies} (Fronts~1, 1--2 and 1--3, and Top~10\%, 30\% and 50\%). In each split, the model of the reductions approach either is strictly dominated by a forest in the set, so that the set already offers a forest that is at least as accurate and as fair and better on one, or is fairer than every forest in the set, or lies between them.

The main analysis is Front~1 with the accuracy objective and trees scored on training rows, for each of the 5 datasets and 7 measures (35 cells). We report differences per split in absolute units and test them with the corrected resampled $t$-test of \citet{Nadeau2003InferenceError}, which allows for the overlap between random train-test splits, with a Holm correction over the 35 cells. For accuracy we test non-inferiority with a margin of one accuracy point, using a one-sided corrected resampled $t$-test at the 5\% level and the same correction. The out-of-bag comparison over the eight tree settings (Section~\ref{sec:res-oob}), the analyses of Section~\ref{sec:res-extra} and the comparison with the reductions approach are exploratory. The Supplementary Material gives the results for each fixed tree setting, with a Benjamini and Hochberg correction over the full grid of 3360 cells (8 settings, 2 objectives, 6 selection rules, 5 datasets, 7 measures).

\subsection{Implementation\label{sec:implementation}}

All experiments are implemented in Python, using \texttt{scikit-learn} \citep{Pedregosa2011Scikit-learn:Python} for decision tree fitting and \texttt{numpy} \citep{Harris2020ArrayNumPy} for numerical operations. The illustrative analyses used Python~3.13.3, and the main comparison used Python~3.14.4; both used \texttt{scikit-learn}~1.8.0 and \texttt{numpy}~2.4.6, and the group thresholds used \texttt{fairlearn}~0.15.0. The \texttt{RandomForestTransparent} class, the \texttt{ParetoFrontier} selector and the \texttt{Experiment} runner are our own code, built on scikit-learn decision trees. The code is available
at \url{https://github.com/prioritisation/fairfront}, together with a script and instructions for obtaining the datasets from their original sources.

\section{Results} \label{sec:results}

\subsection{Pareto structure of the decision trees\label{sec:res-pareto}}

\begin{figure}[ht]
\centering
\includegraphics[height=0.30\textheight]{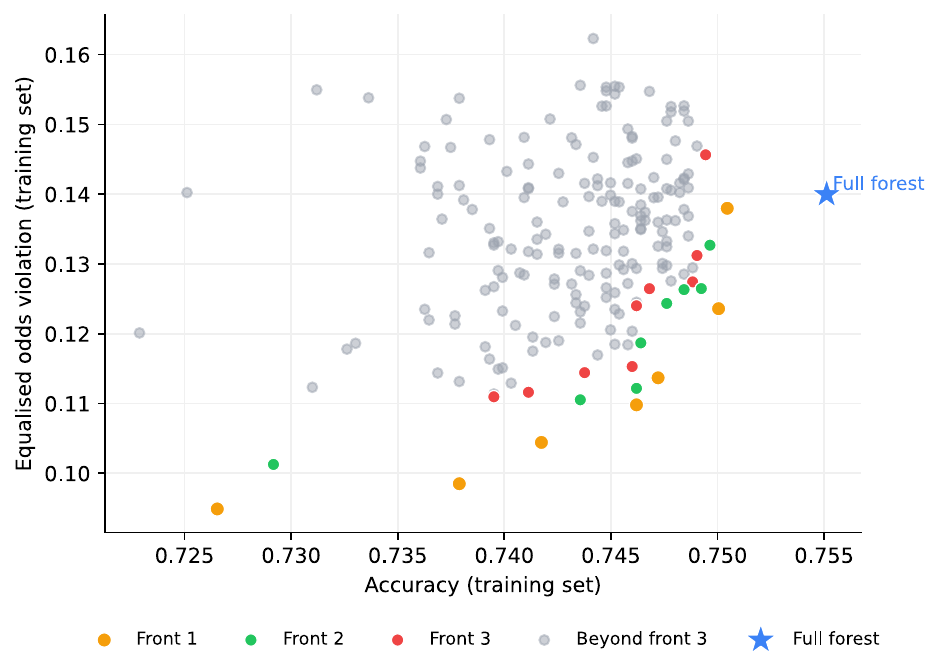}
\caption{Performance-fairness objective space of the decision trees for the COMPAS dataset. Accuracy is maximised and the equalised odds violation is minimised. The first three Pareto fronts are highlighted, while the remaining trees are shown in grey. The star represents the full forest obtained by aggregating all trees. All scores are on the training rows.}
\label{fig:pareto_compas}
\end{figure}

We first show how the trees of one forest differ in accuracy and fairness, on COMPAS with equalised odds, which covers both false-positive and false-negative errors, the two kinds of error that matter in this application. Figure~\ref{fig:pareto_compas} shows the trees of the forest of the first split.

In Figure~\ref{fig:pareto_compas}, many trees are close to the full forest in accuracy, and fewer have a low violation, as expected for trees trained for accuracy alone. The first front holds the trees for which no other tree is both more accurate and fairer, and the second and third fronts are found by removing the earlier fronts and repeating. Selecting trees by accuracy alone would keep trees from the dense, accurate region, while the fronts also keep trees that give up a little accuracy for a lower violation. The full forest, in contrast, lets every tree vote, including trees that are worse than others on both objectives. On COMPAS, the six selection rules keep the same order and stay close to the full forest for forests of 20 to 200 trees (Figure~S1 of the Supplementary Material). 

\subsection{Computational time\label{sec:res-time}}

\begin{table}[htbp]
\centering
\caption{Computational time with 200 trees, minimum leaf size 5 and one CPU core, means over 30 splits and the seven fairness measures (accuracy objective). Full forest: training and its vote. Scoring: scoring every tree on the training rows. Overhead: total time minus the time of the full forest, that is scoring the trees, building the fronts and choosing the trees, as a percentage of the time of the full forest.}
\label{tab:computational_time}
\begin{tabular}{lrrrr}
\toprule
Dataset & Full forest (s) & Scoring (s) & \multicolumn{2}{c}{Overhead (\%)} \\
 & & & Front 1 & Top 50\% \\
\midrule
COMPAS & 1.67 & 0.11 & 6.6 & 7.3 \\
Adult & 23.32 & 0.74 & 3.0 & 3.5 \\
HMDA & 38.50 & 0.42 & 1.0 & 1.2 \\
LSAC & 9.52 & 0.21 & 2.0 & 2.4 \\
TCRED & 53.16 & 0.48 & 0.9 & 1.0 \\
\bottomrule
\end{tabular}

\vspace{2mm}
\begin{minipage}{0.95\linewidth}
\footnotesize
Note: Intel Core Processor (Haswell, no TSX), 6 logical CPUs, Linux 6.14.0-37-generic, Python 3.13.3, scikit-learn 1.8.0.
\end{minipage}
\end{table}

Table~\ref{tab:computational_time} gives the time of the full forest and the extra time of selection on all five datasets. Selection adds 1\% to 7\% to the time of the full forest with a minimum leaf size of 5, and the share is largest on COMPAS, the smallest dataset, where training is fast. Almost all of the extra time is the scoring of the trees on the training rows, 0.1 to 0.7 seconds; building the fronts and choosing the trees take a few milliseconds for the Front Strategy and up to about a tenth of a second for the Percentage Strategy, which must choose trees within a front. Once the trees are scored, moving to another front or percentage rule therefore costs almost nothing. The tuning rule of Section~\ref{sec:hyperparams}, which fits eight forests, is the same with and without selection and is not included.

\subsection{Does the selection matter beyond ensemble size?\label{sec:res-random}}

The rest of this section reports the main comparison: five datasets, seven fairness measures, 150 splits per dataset and the tuned forest of each split (Sections~\ref{sec:protocol} to~\ref{sec:design-v2}).

\begin{table}[htbp]
\centering
\footnotesize
\caption{Front~1 against the full forest and against random subsets of the same size, on the tuned forest (accuracy objective, trees scored on training rows; the main analysis). Means over 150 train-test splits (5 seeds $\times$ 30). $k$: mean number of trees kept, out of 200. $\Delta$: selected forest minus the comparison, in absolute units, so a negative $\Delta$ means the selected forest is fairer. Acc.\ cost: full-forest accuracy minus selected-forest accuracy, in accuracy points. In bold: changes with $p<0.05$ in the corrected resampled $t$-test \citep{Nadeau2003InferenceError} after Holm correction over the 35 cells of this table ($^{*}$), and accuracy costs above one point (the non-inferiority margin). $^{\dagger}$: accuracy cost confirmed non-inferior (one-sided test at the 5\% level, Holm correction over the 35 cells). Full values: Table~S3 of the Supplementary Material.}
\label{tab:primary}
\begin{adjustbox}{max width=\textwidth}
\begin{tabular}{llrrrrrrr}
\toprule
Dataset & & Acc.\ diff. & Stat.\ parity & Equal opp. & Eq.\ odds & FPR diff. & Prec.\ diff. & NPV diff. \\
\midrule
COMPAS & $k$ & 7.7 & 12.7 & 10.3 & 9.7 & 8.7 & 6.2 & 5.5 \\
 & $\Delta$ vs forest & -0.008 & -0.011 & -0.005 & -0.004 & -0.009 & -0.001 & -0.004 \\
 & $\Delta$ vs random & -0.009 & -0.010 & -0.004 & -0.003 & -0.011 & -0.002 & -0.008 \\
 & Acc.\ cost & 0.2 & 0.4 & 0.4 & 0.3 & 0.3 & 0.2 & 0.1$^{\dagger}$ \\
\midrule
Adult & $k$ & 4.2 & 6.8 & 6.1 & 5.6 & 5.7 & 5.6 & 5.3 \\
 & $\Delta$ vs forest & 0.000 & \textbf{-0.019}$^{*}$ & -0.024 & -0.017 & -0.009 & -0.001 & \textbf{-0.011}$^{*}$ \\
 & $\Delta$ vs random & -0.002 & \textbf{-0.023}$^{*}$ & -0.034 & \textbf{-0.027}$^{*}$ & \textbf{-0.015}$^{*}$ & -0.012 & \textbf{-0.011}$^{*}$ \\
 & Acc.\ cost & 0.8 & 0.4$^{\dagger}$ & 0.4$^{\dagger}$ & 0.5 & 0.4$^{\dagger}$ & 0.5 & 0.6 \\
\midrule
HMDA & $k$ & 5.6 & 6.2 & 6.0 & 5.8 & 5.9 & 5.2 & 5.0 \\
 & $\Delta$ vs forest & -0.005 & 0.000 & 0.003 & 0.003 & 0.002 & -0.001 & 0.027 \\
 & $\Delta$ vs random & -0.001 & 0.000 & 0.001 & -0.001 & -0.001 & -0.001 & 0.000 \\
 & Acc.\ cost & \textbf{1.9} & \textbf{1.8} & \textbf{1.9} & \textbf{1.8} & \textbf{1.8} & \textbf{2.0} & \textbf{2.1} \\
\midrule
LSAC & $k$ & 3.5 & 7.6 & 6.3 & 8.3 & 8.3 & 4.9 & 4.4 \\
 & $\Delta$ vs forest & 0.013 & \textbf{-0.078}$^{*}$ & -0.040 & \textbf{-0.137}$^{*}$ & \textbf{-0.137}$^{*}$ & -0.012 & 0.024 \\
 & $\Delta$ vs random & -0.006 & \textbf{-0.076}$^{*}$ & \textbf{-0.051}$^{*}$ & \textbf{-0.104}$^{*}$ & \textbf{-0.104}$^{*}$ & -0.024 & -0.014 \\
 & Acc.\ cost & 0.5 & 0.2$^{\dagger}$ & 0.3$^{\dagger}$ & 0.3$^{\dagger}$ & 0.3$^{\dagger}$ & 0.3$^{\dagger}$ & 0.3$^{\dagger}$ \\
\midrule
TCRED & $k$ & 7.5 & 8.4 & 5.9 & 7.2 & 7.9 & 5.5 & 7.6 \\
 & $\Delta$ vs forest & 0.000 & -0.004 & -0.002 & -0.003 & -0.001 & 0.002 & -0.001 \\
 & $\Delta$ vs random & -0.001 & -0.004 & -0.002 & -0.004 & -0.001 & 0.001 & -0.002 \\
 & Acc.\ cost & 0.1$^{\dagger}$ & 0.1$^{\dagger}$ & 0.1$^{\dagger}$ & 0.1$^{\dagger}$ & 0.2$^{\dagger}$ & 0.1$^{\dagger}$ & 0.2$^{\dagger}$ \\
\bottomrule
\end{tabular}
\end{adjustbox}
\end{table}

Table~\ref{tab:primary} compares Front~1 with the full forest and with random subsets of the same size. Front~1 keeps between 3.5 and 12.7 trees on average out of 200. Its mean violation is lower than that of the mean random subset in 32 of the 35 cells, and it is lower in more than half of the splits in 33 cells; in no cell is it significantly worse than random. The difference is significant after correction in 8 cells, all on Adult and LSAC: statistical parity, equalised odds, FPR difference and NPV difference on Adult, and statistical parity, equal opportunity, equalised odds and FPR difference on LSAC. On LSAC, equalised odds and FPR difference give the same results, because the FPR gap is the larger of the two gaps in every split. On LSAC the reductions are large, for example from 0.387 to 0.282 in equalised odds compared with random subsets. On COMPAS, HMDA and TCRED the differences are small, about 0.01 or less, and not significant. In each of the 8 significant cells, Front~1 is fairer than random subsets on average within every one of the five base seeds (Table~S16 of the Supplementary Material).

Compared with the same number of most accurate trees, Front~1 has a lower violation in 29 of 35 cells, and compared with the same number of fairest trees it has a higher violation in 29 of 35 cells, while its accuracy lies between the two (Table~S15). Front~1 is therefore not the fairest choice of its size but one that balances the two objectives.

\subsection{Gain over the full forest and accuracy cost\label{sec:res-forest}}

Compared with the full forest, the violation of Front~1 is significantly lower in 5 cells: statistical parity and NPV difference on Adult, and statistical parity, equalised odds and FPR difference on LSAC. It is never significantly higher. The other cells show small changes in either direction, with two larger increases that are not significant: NPV difference rises from 0.084 to 0.111 on HMDA and from 0.102 to 0.126 on LSAC.

On LSAC, predicting that every student passes already gives an accuracy of 90.2\%, against 90.8\% for the full forest, so a gain in fairness could simply reflect a move towards that rule. This is not the case for equalised odds, where the share of students predicted to pass stays at 97.1\% while the predicted pass rate rises from 71\% to 77\% in the minority group and falls from 99.0\% to 98.5\% in the majority group. Part of the rise comes from minority students who are predicted to pass but do not. This narrows the gap in false positive rates that equalised odds measures, and whether it is the right change for a given use is a choice that FairFront leaves to the decision maker, next to forests that stay closer to the full forest.

Front~1 is less accurate than the full forest in every cell. The cost is between 0.1 and 0.8 accuracy points on COMPAS, Adult, LSAC and TCRED, and about 2 points on HMDA. The cost on HMDA comes from the small size of the ensemble rather than from the selection: random subsets of the same size lose 2.0 to 2.4 points (Table~S15). Non-inferiority with a one-point margin is confirmed in all 7 cells of TCRED, 6 of LSAC, 3 of Adult and 1 of COMPAS; on COMPAS the costs are small but vary too much between splits for the test to confirm them.

Table~\ref{tab:fronts} shows what happens when the second and third fronts are added. The ensemble grows from about 6 to 9 trees with Front~1 to about 21 to 30 trees with Fronts 1--3, and the accuracy cost falls on every dataset, for example on HMDA from 1.9 to 0.3 accuracy points. On Adult the reduction in violation is kept, and it is significant for 3 of the 7 measures instead of 2. On LSAC it becomes slightly smaller, from 0.052 to 0.045 on average, while it is significant for 4 measures instead of 3. On COMPAS and TCRED the changes stay small and are not significant, and on HMDA the small increase in violation with Front~1 almost disappears. No selection has a significantly higher violation than the full forest.

\begin{figure}[ht]
\centering
\includegraphics[width=0.95\textwidth]{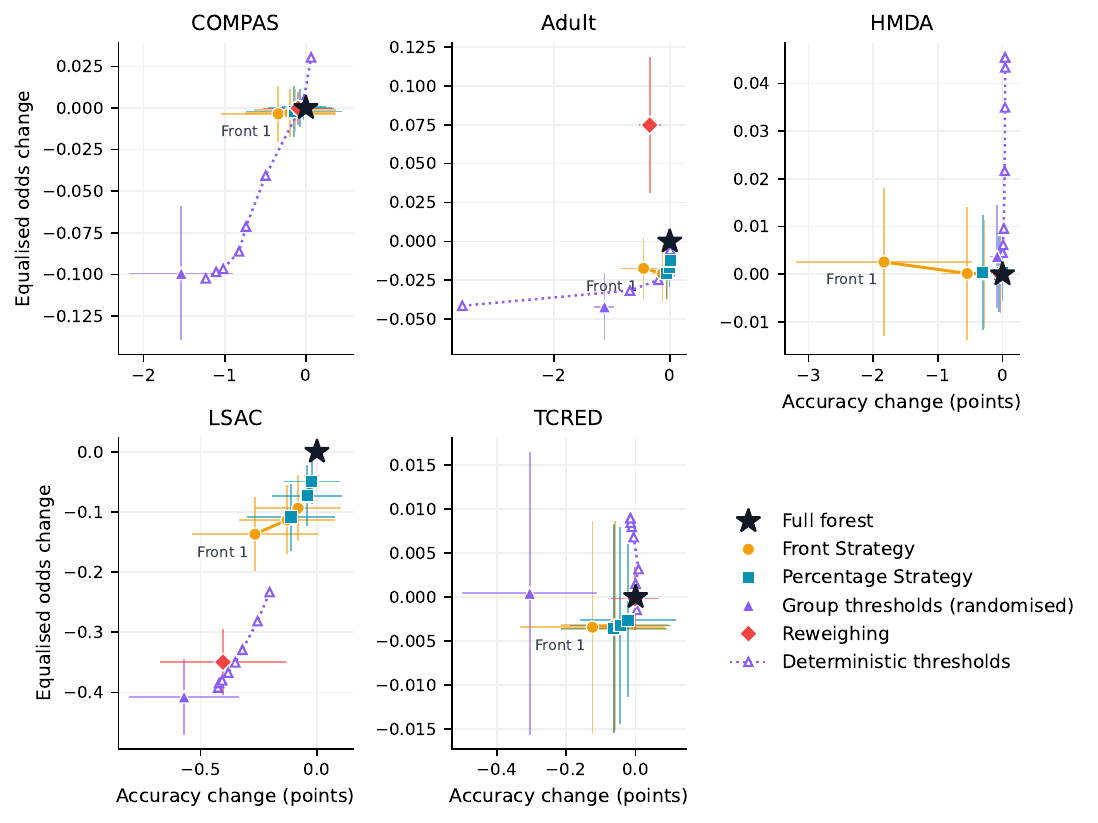}
\caption{Forests obtained from one training run, against the full forest of the same split: mean accuracy change in points (x) and mean change in equalised odds violation (y, below zero is fairer) over 150 splits per dataset, on the tuned forest with the accuracy objective. Front Strategy: Front~1, Fronts~1--2 and Fronts~1--3, joined by a line; Percentage Strategy: Top~10\%, 30\% and 50\%, joined by a dashed line. Randomised group thresholds and reweighing are shown for reference, and the dotted curve shows deterministic group thresholds for tolerances from 0.01 to 0.2 (Section~\ref{sec:res-extra}; no intervals). Bars are 95\% intervals from the corrected resampled $t$-test, without correction for multiple comparisons. Each panel has its own scales.}
\label{fig:alternatives}
\end{figure}

Figure~\ref{fig:alternatives} shows the same choice in the accuracy--violation plane for equalised odds, with one panel per dataset and the group thresholds and reweighing of Section~\ref{sec:res-baselines} for reference. On LSAC the six rules form a path from the full forest, from a reduction in violation of 0.05 with Top~50\% to 0.14 with Front~1, at accuracy costs between 0.02 and 0.27 points. On Adult, Fronts~1--2, Fronts~1--3 and Top~10\% reduce the violation by about 0.02, slightly more than Front~1, at a cost of 0.05 to 0.13 accuracy points. On COMPAS, HMDA and TCRED all six rules stay close to the full forest, and their intervals include no change in violation. Group thresholds reach further on COMPAS, Adult and LSAC, at a larger accuracy cost; reweighing reaches further only on LSAC, and it raises the violation on Adult (Section~\ref{sec:res-baselines}).

\begin{table}[htbp]
\centering
\footnotesize
\caption{Front Strategy with one, two and three fronts on the tuned forest (accuracy objective, trees scored on training rows, 150 splits). Each row averages the 7 fairness measures, with selection done separately for each measure. $k$: mean number of trees kept out of 200. Acc.\ cost: full-forest accuracy minus ensemble accuracy, in accuracy points. $\Delta$ viol.: mean change in violation against the full forest (negative is fairer). Lower / higher: number of the 7 measures with a significantly lower / higher violation than the full forest ($p<0.05$, corrected resampled $t$-test, Holm correction over the 35 cells of each selection rule (5 datasets, 7 measures)).}
\label{tab:fronts}
\begin{tabular}{llrrrrr}
\toprule
Dataset & Selection & $k$ & Acc.\ cost & $\Delta$ viol. & Lower & Higher \\
\midrule
COMPAS & Front 1 & 8.7 & 0.27 & -0.0059 & 0 & 0 \\
 & Fronts 1--2 & 19.0 & 0.14 & -0.0045 & 0 & 0 \\
 & Fronts 1--3 & 30.0 & 0.10 & -0.0036 & 0 & 0 \\
\midrule
Adult & Front 1 & 5.6 & 0.50 & -0.0114 & 2 & 0 \\
 & Fronts 1--2 & 12.9 & 0.12 & -0.0125 & 3 & 0 \\
 & Fronts 1--3 & 21.2 & 0.04 & -0.0124 & 3 & 0 \\
\midrule
HMDA & Front 1 & 5.7 & 1.92 & 0.0040 & 0 & 0 \\
 & Fronts 1--2 & 13.3 & 0.59 & 0.0013 & 0 & 0 \\
 & Fronts 1--3 & 22.2 & 0.29 & 0.0008 & 0 & 0 \\
\midrule
LSAC & Front 1 & 6.2 & 0.32 & -0.0524 & 3 & 0 \\
 & Fronts 1--2 & 14.3 & 0.13 & -0.0498 & 4 & 0 \\
 & Fronts 1--3 & 23.4 & 0.08 & -0.0448 & 4 & 0 \\
\midrule
TCRED & Front 1 & 7.2 & 0.14 & -0.0013 & 0 & 0 \\
 & Fronts 1--2 & 16.2 & 0.06 & -0.0013 & 0 & 0 \\
 & Fronts 1--3 & 26.0 & 0.04 & -0.0014 & 0 & 0 \\
\bottomrule
\end{tabular}
\end{table}

Tables S4 to S9 of the Supplementary Material give the same per-cell comparison as Table~\ref{tab:primary} for every selection rule and for the balanced-accuracy objective. Fronts~1--2, Fronts~1--3 and the Top 10\% rule are each significantly fairer than the full forest in 7 of the 35 cells, against 5 for Front~1, all on Adult and LSAC, and none of them costs more than one accuracy point in any cell. Equalised odds and FPR difference give the same result on LSAC, so these counts include one result twice. Fronts~1--3 and Top~10\% are also non-inferior in accuracy in all 35 cells, against 17 for Front~1, so we suggest them as the starting point in practice. With Fronts~1--3, the accuracy cost averages 0.1 points over all 35 cells, and in the 7 significant cells the violation is 8\% to 25\% lower than that of the full forest. The Top 30\% and Top 50\% rules keep more of the forest and are significantly fairer in fewer cells (5 and 4). No rule is significantly less fair than the full forest or than random subsets in any cell. With the balanced-accuracy objective, Front~1 is significantly fairer than the full forest in only 2 cells, both on Adult, and costs more than one accuracy point in 8 cells. The wider fronts give a slightly stronger picture than Front~1.

\subsection{Comparison with established methods\label{sec:res-baselines}}

\begin{figure}[htbp]
\centering
\includegraphics[width=0.75\textwidth]{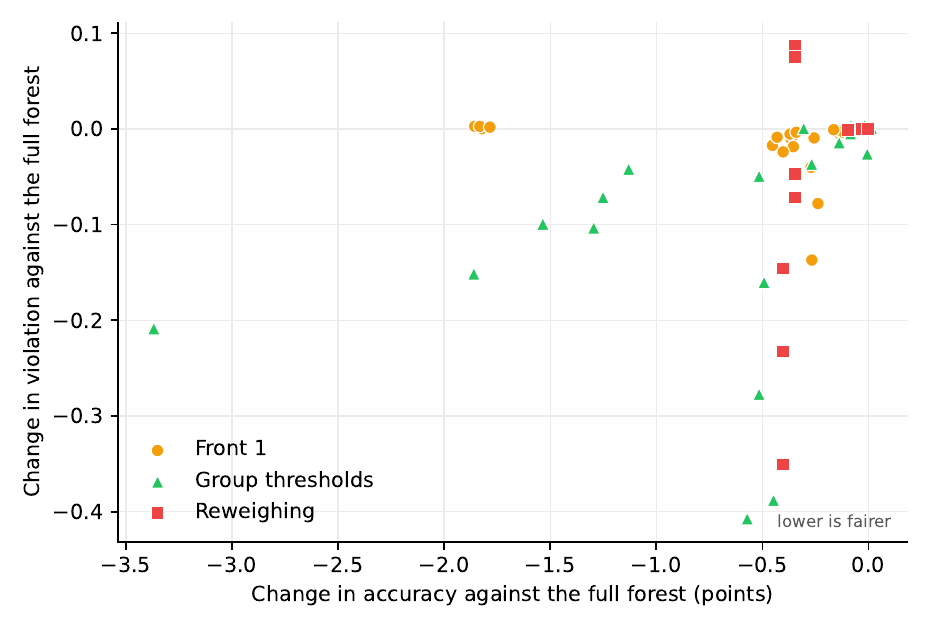}
\caption{Front~1, group thresholds and reweighing against the full forest, on the same tuned forests and splits (accuracy objective, means over 150 splits). Each point is one dataset and fairness measure, for the 4 measures that group thresholds support (20 cells per method). Below zero on the vertical axis means fairer than the full forest; left of zero means less accurate.}
\label{fig:baselines}
\end{figure}

Group thresholds, reweighing and the reductions approach act on other parts of the model. Thresholds change the decision rule for each group and use the sensitive attribute of every case at prediction time; reweighing changes the training data and retrains the forest; the reductions approach retrains the forest several times under a limit on one measure. Figure~\ref{fig:baselines} compares Front~1 with group thresholds and reweighing on the same forests and splits, for the 20 cells where all three methods exist; Table S11 of the Supplementary Material gives every cell. Group thresholds reduce the targeted violation much more than Front~1 on COMPAS, Adult and LSAC, for example statistical parity on COMPAS from 0.235 to 0.026 against 0.224 for Front~1, and equalised odds on LSAC from 0.419 to 0.012 against 0.282. This costs up to 3.4 accuracy points against the full forest and 3.0 against Front~1. The exception is equal opportunity on Adult, where the thresholds and Front~1 reach about the same violation (0.031 and 0.033). On HMDA the thresholds keep more accuracy and dominate Front~1 in 41\% to 96\% of the splits. On TCRED, Front~1 dominates them for equalised odds in 47\% of the splits.

Reweighing acts strongly on Adult and LSAC, the two datasets where Front~1 also has significant gains, and hardly at all on the other three. On Adult it reduces statistical parity to 0.087, against 0.140 for Front~1, and FPR difference to 0.007, against 0.046, at about the same accuracy. On LSAC it reduces statistical parity, equal opportunity, equalised odds and FPR difference far more than Front~1 (equalised odds to 0.070, against 0.282), and its accuracy is 0.1 to 0.2 points lower than that of Front~1. Reweighing aims at statistical parity and gives one forest for all measures, and this forest is less fair than the full forest on other measures: equal opportunity, equalised odds, precision difference and NPV difference on Adult, and accuracy difference, precision difference and NPV difference on LSAC. On these measures, Front~1 selected for the measure dominates reweighing in 37\% to 61\% of the splits.

The reductions approach \citep{Agarwal2018Reductions} fits the forest several times, each time with new row weights, and combines these forests into one model for the chosen measure. We report a deterministic version of this model, which predicts the positive class when the combination gives it a probability of at least 0.5, so that it can be compared with FairFront, whose forests are deterministic; Table~S14 of the Supplementary Material also gives the randomised version. For one measure, the reductions approach fitted between 3 and 19 forests on average, and up to 28, and it gave one model. From one training run and no further fitting, FairFront gave five to six different forests besides the full forest for each of the seven measures, and moving to another measure only needs the trees to be scored again. In 31\% of the 3750 comparisons (5 datasets, 5 measures, 150 splits), a selected forest that FairFront already offered was strictly better than the model of the reductions approach, at least as accurate and as fair and better on one. This share was highest on HMDA and TCRED, 29\% to 65\% of the splits, where the full forest is already close to fair. In 49\% of the comparisons the reductions approach was fairer than every forest in the set, which happened mainly for statistical parity on COMPAS, Adult and LSAC and for the error-rate measures on COMPAS and LSAC. The accuracy given up for this differs between datasets: on LSAC, for statistical parity and the error-rate measures, the model stayed within 0.7 points of the full forest, while on COMPAS it cost 10.7 accuracy points for statistical parity and 2.5 to 4.9 points for the error-rate measures. In the remaining 20\% it lay between the forests of the set, and in 18\% of all comparisons it was strictly better than the full forest. The reductions approach and FairFront therefore support different ways of deciding. The first gives one answer to a question that must be asked before training. The second gives the decision maker the set of forests in Figure~\ref{fig:alternatives} to compare after training, for any measure, at the cost of one scoring pass.

\subsection{Trees scored on out-of-bag rows\label{sec:res-oob}}

Each tree is fitted on a bootstrap sample, so about a third of the training rows are not used to fit it. Scoring each tree on these out-of-bag rows gives scores that are not inflated by fitting. We repeated the whole experiment with out-of-bag scores. The forests, splits and tuned settings are the same as before, so the two versions can be compared split by split. Table S10 of the Supplementary Material gives the main comparison with out-of-bag scores.

The results are close to those with training scores. Front~1 is significantly fairer than random subsets of the same size in 5 cells, all on Adult and LSAC: statistical parity, equalised odds, FPR difference and NPV difference on Adult, and statistical parity on LSAC. It is significantly fairer than the full forest in 4 cells: statistical parity on Adult, and statistical parity, equalised odds and FPR difference on LSAC. It is never significantly worse than either. Compared split by split with training scores, the change in violation lies between $-0.003$ and $+0.007$ in every cell, with no cell significant even before correction (smallest $p=0.33$). The change in accuracy is at most 0.2 accuracy points. Out-of-bag scores give a slightly higher violation in most cells, and fewer cells are significant, but the differences are within the noise.

The same holds for each fixed tree setting. Over the 8 settings, 5 datasets and 7 measures (280 cells, Front~1, accuracy objective, Benjamini and Hochberg correction over both kinds of score), Front~1 is significantly fairer than random subsets in 91 cells with training scores and 70 cells with out-of-bag scores, and significantly worse in none with either. With fully grown trees, out-of-bag scores do not help: the mean difference from random subsets stays below 0.01 on every dataset, and no cell is significant with either kind of score.

\subsection{Sensitivity to the tree setting\label{sec:res-sensitivity}}

Tables~S1 and~S2 in the Supplementary Material repeat the main comparison for each of the eight fixed tree settings. Across the full grid of 3360 cells (8 settings, 2 objectives, 6 selection rules, 5 datasets, 7 measures), the selection is significantly better than random subsets of the same size in 25\% of cells and significantly worse in 0.1\%. The 4 worse cells are all accuracy difference on Adult, for the Top~30\% and Top~50\% rules with trees of depth 5, and they are also significantly worse than the full forest. The advantage over random subsets grows as the trees are limited more strongly, and it is largest on Adult and LSAC with maximum depth 3 or 5 or minimum leaf size 100. With fully grown trees it is small on every dataset, at most 0.016 for Front~1 with the accuracy objective. Scoring the trees on out-of-bag rows does not change this (Section~\ref{sec:res-oob}). Front~1 keeps 5 to 7 trees on average with fully grown trees and up to 19.5 with trees of maximum depth 3 (Table~S19).

\subsection{Further comparisons and checks\label{sec:res-extra}}

This section compares FairFront with simpler and with more costly alternatives, and examines where the selection helps. These analyses are exploratory (Section~\ref{sec:design-v2}) and use the same tuned forests and splits as the main comparison, the accuracy objective and trees scored on training rows, and the same test with a Holm correction over the 35 cells of each method and setting.

\paragraph{Pareto fronts or a weighted score} Instead of Pareto fronts, the trees can be ranked by a weighted score $(1-w)\,a_k - w\,f_k$, with accuracy $a_k$ and violation $f_k$ scaled to $[0,1]$ over the 200 trees, keeping as many trees as Front~1, for $w = 0, 0.1, \ldots, 1$. A wide range of weights gives results close to those of Front~1, and weights from 0.6 to 0.8 have a slightly lower mean violation in 32 of 35 cells at a slightly lower accuracy, although these differences are not significant. Weights that favour accuracy ($w \le 0.2$) are significantly less fair than Front~1 in 1 to 4 cells (Table~S17). The advantage of the fronts is that they need no weight and no scaling of the two objectives, and that the number of trees follows from the data.

\paragraph{Single trees or whole subsets} Greedy forward selection \citep{Caruana2004EnsembleSelection} adds trees one at a time, each time the tree that most increases the training accuracy minus $\lambda$ times the training violation of the vote of the trees chosen so far, until the subset is as large as Front~1 ($\lambda = 1$ and $3$). It is never significantly different from Front~1 in violation or accuracy, although it must evaluate the vote of every candidate subset at every step, so we found no gain from this more costly search (Table~S17).

\paragraph{Correcting the output instead} Group thresholds can also be made deterministic: one threshold for each group on the vote share of the forest, chosen on out-of-bag vote shares to give the highest out-of-bag accuracy with a violation of at most a tolerance $\varepsilon$, and applied without randomisation. With $\varepsilon$ between 0.01 and 0.03 they reduce the violation significantly more than Front~1 in 18 to 20 of 34 cells (in one cell no pair of thresholds meets the tolerance; Table~S17). On average they are less accurate than Front~1 on COMPAS, Adult and LSAC, by 0.4 to 2.7 points, and more accurate on HMDA, by 1.6 to 1.9 points. On HMDA and TCRED they do not reduce equalised odds on the test rows (dotted curves in Figure~\ref{fig:alternatives}). Like the randomised version, they need the sensitive attribute of every case at prediction time, so they serve a different setting (Section~\ref{sec:disc-practice}).

\paragraph{When selection helps} Selection relies on the fairness score of a tree on the training rows carrying over to new data. We measure this agreement as the rank correlation, over the 200 trees of a forest, between the violation of each tree on the training rows and on the test rows. With the tuned forests it is on average 0.71 on Adult, 0.52 on LSAC, 0.37 on COMPAS, 0.20 on TCRED and 0.03 on HMDA. It also depends on the tree setting, and on every dataset it is lowest for fully grown trees (0.02 to 0.24) and highest for trees of maximum depth 3 (0.33 to 0.96). Scores on out-of-bag rows carry over less well on average. To test whether the gain can be anticipated, we split the test rows into two halves and measured the agreement on one half and the gain on the other, for all datasets, tree settings and measures (280 cases). Where the correlation was above 0.6, Front~1 was fairer than the full forest in 89 of 90 cases, with a mean reduction of 0.051, and where it was 0.1 or below it was fairer in only 30 of 76, with no reduction on average (Table~S18). These values are means over 150 splits, and the relation is weaker on a single split.

\paragraph{Effect on the other measures} Selection for one measure also changes the others (Tables~S12 and~S13 of the Supplementary Material). On Adult and LSAC the measures form two groups. Statistical parity, equal opportunity, equalised odds and FPR difference improve together: selecting Front~1 for any one of them lowers the mean violation of the other three. The same selection raises precision difference and NPV difference, by 0.006 to 0.042. Selecting for precision difference or NPV difference raises the first group in 14 of 16 cases, for example equal opportunity on Adult from 0.057 to 0.116 when the forest is selected for NPV difference. Over all five datasets, 7 of the 210 changes in untargeted measures are significant reductions, on Adult and LSAC, and 6 are significant increases, all on Adult (Holm correction over the 210 changes). This agrees with the known conflict between error rates and predictive values when base rates differ \citep{Kleinberg2017InherentScores, Chouldechova2017FairInstruments}.

\section{Discussion\label{sec:discussion}}

\subsection{Answers to the research questions\label{sec:res-claims}}

For RQ1, Front~1 had a lower mean violation than random subsets of the same size in 32 of the 35 cells and was significantly fairer in 8; it was significantly fairer than the full forest in 5 cells, all on Adult and LSAC, and never significantly less fair than either. For RQ2, the accuracy cost was below one point on average on four datasets and about two points on HMDA, where random subsets of the same size lose as much; non-inferiority with a one-point margin was confirmed in 17 of the 35 cells. For RQ3, keeping the first three fronts lowered the cost to 0.3 points or less and kept most of the gain where there was one. For RQ4, the effect depended on the dataset, the measure and the tree setting, and changed little when the trees were scored on out-of-bag rows. For RQ5, selection added 1\% to 7\% to the time of the full forest.

\subsection{The three requirements revisited\label{sec:disc-req}}

Section~\ref{sec:lr-decision} set three requirements for a fairness method: a set of alternatives (R1), a change of balance without new training (R2), and any fairness measure (R3). FairFront meets all three as a method, while the benefit it brings depends on the dataset and the measure.

For R1, one training run gives several forests: Front~1, Fronts~1--2 and Fronts~1--3, and the percentage rules. Table~\ref{tab:fronts} and Figure~\ref{fig:alternatives} show how these forests differ. Front~1 keeps the fewest trees and gives up the most accuracy, and each further front recovers accuracy. Where there is a gain in fairness, as on Adult and LSAC, Fronts~1--3 and Top~10\% keep most of it, so the choice is mainly how much accuracy to give up for how much of the gain; on LSAC the forests also differ in violation, from a reduction of 0.05 to 0.14, although the intervals of neighbouring rules overlap. For R2, moving between these forests, or to another fairness measure, needs no new training. Once the trees are scored, moving to another front takes a few milliseconds, and a new measure only needs new fairness scores for the trees, computed from their stored predictions on the training rows, which takes less than the first scoring, 0.1 to 0.7 seconds on our datasets (Section~\ref{sec:res-time}).

The method runs with all seven measures without any change, but the gain differs between measures. On Adult, for example, Front~1 is significantly fairer than the full forest for statistical parity and NPV difference, but not for precision difference. Table~\ref{tab:lr-gap} should therefore be read as a statement about what the method allows, not about how much it helps for a given measure.

\subsection{When selection helps\label{sec:disc-when}}

The gain is clear on Adult and LSAC and small on the other three datasets, and it grows when the trees are limited more strongly. The random-subset comparison shows that this pattern is not an effect of ensemble size alone. Front~1 is small: it keeps 3.5 to 12.7 of the 200 trees (row $k$ of Table~\ref{tab:primary}), and a vote of a few trees differs from a vote of 200 for reasons that have nothing to do with fairness. The comparison with random subsets removes that part; on HMDA, for example, the whole accuracy cost of about two points is of this kind. In addition, the vote of a set of fair trees is not the average of their fairness: the majority vote changes which cases are predicted positive, so a subset of trees that are each fairer can still give a forest that is only slightly fairer. Selection on single-tree scores is therefore a heuristic, and the size of its effect has to be measured, as in Section~\ref{sec:res-random}. The tree setting also matters as much as the selection rule (Supplementary Material). It can be chosen by accuracy alone, as the tuning rule of Section~\ref{sec:hyperparams} does, or more limited trees can be preferred where a larger gain in fairness is worth some accuracy.

Two conditions help to explain the difference between datasets: the full forest must have a violation that can be reduced, and the fairness scores of the trees must carry over to new data (Section~\ref{sec:res-extra}). Adult and LSAC meet both. On HMDA and TCRED the violation of the full forest is already small, 0.040 and 0.023 on average over the seven measures, and the agreement between training and test scores is low (0.03 and 0.20). \citet{Laufer2025WhatAlgorithm} report a similar pattern for random forests retrained on resampled data: a clear reduction in disparity on Adult, but no significant change on German credit, where the starting disparity was very small. On COMPAS the violation is larger (0.143), but the agreement is only 0.37 with the tuned forests. When the COMPAS trees are limited to depth 5, the agreement rises to 0.61 and Front~1 significantly reduces statistical parity and FPR difference (Table~S1). The lack of a significant gain on COMPAS therefore depends on the tree setting as well as on the data. A decision maker can check both conditions on a validation split before relying on the selection.

\subsection{Implications for decision makers\label{sec:disc-practice}}

The choice between FairFront and group thresholds depends first on what the decision maker is allowed to do. Group thresholds \citep{Hardt2016EqualityLearning} change the decision rule for each group, so they need the sensitive attribute of every case when a prediction is made. Where this is allowed, they reduce the targeted violation more than FairFront on COMPAS, Adult and LSAC, usually at a larger accuracy cost, and a deterministic version does the same (Section~\ref{sec:res-extra}). In many applications, however, using the sensitive attribute at the point of decision is restricted by law or practice, for example in credit decisions. FairFront needs the sensitive attribute only to score the trees during training. Its output is a standard random forest, and Front~1 keeps only 3.5 to 12.7 of the 200 trees, so the selected forest is also much smaller. Reweighing \citep{Kamiran2012DataPreprocessing} also needs the sensitive attribute only during training, but it works differently. It retrains the forest and gives one model for all measures, while FairFront keeps the trained trees and selects a forest for the measure the decision maker chooses. The two therefore suit different needs. Reweighing aims at statistical parity and is the stronger option for statistical parity and FPR difference on Adult and LSAC, if the forest can be retrained. Since it aims at one measure, it can make others worse, such as equal opportunity and equalised odds on Adult, and there FairFront, which selects for the measure the decision maker chooses, is the better option, as it is when the trained trees must be kept. The reductions approach \citep{Agarwal2018Reductions} also needs the sensitive attribute only during training, but the measure and how strictly to limit it must be chosen before training, and each choice needs a new training run of several forests. It suits a decision maker who has fixed the measure and the limit in advance and can retrain, and on LSAC it then reached violations below those of every forest in FairFront's set. FairFront suits the a posteriori use of Section~\ref{sec:lr-decision}: one training run gives forests for every measure, and the decision maker chooses among them after seeing what each one costs in accuracy. The two can also be used together, since the model of the reductions approach is itself made of trees that FairFront could score and select. Selection for one measure can raise the violation of another, as reweighing also does. On Adult and LSAC, statistical parity, equal opportunity, equalised odds and FPR difference improved together, while precision difference and NPV difference became worse (Section~\ref{sec:res-extra}). The decision maker should therefore look at all the measures that matter before choosing a forest.

For the a posteriori use argued for in Section~\ref{sec:lr-decision}, we suggest four steps. Choose the tree setting by out-of-bag accuracy, without fairness information. Check on a validation split that the fairness scores of the trees carry over to new data. Look at Front~1 and the wider rules side by side, with Fronts~1--3 or Top~10\% as a starting point, and choose the balance after seeing the options. Before reporting a gain, compare the chosen forest with random subsets of the same size, since a smaller forest can differ from the full forest for reasons that have nothing to do with fairness.

\subsection{Limitations and future work\label{sec:disc-limits}}

The study is limited to sensitive attributes with two groups and to group fairness measures for binary classification. Many applications involve more than two groups, groups defined by several attributes at once, such as sex and race together, or outcomes with more than two classes. Scoring the trees in these cases only needs a fairness measure that can be computed for each tree, so FairFront can be applied without change, but whether selection still helps when the protected groups are small, as they are for combinations of attributes, has to be tested. Measures of individual fairness, which compare similar persons rather than groups, would need a different way of scoring the trees.

The forests in this study have 200 trees and vote by majority, with ties broken by the first tree of the subset. Many implementations instead average the class probabilities of the trees, and in that case the trees could be scored on their probabilities rather than their votes, which may make the scores more stable. Much larger forests give more candidate trees and may give fronts with more trees, and it would be useful to know how the gain changes with the size of the forest. Boosted ensembles are a harder case, because each tree corrects the ones before it, so the trees cannot be kept or removed independently as they can in a random forest.

The five benchmark datasets allow comparison with earlier work, but two of them, Adult and COMPAS, have known weaknesses as benchmarks, and none of them reflects a particular decision process. For the a posteriori use argued for in Section~\ref{sec:lr-decision}, a study with a real decision maker would show how the choice between Front~1, the wider fronts and the percentage rules is made in practice, and what information the decision maker needs to make it.

The trees are scored on the rows they were trained on, so the gain depends on how well these scores carry over to new data. Section~\ref{sec:res-extra} shows that they carry over well on Adult and LSAC but hardly at all on HMDA, and least for fully grown trees. Scoring the trees on a separate validation split may give more reliable scores, at the cost of fewer rows for training. The correlation between training and validation scores could also be built into the method, so that selection is used only where it is likely to help.

With 150 splits, effects of about 0.01, as on COMPAS, HMDA and TCRED, cannot be separated from the variation between splits, so the absence of a significant gain on these datasets does not show that there is none. The comparisons with weighted ranking, greedy selection and deterministic thresholds are exploratory. Fairness results are known to vary between train-test splits \citep{Friedler2019ComparativeStudy}, and small ensembles can make single predictions less stable \citep{Cooper2024Arbitrariness}; we therefore report results over 150 splits and compare with random subsets of the same size. More splits would narrow the intervals only slightly, because the splits overlap, so a study with further datasets, and with these comparisons and the wider fronts fixed in advance, would be a stronger test.

Finally, FairFront was compared with three established methods applied to the same forest, and two further comparisons would complete the picture. The first is with random forests designed to be fair during tree growth \citep{Raff2018FairBias,Zhang2021FARF:Classifier}. The second is with combinations in which group thresholds, reweighing or the reductions approach are applied before or after the selection, for example by scoring the trees of the reductions model, to test whether selection adds to these methods rather than competing with them.

\section{Conclusions} \label{sec:concl}

This paper proposed FairFront, a post-hoc method that selects trees from a trained random forest using Pareto fronts on predictive performance and a group-fairness measure. The method does not retrain any tree, works with any group fairness measure, and adds little computing time to that of the full forest.

We tested the method on five datasets with 150 train-test splits each, against the full forest, random subsets of the same size, simpler selection rules and established fairness methods. The selection made the forest fairer for several measures on two datasets and changed little on the others, and in the main analysis it did not make the forest significantly less fair on the measure it was selected for. Keeping the first three fronts retained most of the gain with almost no loss of accuracy, which makes it a better starting point than the first front alone. The gain was largest where the fairness scores of the trees carried over to new data, which decision makers can check before they use the method. Simple weighted rankings of the trees gave similar results but need a weight, while the fronts let the decision maker see the options before choosing a balance. Group thresholds reduce unfairness further, but they need each person's sensitive attribute, such as race or sex, at the moment of each decision, which is not allowed in many credit decisions. Reweighing avoids this and reduced some measures much further than FairFront on Adult and LSAC, but it requires training the forest again and raised the violation for other measures. FairFront therefore suits decision makers who want to keep the trees they have trained, choose the fairness measure themselves, and cannot use the sensitive attribute when decisions are made. The reductions approach, which builds a limit on one measure into training, reduced some violations further, but it needs the measure to be fixed before training and several new forests for each choice. The next step is to test whether FairFront adds to such methods when the two are combined.

\section*{Acknowledgements}

This work was supported by the National Council for Scientific and Technological Development (CNPq), Brazil, grant \#406482/2025-0.

% ==== The appendix tables (sensitivity to the tree setting) moved on 9 December 2026
% to supp_tables.tex, compiled by supplementary.tex (Tables S1 and S2).
% Edit or regenerate the tables there, not here.

\begingroup
    \singlespacing
    \setlength{\bibsep}{3pt}
    \bibliographystyle{apalike}
    \bibliography{references}
\endgroup

\end{document}

\maketitle

\section{Sensitivity to the tree setting\label{app:sensitivity}}

Tables~\ref{tab:app_vs_forest} and~\ref{tab:app_vs_random} give the two differences of the main comparison of the paper (its Table~6) for each of the eight fixed tree settings, without the tuning rule.

\section{Per-cell results of the main comparison and its variants\label{supp:cells}}

This section gives every cell of the comparisons summarised in Section~5 of the paper: the full values of the main analysis (Table~\ref{tab:app_primary}), the other selection rules (Tables~\ref{tab:app_f12} to~\ref{tab:app_p50}), the balanced-accuracy objective (Table~\ref{tab:app_ba}), trees scored on out-of-bag rows (Table~\ref{tab:primary_oob}), the two established methods (Table~\ref{tab:baselines}), the effect of selection for one measure on the other measures (Tables~\ref{tab:cross_f1} and~\ref{tab:cross_f13}, exploratory), and the reductions approach against the set of forests that one FairFront run offers (Table~\ref{tab:fairlearn}, exploratory). Tables~\ref{tab:controls} to~\ref{tab:frontsize} give the full values behind further numbers in the paper: the same-size controls, the replication across the five base seeds, the further comparisons and the agreement analysis of Section~5.8, and the size of Front~1 by tree setting. Front~1 with the accuracy objective is the main analysis; the other rules and the balanced-accuracy objective are secondary. All tables are made by the scripts in the folder analysis/multiseed of the project repository.

% Made by analysis/multiseed/build_paper_tables.py; do not edit by hand.

\begin{table}[htbp]
\centering
\footnotesize
\caption{Sensitivity to the tree setting: test violation of Front~1 minus that of the full forest (accuracy objective, trees scored on training rows, 150 splits per cell). Negative values favour Front~1. $^{*}$: $p<0.05$ in the corrected resampled $t$-test after Benjamini and Hochberg correction over all 3360 cells of the full grid (8 settings, 2 objectives, 6 selection rules, 5 datasets, 7 metrics).}
\label{tab:app_vs_forest}
\begin{adjustbox}{max width=\textwidth}
\begin{tabular}{llrrrrrrrr}
\toprule
Dataset & Measure & No limit & Leaf 5 & Leaf 25 & Leaf 100 & Depth 3 & Depth 5 & Depth 10 & Depth 5, leaf 5 \\
\midrule
COMPAS & Accuracy diff. & -0.009 & -0.007 & -0.010 & -0.002 & -0.010 & -0.005 & -0.006 & -0.005 \\
 & Statistical parity & -0.005 & -0.008 & -0.014 & -0.028$^{*}$ & -0.055$^{*}$ & -0.037$^{*}$ & -0.008 & -0.036$^{*}$ \\
 & Equal opportunity & -0.004 & -0.008 & -0.002 & 0.000 & -0.026 & 0.003 & -0.008 & -0.001 \\
 & Equalised odds & -0.001 & -0.007 & -0.003 & -0.001 & -0.010 & -0.000 & -0.005 & -0.001 \\
 & FPR diff. & -0.003 & -0.003 & -0.012 & -0.040$^{*}$ & -0.060$^{*}$ & -0.052$^{*}$ & -0.004 & -0.054$^{*}$ \\
 & Precision diff. & 0.003 & 0.000 & -0.002 & -0.013 & -0.001 & -0.013 & 0.003 & -0.013 \\
 & NPV diff. & -0.003 & -0.001 & -0.006 & -0.002 & -0.009 & -0.007 & -0.001 & -0.006 \\
\midrule
Adult & Accuracy diff. & -0.001 & 0.000 & -0.003 & -0.004 & -0.025$^{*}$ & -0.005 & -0.002 & -0.004 \\
 & Statistical parity & -0.000 & -0.019$^{*}$ & -0.029$^{*}$ & -0.035$^{*}$ & -0.076$^{*}$ & -0.042 & -0.033$^{*}$ & -0.043 \\
 & Equal opportunity & 0.015 & -0.024 & -0.054$^{*}$ & -0.080$^{*}$ & -0.199$^{*}$ & -0.060$^{*}$ & -0.053$^{*}$ & -0.061$^{*}$ \\
 & Equalised odds & 0.004 & -0.017 & -0.043$^{*}$ & -0.067$^{*}$ & -0.206$^{*}$ & -0.051 & -0.040$^{*}$ & -0.055$^{*}$ \\
 & FPR diff. & 0.003 & -0.009 & -0.017$^{*}$ & -0.021$^{*}$ & -0.014 & -0.017 & -0.018$^{*}$ & -0.017 \\
 & Precision diff. & 0.030 & -0.001 & 0.005 & 0.003 & -0.070 & -0.021 & 0.001 & -0.023 \\
 & NPV diff. & -0.002 & -0.011$^{*}$ & -0.013$^{*}$ & -0.016$^{*}$ & -0.064$^{*}$ & -0.039$^{*}$ & -0.018$^{*}$ & -0.039$^{*}$ \\
\midrule
HMDA & Accuracy diff. & -0.005 & -0.005 & -0.006 & -0.007 & -0.035$^{*}$ & -0.010$^{*}$ & -0.006 & -0.010$^{*}$ \\
 & Statistical parity & -0.001 & 0.001 & 0.000 & -0.003 & -0.007 & -0.004 & -0.001 & -0.004 \\
 & Equal opportunity & 0.003 & 0.001 & 0.000 & 0.000 & 0.001 & -0.001 & 0.001 & -0.002 \\
 & Equalised odds & 0.003 & 0.002 & 0.000 & 0.001 & -0.018 & -0.003 & -0.008 & -0.005 \\
 & FPR diff. & 0.003 & 0.001 & -0.000 & 0.001 & -0.016 & 0.000 & -0.007 & -0.000 \\
 & Precision diff. & 0.000 & -0.003 & -0.004 & -0.004 & -0.021$^{*}$ & -0.006 & -0.002 & -0.006$^{*}$ \\
 & NPV diff. & 0.032 & 0.021 & 0.007 & 0.002 & -0.011 & -0.023 & -0.002 & -0.024 \\
\midrule
LSAC & Accuracy diff. & 0.023 & 0.023 & 0.012 & -0.006 & -0.027 & -0.001 & 0.024 & 0.002 \\
 & Statistical parity & -0.019 & -0.053$^{*}$ & -0.077$^{*}$ & -0.101$^{*}$ & -0.102$^{*}$ & -0.107$^{*}$ & -0.070$^{*}$ & -0.108$^{*}$ \\
 & Equal opportunity & 0.021 & -0.013 & -0.040 & -0.064$^{*}$ & -0.046$^{*}$ & -0.065$^{*}$ & -0.028 & -0.062$^{*}$ \\
 & Equalised odds & -0.100$^{*}$ & -0.118$^{*}$ & -0.127$^{*}$ & -0.158$^{*}$ & -0.167$^{*}$ & -0.187$^{*}$ & -0.122$^{*}$ & -0.185$^{*}$ \\
 & FPR diff. & -0.100$^{*}$ & -0.119$^{*}$ & -0.127$^{*}$ & -0.158$^{*}$ & -0.167$^{*}$ & -0.187$^{*}$ & -0.122$^{*}$ & -0.185$^{*}$ \\
 & Precision diff. & 0.023 & 0.019 & -0.008 & -0.037$^{*}$ & -0.079$^{*}$ & -0.039$^{*}$ & 0.002 & -0.039$^{*}$ \\
 & NPV diff. & 0.082 & 0.061 & 0.020 & -0.005 & -0.173 & -0.008 & 0.041 & -0.004 \\
\midrule
TCRED & Accuracy diff. & -0.001 & 0.000 & 0.000 & 0.000 & -0.002 & 0.000 & 0.000 & 0.001 \\
 & Statistical parity & -0.001 & 0.000 & -0.001 & -0.003 & -0.004 & -0.005$^{*}$ & -0.003 & -0.006$^{*}$ \\
 & Equal opportunity & -0.001 & 0.003 & 0.000 & -0.003 & -0.004 & -0.003 & -0.002 & -0.003 \\
 & Equalised odds & 0.001 & 0.002 & -0.001 & -0.003 & -0.004 & -0.005 & -0.002 & -0.005 \\
 & FPR diff. & 0.002 & 0.001 & 0.000 & -0.001 & -0.001 & -0.000 & -0.001 & -0.001 \\
 & Precision diff. & 0.006 & -0.002 & 0.002 & 0.001 & -0.001 & 0.000 & 0.001 & 0.000 \\
 & NPV diff. & 0.002 & -0.000 & 0.000 & -0.001 & -0.003 & -0.001 & -0.000 & -0.001 \\
\bottomrule
\end{tabular}
\end{adjustbox}
\end{table}

\begin{table}[htbp]
\centering
\footnotesize
\caption{Sensitivity to the tree setting: test violation of Front~1 minus that of random subsets of the same size (accuracy objective, trees scored on training rows, 150 splits per cell). Negative values favour Front~1. $^{*}$: $p<0.05$ in the corrected resampled $t$-test after Benjamini and Hochberg correction over all 3360 cells of the full grid (8 settings, 2 objectives, 6 selection rules, 5 datasets, 7 metrics).}
\label{tab:app_vs_random}
\begin{adjustbox}{max width=\textwidth}
\begin{tabular}{llrrrrrrrr}
\toprule
Dataset & Measure & No limit & Leaf 5 & Leaf 25 & Leaf 100 & Depth 3 & Depth 5 & Depth 10 & Depth 5, leaf 5 \\
\midrule
COMPAS & Accuracy diff. & -0.008 & -0.009 & -0.011 & -0.007 & -0.035$^{*}$ & -0.010 & -0.007 & -0.010 \\
 & Statistical parity & -0.004 & -0.007 & -0.013 & -0.027$^{*}$ & -0.046 & -0.036$^{*}$ & -0.007 & -0.034$^{*}$ \\
 & Equal opportunity & -0.003 & -0.005 & -0.001 & -0.000 & -0.017 & 0.004 & -0.006 & 0.000 \\
 & Equalised odds & -0.001 & -0.006 & -0.003 & -0.001 & -0.000 & 0.001 & -0.003 & 0.000 \\
 & FPR diff. & -0.005 & -0.006 & -0.015 & -0.037$^{*}$ & -0.049$^{*}$ & -0.049$^{*}$ & -0.006 & -0.050$^{*}$ \\
 & Precision diff. & -0.001 & -0.001 & -0.005 & -0.013 & 0.000 & -0.013 & 0.000 & -0.012 \\
 & NPV diff. & -0.005 & -0.006 & -0.010 & -0.012 & -0.042$^{*}$ & -0.017$^{*}$ & -0.005 & -0.017$^{*}$ \\
\midrule
Adult & Accuracy diff. & -0.001 & -0.002 & -0.005 & -0.007$^{*}$ & -0.034$^{*}$ & -0.011 & -0.005 & -0.010 \\
 & Statistical parity & -0.005 & -0.023$^{*}$ & -0.032$^{*}$ & -0.038$^{*}$ & -0.075$^{*}$ & -0.045 & -0.037$^{*}$ & -0.047$^{*}$ \\
 & Equal opportunity & 0.007 & -0.035$^{*}$ & -0.059$^{*}$ & -0.093$^{*}$ & -0.154$^{*}$ & -0.097$^{*}$ & -0.051$^{*}$ & -0.097$^{*}$ \\
 & Equalised odds & -0.004 & -0.027$^{*}$ & -0.050$^{*}$ & -0.080$^{*}$ & -0.164$^{*}$ & -0.089$^{*}$ & -0.043$^{*}$ & -0.090$^{*}$ \\
 & FPR diff. & -0.004 & -0.015$^{*}$ & -0.022$^{*}$ & -0.026$^{*}$ & -0.019 & -0.022$^{*}$ & -0.025$^{*}$ & -0.022$^{*}$ \\
 & Precision diff. & -0.006 & -0.012 & -0.003 & -0.005 & -0.070 & -0.043$^{*}$ & -0.003 & -0.044$^{*}$ \\
 & NPV diff. & -0.002 & -0.011$^{*}$ & -0.013$^{*}$ & -0.017$^{*}$ & -0.069$^{*}$ & -0.040$^{*}$ & -0.019$^{*}$ & -0.040$^{*}$ \\
\midrule
HMDA & Accuracy diff. & -0.001 & -0.001 & -0.004 & -0.007 & -0.030$^{*}$ & -0.017$^{*}$ & -0.006 & -0.017$^{*}$ \\
 & Statistical parity & 0.001 & -0.000 & -0.000 & -0.003 & -0.008 & -0.004 & -0.000 & -0.003 \\
 & Equal opportunity & 0.001 & -0.001 & -0.000 & 0.000 & 0.001 & -0.000 & 0.001 & -0.000 \\
 & Equalised odds & -0.000 & -0.000 & -0.001 & -0.000 & -0.019$^{*}$ & -0.004 & -0.006 & -0.006 \\
 & FPR diff. & 0.000 & -0.001 & -0.002 & -0.001 & -0.018$^{*}$ & -0.000 & -0.005 & -0.001 \\
 & Precision diff. & -0.000 & -0.002 & -0.003 & -0.005 & -0.018$^{*}$ & -0.011$^{*}$ & -0.003 & -0.011$^{*}$ \\
 & NPV diff. & 0.000 & -0.003 & -0.005 & -0.004 & -0.025 & -0.016 & -0.006 & -0.017 \\
\midrule
LSAC & Accuracy diff. & -0.002 & 0.001 & -0.006 & -0.017 & -0.030$^{*}$ & -0.014 & -0.003 & -0.011 \\
 & Statistical parity & -0.016 & -0.040$^{*}$ & -0.072$^{*}$ & -0.100$^{*}$ & -0.105$^{*}$ & -0.111$^{*}$ & -0.065$^{*}$ & -0.113$^{*}$ \\
 & Equal opportunity & -0.005 & -0.027 & -0.047$^{*}$ & -0.068$^{*}$ & -0.051$^{*}$ & -0.074$^{*}$ & -0.043$^{*}$ & -0.072$^{*}$ \\
 & Equalised odds & -0.010 & -0.045 & -0.093$^{*}$ & -0.141$^{*}$ & -0.168$^{*}$ & -0.180$^{*}$ & -0.072$^{*}$ & -0.178$^{*}$ \\
 & FPR diff. & -0.014 & -0.045 & -0.093$^{*}$ & -0.141$^{*}$ & -0.168$^{*}$ & -0.180$^{*}$ & -0.072$^{*}$ & -0.178$^{*}$ \\
 & Precision diff. & -0.004 & -0.009 & -0.021 & -0.043$^{*}$ & -0.073$^{*}$ & -0.043$^{*}$ & -0.019 & -0.042$^{*}$ \\
 & NPV diff. & 0.005 & -0.011 & -0.014 & -0.017 & -0.163 & -0.020 & -0.012 & -0.018 \\
\midrule
TCRED & Accuracy diff. & -0.001 & -0.000 & -0.000 & -0.000 & -0.002 & -0.001 & 0.000 & -0.001 \\
 & Statistical parity & -0.001 & -0.001 & -0.002 & -0.003 & -0.003 & -0.004$^{*}$ & -0.003 & -0.004$^{*}$ \\
 & Equal opportunity & -0.001 & 0.001 & -0.001 & -0.003 & -0.003 & -0.002 & -0.001 & -0.002 \\
 & Equalised odds & -0.001 & -0.001 & -0.002 & -0.003 & -0.004 & -0.004 & -0.002 & -0.004 \\
 & FPR diff. & -0.000 & -0.001 & -0.001 & -0.001 & -0.000 & -0.000 & -0.001 & -0.000 \\
 & Precision diff. & 0.000 & -0.002 & 0.001 & 0.000 & -0.002 & -0.001 & 0.001 & -0.001 \\
 & NPV diff. & 0.001 & -0.001 & -0.000 & -0.001 & -0.004 & -0.002 & -0.001 & -0.002 \\
\bottomrule
\end{tabular}
\end{adjustbox}
\end{table}

\begin{table}[htbp]
\centering
\small
\caption{Full values of Table 6 of the paper. Front~1 against the full forest and against random subsets of the same size, on the tuned forest (accuracy objective, trees scored on training rows). Means over 150 train-test splits (5 seeds $\times$ 30 splits). Violations and accuracy are in absolute units; $\Delta$ is Front~1 minus the comparison, so a negative $\Delta$ violation means Front~1 is fairer. $^{*}$: $p<0.05$ in the corrected resampled $t$-test (Nadeau and Bengio, 2003) after Holm correction over the 35 cells. Acc.\ cost: full-forest accuracy minus Front~1 accuracy, in accuracy points. $k$: mean number of trees kept by Front~1, out of 200. In bold: significant changes, and accuracy costs above one point (the non-inferiority margin).}
\label{tab:app_primary}
\begin{adjustbox}{max width=\textwidth}
\begin{tabular}{llrrrrrrr}
\toprule
Dataset & Fairness measure & $k$ & Forest viol. & Front~1 viol. & $\Delta$ vs forest & $\Delta$ vs random & Forest acc. & Acc.\ cost \\
\midrule
COMPAS & Accuracy diff. & 7.7 & 0.046 & 0.038 & -0.008 & -0.009 & 0.740 & 0.2 \\
 & Statistical parity & 12.7 & 0.235 & 0.224 & -0.011 & -0.010 & 0.740 & 0.4 \\
 & Equal opportunity & 10.3 & 0.142 & 0.137 & -0.005 & -0.004 & 0.740 & 0.4 \\
 & Equalised odds & 9.7 & 0.147 & 0.144 & -0.004 & -0.003 & 0.740 & 0.3 \\
 & FPR diff. & 8.7 & 0.103 & 0.094 & -0.009 & -0.011 & 0.740 & 0.3 \\
 & Precision diff. & 6.2 & 0.159 & 0.158 & -0.001 & -0.002 & 0.740 & 0.2 \\
 & NPV diff. & 5.5 & 0.167 & 0.163 & -0.004 & -0.008 & 0.740 & 0.1 \\
\midrule
Adult & Accuracy diff. & 4.2 & 0.107 & 0.107 & 0.000 & -0.002 & 0.858 & 0.8 \\
 & Statistical parity & 6.8 & 0.159 & 0.140 & \textbf{-0.019}$^{*}$ & \textbf{-0.023}$^{*}$ & 0.858 & 0.4 \\
 & Equal opportunity & 6.1 & 0.057 & 0.033 & -0.024 & -0.034 & 0.858 & 0.4 \\
 & Equalised odds & 5.6 & 0.069 & 0.051 & -0.017 & \textbf{-0.027}$^{*}$ & 0.858 & 0.5 \\
 & FPR diff. & 5.7 & 0.054 & 0.046 & -0.009 & \textbf{-0.015}$^{*}$ & 0.858 & 0.4 \\
 & Precision diff. & 5.6 & 0.028 & 0.027 & -0.001 & -0.012 & 0.858 & 0.5 \\
 & NPV diff. & 5.3 & 0.109 & 0.098 & \textbf{-0.011}$^{*}$ & \textbf{-0.011}$^{*}$ & 0.858 & 0.6 \\
\midrule
HMDA & Accuracy diff. & 5.6 & 0.037 & 0.032 & -0.005 & -0.001 & 0.871 & \textbf{1.9} \\
 & Statistical parity & 6.2 & 0.049 & 0.049 & 0.000 & 0.000 & 0.871 & \textbf{1.8} \\
 & Equal opportunity & 6.0 & 0.006 & 0.009 & 0.003 & 0.001 & 0.871 & \textbf{1.9} \\
 & Equalised odds & 5.8 & 0.024 & 0.026 & 0.003 & -0.001 & 0.871 & \textbf{1.8} \\
 & FPR diff. & 5.9 & 0.023 & 0.025 & 0.002 & -0.001 & 0.871 & \textbf{1.8} \\
 & Precision diff. & 5.2 & 0.060 & 0.059 & -0.001 & -0.001 & 0.871 & \textbf{2.0} \\
 & NPV diff. & 5.0 & 0.084 & 0.111 & 0.027 & 0.000 & 0.871 & \textbf{2.1} \\
\midrule
LSAC & Accuracy diff. & 3.5 & 0.222 & 0.235 & 0.013 & -0.006 & 0.908 & 0.5 \\
 & Statistical parity & 7.6 & 0.284 & 0.206 & \textbf{-0.078}$^{*}$ & \textbf{-0.076}$^{*}$ & 0.908 & 0.2 \\
 & Equal opportunity & 6.3 & 0.168 & 0.127 & -0.040 & \textbf{-0.051}$^{*}$ & 0.908 & 0.3 \\
 & Equalised odds & 8.3 & 0.419 & 0.282 & \textbf{-0.137}$^{*}$ & \textbf{-0.104}$^{*}$ & 0.908 & 0.3 \\
 & FPR diff. & 8.3 & 0.419 & 0.282 & \textbf{-0.137}$^{*}$ & \textbf{-0.104}$^{*}$ & 0.908 & 0.3 \\
 & Precision diff. & 4.9 & 0.199 & 0.187 & -0.012 & -0.024 & 0.908 & 0.3 \\
 & NPV diff. & 4.4 & 0.102 & 0.126 & 0.024 & -0.014 & 0.908 & 0.3 \\
\midrule
TCRED & Accuracy diff. & 7.5 & 0.026 & 0.026 & 0.000 & -0.001 & 0.820 & 0.1 \\
 & Statistical parity & 8.4 & 0.023 & 0.019 & -0.004 & -0.004 & 0.820 & 0.1 \\
 & Equal opportunity & 5.9 & 0.024 & 0.022 & -0.002 & -0.002 & 0.820 & 0.1 \\
 & Equalised odds & 7.2 & 0.026 & 0.022 & -0.003 & -0.004 & 0.820 & 0.1 \\
 & FPR diff. & 7.9 & 0.011 & 0.010 & -0.001 & -0.001 & 0.820 & 0.2 \\
 & Precision diff. & 5.5 & 0.026 & 0.029 & 0.002 & 0.001 & 0.820 & 0.1 \\
 & NPV diff. & 7.6 & 0.026 & 0.025 & -0.001 & -0.002 & 0.820 & 0.2 \\
\bottomrule
\end{tabular}
\end{adjustbox}
\end{table}

\begin{table}[htbp]
\centering
\footnotesize
\caption{Fronts 1--2 against the full forest and against random subsets of the same size, on the tuned forest (accuracy objective, trees scored on training rows; secondary analysis). Means over 150 train-test splits (5 seeds $\times$ 30). $k$: mean number of trees kept, out of 200. $\Delta$: selected forest minus the comparison, in absolute units, so a negative $\Delta$ means the selected forest is fairer. Acc.\ cost: full-forest accuracy minus selected-forest accuracy, in accuracy points. In bold: changes with $p<0.05$ in the corrected resampled $t$-test (Nadeau and Bengio, 2003) after Holm correction over the 35 cells of this table ($^{*}$), and accuracy costs above one point (the non-inferiority margin).}
\label{tab:app_f12}
\begin{adjustbox}{max width=\textwidth}
\begin{tabular}{llrrrrrrr}
\toprule
Dataset & & Acc.\ diff. & Stat.\ parity & Equal opp. & Eq.\ odds & FPR diff. & Prec.\ diff. & NPV diff. \\
\midrule
COMPAS & $k$ & 16.7 & 27.4 & 22.6 & 21.1 & 19.0 & 13.8 & 12.1 \\
 & $\Delta$ vs forest & -0.006 & -0.007 & -0.004 & -0.003 & -0.007 & 0.000 & -0.004 \\
 & $\Delta$ vs random & -0.007 & -0.007 & -0.003 & -0.003 & -0.009 & 0.000 & -0.005 \\
 & Acc.\ cost & 0.1 & 0.2 & 0.2 & 0.2 & 0.1 & 0.1 & 0.1 \\
\midrule
Adult & $k$ & 9.6 & 15.4 & 13.9 & 12.9 & 13.2 & 13.2 & 12.3 \\
 & $\Delta$ vs forest & -0.001 & \textbf{-0.019}$^{*}$ & -0.027 & -0.021 & \textbf{-0.011}$^{*}$ & 0.000 & \textbf{-0.010}$^{*}$ \\
 & $\Delta$ vs random & -0.002 & \textbf{-0.021}$^{*}$ & -0.031 & -0.024 & \textbf{-0.014}$^{*}$ & -0.003 & \textbf{-0.009}$^{*}$ \\
 & Acc.\ cost & 0.2 & 0.1 & 0.1 & 0.1 & 0.1 & 0.1 & 0.1 \\
\midrule
HMDA & $k$ & 13.5 & 14.8 & 13.5 & 13.4 & 13.6 & 12.3 & 12.1 \\
 & $\Delta$ vs forest & -0.002 & 0.001 & 0.001 & 0.000 & 0.000 & -0.002 & 0.010 \\
 & $\Delta$ vs random & -0.001 & 0.001 & 0.000 & -0.001 & -0.001 & -0.001 & 0.000 \\
 & Acc.\ cost & 0.6 & 0.6 & 0.5 & 0.5 & 0.6 & 0.6 & 0.7 \\
\midrule
LSAC & $k$ & 8.2 & 17.6 & 14.6 & 19.3 & 19.3 & 11.2 & 10.1 \\
 & $\Delta$ vs forest & 0.005 & \textbf{-0.074}$^{*}$ & \textbf{-0.043}$^{*}$ & \textbf{-0.113}$^{*}$ & \textbf{-0.113}$^{*}$ & -0.015 & 0.004 \\
 & $\Delta$ vs random & -0.005 & \textbf{-0.072}$^{*}$ & \textbf{-0.048}$^{*}$ & \textbf{-0.099}$^{*}$ & \textbf{-0.099}$^{*}$ & -0.022 & -0.012 \\
 & Acc.\ cost & 0.2 & 0.1 & 0.1 & 0.1 & 0.1 & 0.2 & 0.1 \\
\midrule
TCRED & $k$ & 17.2 & 18.8 & 13.7 & 15.5 & 18.1 & 12.9 & 17.1 \\
 & $\Delta$ vs forest & 0.000 & -0.004 & -0.002 & -0.003 & -0.001 & 0.001 & -0.001 \\
 & $\Delta$ vs random & 0.000 & -0.004 & -0.002 & -0.003 & -0.001 & 0.000 & -0.001 \\
 & Acc.\ cost & 0.0 & 0.1 & 0.1 & 0.1 & 0.1 & 0.0 & 0.0 \\
\bottomrule
\end{tabular}
\end{adjustbox}
\end{table}

\begin{table}[htbp]
\centering
\footnotesize
\caption{Fronts 1--3 against the full forest and against random subsets of the same size, on the tuned forest (accuracy objective, trees scored on training rows; secondary analysis). Means over 150 train-test splits (5 seeds $\times$ 30). $k$: mean number of trees kept, out of 200. $\Delta$: selected forest minus the comparison, in absolute units, so a negative $\Delta$ means the selected forest is fairer. Acc.\ cost: full-forest accuracy minus selected-forest accuracy, in accuracy points. In bold: changes with $p<0.05$ in the corrected resampled $t$-test (Nadeau and Bengio, 2003) after Holm correction over the 35 cells of this table ($^{*}$), and accuracy costs above one point (the non-inferiority margin).}
\label{tab:app_f13}
\begin{adjustbox}{max width=\textwidth}
\begin{tabular}{llrrrrrrr}
\toprule
Dataset & & Acc.\ diff. & Stat.\ parity & Equal opp. & Eq.\ odds & FPR diff. & Prec.\ diff. & NPV diff. \\
\midrule
COMPAS & $k$ & 26.3 & 43.3 & 35.7 & 33.8 & 30.1 & 21.7 & 19.2 \\
 & $\Delta$ vs forest & -0.005 & -0.005 & -0.003 & -0.001 & -0.007 & 0.000 & -0.004 \\
 & $\Delta$ vs random & -0.005 & -0.004 & -0.003 & -0.001 & -0.007 & 0.000 & -0.005 \\
 & Acc.\ cost & 0.1 & 0.1 & 0.2 & 0.1 & 0.1 & 0.1 & 0.0 \\
\midrule
Adult & $k$ & 15.8 & 25.1 & 22.6 & 21.2 & 21.5 & 21.9 & 20.6 \\
 & $\Delta$ vs forest & -0.001 & \textbf{-0.018}$^{*}$ & -0.026 & -0.021 & \textbf{-0.011}$^{*}$ & -0.001 & \textbf{-0.009}$^{*}$ \\
 & $\Delta$ vs random & -0.002 & \textbf{-0.019}$^{*}$ & -0.028 & -0.022 & \textbf{-0.012}$^{*}$ & -0.002 & \textbf{-0.008}$^{*}$ \\
 & Acc.\ cost & 0.0 & 0.0 & 0.0 & 0.0 & 0.1 & 0.0 & 0.0 \\
\midrule
HMDA & $k$ & 22.3 & 25.3 & 22.5 & 22.3 & 22.8 & 20.7 & 19.9 \\
 & $\Delta$ vs forest & -0.001 & 0.001 & 0.000 & 0.000 & 0.000 & -0.001 & 0.006 \\
 & $\Delta$ vs random & 0.000 & 0.001 & 0.000 & -0.001 & 0.000 & -0.001 & 0.001 \\
 & Acc.\ cost & 0.3 & 0.3 & 0.3 & 0.3 & 0.3 & 0.3 & 0.3 \\
\midrule
LSAC & $k$ & 14.1 & 28.4 & 23.6 & 31.6 & 31.6 & 17.9 & 16.7 \\
 & $\Delta$ vs forest & 0.002 & \textbf{-0.067}$^{*}$ & \textbf{-0.041}$^{*}$ & \textbf{-0.094}$^{*}$ & \textbf{-0.094}$^{*}$ & -0.016 & -0.003 \\
 & $\Delta$ vs random & -0.004 & \textbf{-0.067}$^{*}$ & \textbf{-0.044}$^{*}$ & \textbf{-0.086}$^{*}$ & \textbf{-0.086}$^{*}$ & -0.020 & -0.013 \\
 & Acc.\ cost & 0.1 & 0.1 & 0.1 & 0.1 & 0.1 & 0.1 & 0.1 \\
\midrule
TCRED & $k$ & 28.0 & 29.5 & 22.1 & 24.4 & 28.9 & 21.5 & 27.6 \\
 & $\Delta$ vs forest & 0.000 & -0.004 & -0.002 & -0.004 & 0.000 & 0.001 & -0.001 \\
 & $\Delta$ vs random & 0.000 & -0.004 & -0.002 & -0.004 & -0.001 & 0.001 & -0.001 \\
 & Acc.\ cost & 0.0 & 0.1 & 0.1 & 0.1 & 0.1 & 0.0 & 0.0 \\
\bottomrule
\end{tabular}
\end{adjustbox}
\end{table}

\begin{table}[htbp]
\centering
\footnotesize
\caption{Top 10\% against the full forest and against random subsets of the same size, on the tuned forest (accuracy objective, trees scored on training rows; secondary analysis). Means over 150 train-test splits (5 seeds $\times$ 30). $k$: mean number of trees kept, out of 200. $\Delta$: selected forest minus the comparison, in absolute units, so a negative $\Delta$ means the selected forest is fairer. Acc.\ cost: full-forest accuracy minus selected-forest accuracy, in accuracy points. In bold: changes with $p<0.05$ in the corrected resampled $t$-test (Nadeau and Bengio, 2003) after Holm correction over the 35 cells of this table ($^{*}$), and accuracy costs above one point (the non-inferiority margin).}
\label{tab:app_p10}
\begin{adjustbox}{max width=\textwidth}
\begin{tabular}{llrrrrrrr}
\toprule
Dataset & & Acc.\ diff. & Stat.\ parity & Equal opp. & Eq.\ odds & FPR diff. & Prec.\ diff. & NPV diff. \\
\midrule
COMPAS & $k$ & 20.0 & 20.0 & 20.0 & 20.0 & 20.0 & 20.0 & 20.0 \\
 & $\Delta$ vs forest & -0.006 & -0.010 & -0.005 & -0.002 & -0.008 & -0.001 & -0.004 \\
 & $\Delta$ vs random & -0.007 & -0.009 & -0.004 & -0.002 & -0.009 & -0.001 & -0.004 \\
 & Acc.\ cost & 0.1 & 0.3 & 0.2 & 0.1 & 0.1 & 0.0 & 0.0 \\
\midrule
Adult & $k$ & 20.0 & 20.0 & 20.0 & 20.0 & 20.0 & 20.0 & 20.0 \\
 & $\Delta$ vs forest & -0.001 & \textbf{-0.019}$^{*}$ & -0.026 & -0.021 & \textbf{-0.011}$^{*}$ & -0.001 & \textbf{-0.008}$^{*}$ \\
 & $\Delta$ vs random & -0.002 & \textbf{-0.020}$^{*}$ & -0.029 & \textbf{-0.022}$^{*}$ & \textbf{-0.013}$^{*}$ & -0.002 & \textbf{-0.008}$^{*}$ \\
 & Acc.\ cost & 0.0 & 0.1 & 0.0 & 0.1 & 0.1 & 0.0 & 0.0 \\
\midrule
HMDA & $k$ & 20.0 & 20.0 & 20.0 & 20.0 & 20.0 & 20.0 & 20.0 \\
 & $\Delta$ vs forest & -0.001 & 0.001 & 0.000 & 0.000 & -0.001 & -0.001 & 0.006 \\
 & $\Delta$ vs random & 0.000 & 0.000 & 0.000 & -0.001 & -0.002 & -0.001 & 0.001 \\
 & Acc.\ cost & 0.3 & 0.3 & 0.3 & 0.3 & 0.3 & 0.3 & 0.3 \\
\midrule
LSAC & $k$ & 20.0 & 20.0 & 20.0 & 20.0 & 20.0 & 20.0 & 20.0 \\
 & $\Delta$ vs forest & 0.002 & \textbf{-0.072}$^{*}$ & \textbf{-0.042}$^{*}$ & \textbf{-0.109}$^{*}$ & \textbf{-0.109}$^{*}$ & -0.017 & -0.001 \\
 & $\Delta$ vs random & -0.002 & \textbf{-0.072}$^{*}$ & \textbf{-0.045}$^{*}$ & \textbf{-0.096}$^{*}$ & \textbf{-0.096}$^{*}$ & -0.020 & -0.008 \\
 & Acc.\ cost & 0.0 & 0.1 & 0.1 & 0.1 & 0.1 & 0.1 & 0.1 \\
\midrule
TCRED & $k$ & 20.0 & 20.0 & 20.0 & 20.0 & 20.0 & 20.0 & 20.0 \\
 & $\Delta$ vs forest & 0.000 & -0.004 & -0.002 & -0.004 & 0.000 & 0.001 & -0.001 \\
 & $\Delta$ vs random & 0.000 & -0.004 & -0.002 & -0.003 & 0.000 & 0.001 & -0.001 \\
 & Acc.\ cost & 0.0 & 0.1 & 0.1 & 0.1 & 0.1 & 0.0 & 0.0 \\
\bottomrule
\end{tabular}
\end{adjustbox}
\end{table}

\begin{table}[htbp]
\centering
\footnotesize
\caption{Top 30\% against the full forest and against random subsets of the same size, on the tuned forest (accuracy objective, trees scored on training rows; secondary analysis). Means over 150 train-test splits (5 seeds $\times$ 30). $k$: mean number of trees kept, out of 200. $\Delta$: selected forest minus the comparison, in absolute units, so a negative $\Delta$ means the selected forest is fairer. Acc.\ cost: full-forest accuracy minus selected-forest accuracy, in accuracy points. In bold: changes with $p<0.05$ in the corrected resampled $t$-test (Nadeau and Bengio, 2003) after Holm correction over the 35 cells of this table ($^{*}$), and accuracy costs above one point (the non-inferiority margin).}
\label{tab:app_p30}
\begin{adjustbox}{max width=\textwidth}
\begin{tabular}{llrrrrrrr}
\toprule
Dataset & & Acc.\ diff. & Stat.\ parity & Equal opp. & Eq.\ odds & FPR diff. & Prec.\ diff. & NPV diff. \\
\midrule
COMPAS & $k$ & 60.0 & 60.0 & 60.0 & 60.0 & 60.0 & 60.0 & 60.0 \\
 & $\Delta$ vs forest & -0.003 & -0.004 & -0.001 & 0.000 & -0.006 & 0.000 & -0.001 \\
 & $\Delta$ vs random & -0.004 & -0.004 & -0.001 & 0.000 & -0.006 & 0.000 & -0.001 \\
 & Acc.\ cost & 0.1 & 0.0 & 0.1 & 0.1 & -0.0 & -0.0 & 0.0 \\
\midrule
Adult & $k$ & 60.0 & 60.0 & 60.0 & 60.0 & 60.0 & 60.0 & 60.0 \\
 & $\Delta$ vs forest & -0.001 & \textbf{-0.013}$^{*}$ & -0.024 & -0.017 & \textbf{-0.008}$^{*}$ & -0.001 & \textbf{-0.006}$^{*}$ \\
 & $\Delta$ vs random & -0.001 & \textbf{-0.014}$^{*}$ & -0.025 & -0.017 & \textbf{-0.009}$^{*}$ & -0.001 & \textbf{-0.006}$^{*}$ \\
 & Acc.\ cost & -0.0 & 0.0 & -0.0 & 0.0 & 0.0 & -0.0 & -0.0 \\
\midrule
HMDA & $k$ & 60.0 & 60.0 & 60.0 & 60.0 & 60.0 & 60.0 & 60.0 \\
 & $\Delta$ vs forest & -0.001 & 0.001 & 0.000 & 0.000 & 0.000 & 0.000 & 0.002 \\
 & $\Delta$ vs random & -0.001 & 0.001 & 0.000 & 0.000 & -0.001 & -0.001 & 0.001 \\
 & Acc.\ cost & 0.1 & 0.1 & 0.1 & 0.1 & 0.0 & 0.0 & 0.1 \\
\midrule
LSAC & $k$ & 60.0 & 60.0 & 60.0 & 60.0 & 60.0 & 60.0 & 60.0 \\
 & $\Delta$ vs forest & 0.000 & \textbf{-0.051}$^{*}$ & \textbf{-0.032}$^{*}$ & -0.073 & -0.073 & -0.014 & -0.002 \\
 & $\Delta$ vs random & -0.001 & \textbf{-0.051}$^{*}$ & \textbf{-0.033}$^{*}$ & -0.071 & -0.071 & -0.014 & -0.007 \\
 & Acc.\ cost & 0.0 & 0.0 & 0.0 & 0.0 & 0.0 & 0.1 & 0.0 \\
\midrule
TCRED & $k$ & 60.0 & 60.0 & 60.0 & 60.0 & 60.0 & 60.0 & 60.0 \\
 & $\Delta$ vs forest & 0.000 & -0.004 & -0.002 & -0.003 & 0.000 & 0.000 & 0.000 \\
 & $\Delta$ vs random & 0.000 & -0.004 & -0.002 & -0.003 & 0.000 & 0.000 & -0.001 \\
 & Acc.\ cost & -0.0 & 0.0 & 0.0 & 0.0 & 0.0 & -0.0 & 0.0 \\
\bottomrule
\end{tabular}
\end{adjustbox}
\end{table}

\begin{table}[htbp]
\centering
\footnotesize
\caption{Top 50\% against the full forest and against random subsets of the same size, on the tuned forest (accuracy objective, trees scored on training rows; secondary analysis). Means over 150 train-test splits (5 seeds $\times$ 30). $k$: mean number of trees kept, out of 200. $\Delta$: selected forest minus the comparison, in absolute units, so a negative $\Delta$ means the selected forest is fairer. Acc.\ cost: full-forest accuracy minus selected-forest accuracy, in accuracy points. In bold: changes with $p<0.05$ in the corrected resampled $t$-test (Nadeau and Bengio, 2003) after Holm correction over the 35 cells of this table ($^{*}$), and accuracy costs above one point (the non-inferiority margin).}
\label{tab:app_p50}
\begin{adjustbox}{max width=\textwidth}
\begin{tabular}{llrrrrrrr}
\toprule
Dataset & & Acc.\ diff. & Stat.\ parity & Equal opp. & Eq.\ odds & FPR diff. & Prec.\ diff. & NPV diff. \\
\midrule
COMPAS & $k$ & 100.0 & 100.0 & 100.0 & 100.0 & 100.0 & 100.0 & 100.0 \\
 & $\Delta$ vs forest & -0.002 & -0.003 & 0.000 & 0.000 & -0.004 & 0.000 & -0.001 \\
 & $\Delta$ vs random & -0.002 & -0.003 & 0.000 & 0.001 & -0.004 & 0.000 & -0.001 \\
 & Acc.\ cost & 0.0 & -0.0 & 0.1 & 0.0 & -0.1 & -0.0 & -0.0 \\
\midrule
Adult & $k$ & 100.0 & 100.0 & 100.0 & 100.0 & 100.0 & 100.0 & 100.0 \\
 & $\Delta$ vs forest & 0.000 & \textbf{-0.009}$^{*}$ & -0.019 & -0.012 & \textbf{-0.006}$^{*}$ & -0.002 & \textbf{-0.004}$^{*}$ \\
 & $\Delta$ vs random & -0.001 & \textbf{-0.009}$^{*}$ & -0.019 & -0.012 & \textbf{-0.006}$^{*}$ & -0.002 & \textbf{-0.004}$^{*}$ \\
 & Acc.\ cost & -0.0 & -0.0 & -0.0 & -0.0 & 0.0 & -0.0 & -0.0 \\
\midrule
HMDA & $k$ & 100.0 & 100.0 & 100.0 & 100.0 & 100.0 & 100.0 & 100.0 \\
 & $\Delta$ vs forest & 0.000 & 0.000 & 0.000 & 0.000 & 0.000 & 0.000 & 0.000 \\
 & $\Delta$ vs random & -0.001 & 0.000 & 0.000 & 0.000 & 0.000 & -0.001 & 0.000 \\
 & Acc.\ cost & 0.0 & 0.0 & 0.0 & -0.0 & 0.0 & 0.0 & 0.0 \\
\midrule
LSAC & $k$ & 100.0 & 100.0 & 100.0 & 100.0 & 100.0 & 100.0 & 100.0 \\
 & $\Delta$ vs forest & 0.001 & \textbf{-0.037}$^{*}$ & -0.024 & -0.049 & -0.049 & -0.009 & -0.002 \\
 & $\Delta$ vs random & 0.000 & \textbf{-0.037}$^{*}$ & \textbf{-0.024}$^{*}$ & -0.049 & -0.049 & -0.009 & -0.006 \\
 & Acc.\ cost & 0.0 & 0.0 & 0.0 & 0.0 & 0.0 & 0.0 & 0.0 \\
\midrule
TCRED & $k$ & 100.0 & 100.0 & 100.0 & 100.0 & 100.0 & 100.0 & 100.0 \\
 & $\Delta$ vs forest & 0.000 & -0.003 & -0.002 & -0.003 & 0.000 & 0.000 & 0.000 \\
 & $\Delta$ vs random & 0.000 & -0.003 & -0.002 & -0.003 & 0.000 & 0.000 & 0.000 \\
 & Acc.\ cost & -0.0 & 0.0 & 0.0 & 0.0 & 0.0 & -0.0 & -0.0 \\
\bottomrule
\end{tabular}
\end{adjustbox}
\end{table}

\begin{table}[htbp]
\centering
\footnotesize
\caption{Front~1 with the balanced-accuracy objective against the full forest and against random subsets of the same size, on the tuned forest (trees scored on training rows; secondary analysis). Means over 150 train-test splits (5 seeds $\times$ 30). $k$: mean number of trees kept, out of 200. $\Delta$: selected forest minus the comparison, in absolute units, so a negative $\Delta$ means the selected forest is fairer. Acc.\ cost: full-forest accuracy minus selected-forest accuracy, in accuracy points. In bold: changes with $p<0.05$ in the corrected resampled $t$-test (Nadeau and Bengio, 2003) after Holm correction over the 35 cells of this table ($^{*}$), and accuracy costs above one point (the non-inferiority margin). The accuracy cost is in points of plain accuracy.}
\label{tab:app_ba}
\begin{adjustbox}{max width=\textwidth}
\begin{tabular}{llrrrrrrr}
\toprule
Dataset & & Acc.\ diff. & Stat.\ parity & Equal opp. & Eq.\ odds & FPR diff. & Prec.\ diff. & NPV diff. \\
\midrule
COMPAS & $k$ & 4.3 & 17.6 & 8.5 & 9.8 & 13.0 & 9.3 & 3.3 \\
 & $\Delta$ vs forest & -0.014 & -0.003 & -0.007 & 0.000 & -0.002 & 0.001 & -0.009 \\
 & $\Delta$ vs random & -0.017 & -0.003 & -0.005 & 0.000 & -0.003 & 0.000 & -0.016 \\
 & Acc.\ cost & 0.4 & 0.3 & 0.5 & 0.4 & 0.1 & 0.0 & 0.4 \\
\midrule
Adult & $k$ & 5.2 & 11.1 & 6.9 & 9.4 & 9.8 & 4.7 & 3.1 \\
 & $\Delta$ vs forest & 0.001 & \textbf{-0.012}$^{*}$ & -0.020 & -0.016 & -0.004 & 0.001 & \textbf{-0.014}$^{*}$ \\
 & $\Delta$ vs random & -0.001 & \textbf{-0.014}$^{*}$ & -0.029 & -0.021 & -0.007 & -0.014 & \textbf{-0.015}$^{*}$ \\
 & Acc.\ cost & 0.6 & 0.2 & 0.4 & 0.2 & 0.2 & 0.8 & \textbf{1.3} \\
\midrule
HMDA & $k$ & 5.1 & 6.4 & 5.9 & 6.0 & 5.9 & 4.9 & 5.7 \\
 & $\Delta$ vs forest & -0.005 & 0.000 & 0.002 & 0.000 & 0.001 & -0.001 & 0.022 \\
 & $\Delta$ vs random & -0.001 & 0.001 & 0.001 & -0.003 & -0.001 & -0.001 & -0.003 \\
 & Acc.\ cost & \textbf{2.3} & \textbf{1.7} & \textbf{1.9} & \textbf{1.8} & \textbf{2.0} & \textbf{2.4} & \textbf{1.9} \\
\midrule
LSAC & $k$ & 5.0 & 13.1 & 11.9 & 9.1 & 9.1 & 3.2 & 7.0 \\
 & $\Delta$ vs forest & 0.009 & -0.045 & -0.019 & -0.097 & -0.097 & -0.019 & 0.018 \\
 & $\Delta$ vs random & -0.005 & -0.043 & -0.024 & -0.067 & -0.067 & -0.035 & -0.009 \\
 & Acc.\ cost & 0.4 & 0.2 & 0.2 & 0.3 & 0.3 & 0.7 & 0.3 \\
\midrule
TCRED & $k$ & 5.5 & 13.3 & 8.7 & 10.3 & 11.1 & 5.8 & 4.0 \\
 & $\Delta$ vs forest & -0.001 & -0.001 & 0.001 & -0.001 & 0.001 & 0.001 & -0.003 \\
 & $\Delta$ vs random & -0.002 & -0.001 & 0.001 & -0.001 & 0.001 & 0.000 & -0.004 \\
 & Acc.\ cost & 0.5 & 0.1 & 0.2 & 0.1 & 0.1 & 0.3 & 0.6 \\
\bottomrule
\end{tabular}
\end{adjustbox}
\end{table}

\begin{table}[htbp]
\centering
\footnotesize
\caption{Front~1 with trees scored on their out-of-bag rows, against the full forest and against random subsets of the same size, on the same tuned forests and splits as Table 6 of the paper (accuracy objective). Means over 150 train-test splits (5 seeds $\times$ 30). $k$: mean number of trees kept, out of 200. $\Delta$: selected forest minus the comparison, in absolute units, so a negative $\Delta$ means the selected forest is fairer. Acc.\ cost: full-forest accuracy minus selected-forest accuracy, in accuracy points. In bold: changes with $p<0.05$ in the corrected resampled $t$-test (Nadeau and Bengio, 2003) after Holm correction over the 35 cells of this table ($^{*}$), and accuracy costs above one point (the non-inferiority margin).}
\label{tab:primary_oob}
\begin{adjustbox}{max width=\textwidth}
\begin{tabular}{llrrrrrrr}
\toprule
Dataset & & Acc.\ diff. & Stat.\ parity & Equal opp. & Eq.\ odds & FPR diff. & Prec.\ diff. & NPV diff. \\
\midrule
COMPAS & $k$ & 5.5 & 8.8 & 6.9 & 6.5 & 5.9 & 5.7 & 4.7 \\
 & $\Delta$ vs forest & -0.002 & -0.006 & -0.002 & -0.001 & -0.006 & 0.001 & 0.000 \\
 & $\Delta$ vs random & -0.004 & -0.005 & 0.000 & 0.000 & -0.008 & -0.001 & -0.005 \\
 & Acc.\ cost & 0.3 & 0.3 & 0.4 & 0.3 & 0.4 & 0.3 & 0.3 \\
\midrule
Adult & $k$ & 4.2 & 6.0 & 5.8 & 5.1 & 5.0 & 5.6 & 5.1 \\
 & $\Delta$ vs forest & 0.000 & \textbf{-0.017}$^{*}$ & -0.020 & -0.016 & -0.008 & 0.005 & -0.008 \\
 & $\Delta$ vs random & -0.003 & \textbf{-0.022}$^{*}$ & -0.030 & \textbf{-0.026}$^{*}$ & \textbf{-0.016}$^{*}$ & -0.007 & \textbf{-0.008}$^{*}$ \\
 & Acc.\ cost & 0.7 & 0.4 & 0.5 & 0.5 & 0.6 & 0.5 & 0.6 \\
\midrule
HMDA & $k$ & 5.6 & 6.5 & 5.9 & 6.0 & 5.9 & 5.7 & 5.7 \\
 & $\Delta$ vs forest & -0.004 & 0.001 & 0.003 & 0.003 & 0.003 & -0.001 & 0.026 \\
 & $\Delta$ vs random & -0.001 & 0.001 & 0.001 & 0.000 & 0.001 & -0.001 & 0.000 \\
 & Acc.\ cost & \textbf{2.0} & \textbf{1.6} & \textbf{1.9} & \textbf{1.8} & \textbf{1.8} & \textbf{2.1} & \textbf{2.0} \\
\midrule
LSAC & $k$ & 4.3 & 6.3 & 5.4 & 6.9 & 7.0 & 5.1 & 5.0 \\
 & $\Delta$ vs forest & 0.014 & \textbf{-0.079}$^{*}$ & -0.034 & \textbf{-0.131}$^{*}$ & \textbf{-0.130}$^{*}$ & -0.005 & 0.027 \\
 & $\Delta$ vs random & -0.002 & \textbf{-0.077}$^{*}$ & -0.046 & -0.094 & -0.093 & -0.017 & -0.008 \\
 & Acc.\ cost & 0.3 & 0.3 & 0.3 & 0.3 & 0.3 & 0.3 & 0.3 \\
\midrule
TCRED & $k$ & 5.8 & 6.0 & 5.6 & 5.7 & 5.8 & 5.8 & 5.7 \\
 & $\Delta$ vs forest & 0.001 & -0.003 & -0.001 & -0.003 & 0.000 & -0.001 & 0.000 \\
 & $\Delta$ vs random & 0.000 & -0.002 & -0.001 & -0.003 & -0.001 & -0.001 & -0.001 \\
 & Acc.\ cost & 0.1 & 0.2 & 0.2 & 0.2 & 0.2 & 0.1 & 0.1 \\
\bottomrule
\end{tabular}
\end{adjustbox}
\end{table}

\begin{table}[htbp]
\centering
\small
\caption{Front~1 against two established methods on the same tuned forest and the same splits (accuracy objective). Group thresholds: Hardt et al. (2016), fitted on out-of-bag vote shares, available for four measures. Reweighing: Kamiran and Calders (2012), same bootstrap samples and tree seeds. Dominates: share of splits where Front~1 is at least as good on both accuracy and violation and better on one; Dominated: the reverse.}
\label{tab:baselines}
\begin{adjustbox}{max width=\textwidth}
\begin{tabular}{lllrrrrrr}
\toprule
Dataset & Fairness measure & Method & Front~1 acc. & Method acc. & Front~1 viol. & Method viol. & Dominates & Dominated \\
\midrule
COMPAS & Accuracy diff. & Reweighing & 0.738 & 0.739 & 0.038 & 0.048 & 0.33 & 0.14 \\
 & Statistical parity & Group thresholds & 0.736 & 0.706 & 0.224 & 0.026 & 0.00 & 0.01 \\
 & Statistical parity & Reweighing & 0.736 & 0.739 & 0.224 & 0.233 & 0.28 & 0.18 \\
 & Equal opportunity & Group thresholds & 0.736 & 0.727 & 0.137 & 0.039 & 0.03 & 0.09 \\
 & Equal opportunity & Reweighing & 0.736 & 0.739 & 0.137 & 0.142 & 0.23 & 0.27 \\
 & Equalised odds & Group thresholds & 0.737 & 0.725 & 0.144 & 0.048 & 0.01 & 0.07 \\
 & Equalised odds & Reweighing & 0.737 & 0.739 & 0.144 & 0.147 & 0.26 & 0.26 \\
 & FPR diff. & Group thresholds & 0.737 & 0.727 & 0.094 & 0.032 & 0.07 & 0.14 \\
 & FPR diff. & Reweighing & 0.737 & 0.739 & 0.094 & 0.102 & 0.24 & 0.24 \\
 & Precision diff. & Reweighing & 0.738 & 0.739 & 0.158 & 0.158 & 0.24 & 0.38 \\
 & NPV diff. & Reweighing & 0.739 & 0.739 & 0.163 & 0.168 & 0.35 & 0.21 \\
\midrule
Adult & Accuracy diff. & Reweighing & 0.850 & 0.854 & 0.107 & 0.103 & 0.06 & 0.61 \\
 & Statistical parity & Group thresholds & 0.854 & 0.839 & 0.140 & 0.008 & 0.00 & 0.00 \\
 & Statistical parity & Reweighing & 0.854 & 0.854 & 0.140 & 0.087 & 0.00 & 0.49 \\
 & Equal opportunity & Group thresholds & 0.854 & 0.858 & 0.033 & 0.031 & 0.03 & 0.49 \\
 & Equal opportunity & Reweighing & 0.854 & 0.854 & 0.033 & 0.143 & 0.43 & 0.01 \\
 & Equalised odds & Group thresholds & 0.853 & 0.846 & 0.051 & 0.027 & 0.06 & 0.06 \\
 & Equalised odds & Reweighing & 0.853 & 0.854 & 0.051 & 0.143 & 0.46 & 0.00 \\
 & FPR diff. & Group thresholds & 0.853 & 0.853 & 0.046 & 0.005 & 0.00 & 0.39 \\
 & FPR diff. & Reweighing & 0.853 & 0.854 & 0.046 & 0.007 & 0.00 & 0.59 \\
 & Precision diff. & Reweighing & 0.853 & 0.854 & 0.027 & 0.168 & 0.40 & 0.00 \\
 & NPV diff. & Reweighing & 0.852 & 0.854 & 0.098 & 0.140 & 0.37 & 0.00 \\
\midrule
HMDA & Accuracy diff. & Reweighing & 0.852 & 0.871 & 0.032 & 0.038 & 0.01 & 0.25 \\
 & Statistical parity & Group thresholds & 0.853 & 0.869 & 0.049 & 0.012 & 0.01 & 0.96 \\
 & Statistical parity & Reweighing & 0.853 & 0.871 & 0.049 & 0.048 & 0.00 & 0.58 \\
 & Equal opportunity & Group thresholds & 0.853 & 0.871 & 0.009 & 0.007 & 0.00 & 0.59 \\
 & Equal opportunity & Reweighing & 0.853 & 0.871 & 0.009 & 0.006 & 0.01 & 0.61 \\
 & Equalised odds & Group thresholds & 0.853 & 0.870 & 0.026 & 0.028 & 0.00 & 0.49 \\
 & Equalised odds & Reweighing & 0.853 & 0.871 & 0.026 & 0.024 & 0.00 & 0.51 \\
 & FPR diff. & Group thresholds & 0.853 & 0.871 & 0.025 & 0.027 & 0.00 & 0.41 \\
 & FPR diff. & Reweighing & 0.853 & 0.871 & 0.025 & 0.023 & 0.00 & 0.51 \\
 & Precision diff. & Reweighing & 0.851 & 0.871 & 0.059 & 0.061 & 0.00 & 0.34 \\
 & NPV diff. & Reweighing & 0.850 & 0.871 & 0.111 & 0.083 & 0.00 & 0.81 \\
\midrule
LSAC & Accuracy diff. & Reweighing & 0.903 & 0.904 & 0.235 & 0.275 & 0.53 & 0.13 \\
 & Statistical parity & Group thresholds & 0.906 & 0.903 & 0.206 & 0.006 & 0.00 & 0.15 \\
 & Statistical parity & Reweighing & 0.906 & 0.904 & 0.206 & 0.051 & 0.00 & 0.28 \\
 & Equal opportunity & Group thresholds & 0.905 & 0.903 & 0.127 & 0.007 & 0.00 & 0.20 \\
 & Equal opportunity & Reweighing & 0.905 & 0.904 & 0.127 & 0.022 & 0.00 & 0.31 \\
 & Equalised odds & Group thresholds & 0.905 & 0.902 & 0.282 & 0.012 & 0.00 & 0.12 \\
 & Equalised odds & Reweighing & 0.905 & 0.904 & 0.282 & 0.070 & 0.00 & 0.26 \\
 & FPR diff. & Group thresholds & 0.905 & 0.904 & 0.282 & 0.031 & 0.01 & 0.17 \\
 & FPR diff. & Reweighing & 0.905 & 0.904 & 0.282 & 0.069 & 0.00 & 0.26 \\
 & Precision diff. & Reweighing & 0.905 & 0.904 & 0.187 & 0.282 & 0.61 & 0.00 \\
 & NPV diff. & Reweighing & 0.905 & 0.904 & 0.126 & 0.271 & 0.50 & 0.15 \\
\midrule
TCRED & Accuracy diff. & Reweighing & 0.819 & 0.820 & 0.026 & 0.026 & 0.16 & 0.40 \\
 & Statistical parity & Group thresholds & 0.819 & 0.819 & 0.019 & 0.009 & 0.08 & 0.45 \\
 & Statistical parity & Reweighing & 0.819 & 0.820 & 0.019 & 0.023 & 0.25 & 0.09 \\
 & Equal opportunity & Group thresholds & 0.819 & 0.820 & 0.022 & 0.025 & 0.15 & 0.29 \\
 & Equal opportunity & Reweighing & 0.819 & 0.820 & 0.022 & 0.024 & 0.18 & 0.29 \\
 & Equalised odds & Group thresholds & 0.819 & 0.817 & 0.022 & 0.026 & 0.47 & 0.11 \\
 & Equalised odds & Reweighing & 0.819 & 0.820 & 0.022 & 0.026 & 0.16 & 0.25 \\
 & FPR diff. & Group thresholds & 0.819 & 0.820 & 0.010 & 0.006 & 0.11 & 0.52 \\
 & FPR diff. & Reweighing & 0.819 & 0.820 & 0.010 & 0.011 & 0.14 & 0.31 \\
 & Precision diff. & Reweighing & 0.819 & 0.820 & 0.029 & 0.026 & 0.19 & 0.37 \\
 & NPV diff. & Reweighing & 0.819 & 0.820 & 0.025 & 0.026 & 0.25 & 0.25 \\
\bottomrule
\end{tabular}
\end{adjustbox}
\end{table}

\begin{table}[htbp]
\centering
\footnotesize
\caption{Change in each fairness measure when Front~1 is selected for one of them, against the full forest (tuned forest, accuracy objective, trees scored on training rows, means over 150 splits; exploratory). Rows: the measure used for selection; the first row of each dataset gives the violation of the full forest. Columns: the measure evaluated. Negative values are fairer. Shaded: the targeted measure, as in Table 6 of the paper. In bold with $^{*}$: $p<0.05$ in the corrected resampled $t$-test, after Holm correction over the 35 targeted cells or the 210 untargeted cells.}
\label{tab:cross_f1}
\begin{adjustbox}{max width=\textwidth}
\begin{tabular}{llrrrrrrr}
\toprule
Dataset & Selected for & Acc.\ diff. & Stat.\ parity & Equal opp. & Eq.\ odds & FPR diff. & Prec.\ diff. & NPV diff. \\
\midrule
COMPAS & Full forest & 0.046 & 0.235 & 0.142 & 0.147 & 0.103 & 0.159 & 0.167 \\
 & Acc.\ diff. & \cellcolor{gray!15}-0.008 & 0.010 & -0.005 & 0.002 & 0.020 & 0.004 & -0.006 \\
 & Stat.\ parity & 0.011 & \cellcolor{gray!15}-0.011 & -0.006 & -0.006 & -0.009 & -0.006 & 0.011 \\
 & Equal opp. & -0.001 & -0.001 & \cellcolor{gray!15}-0.005 & -0.002 & 0.004 & 0.005 & 0.002 \\
 & Eq.\ odds & 0.002 & -0.004 & -0.005 & \cellcolor{gray!15}-0.004 & 0.000 & 0.002 & 0.005 \\
 & FPR diff. & 0.009 & -0.007 & 0.002 & 0.000 & \cellcolor{gray!15}-0.009 & -0.007 & 0.008 \\
 & Prec.\ diff. & 0.006 & -0.009 & -0.002 & -0.003 & -0.010 & \cellcolor{gray!15}-0.001 & 0.007 \\
 & NPV diff. & -0.005 & 0.007 & -0.005 & 0.000 & 0.015 & 0.002 & \cellcolor{gray!15}-0.004 \\
\midrule
Adult & Full forest & 0.107 & 0.159 & 0.057 & 0.069 & 0.054 & 0.028 & 0.109 \\
 & Acc.\ diff. & \cellcolor{gray!15}0.000 & 0.006 & 0.018 & 0.014 & 0.007 & 0.020 & -0.001 \\
 & Stat.\ parity & 0.001 & \cellcolor{gray!15}\textbf{-0.019}$^{*}$ & -0.027 & -0.021 & \textbf{-0.011}$^{*}$ & 0.031 & \textbf{0.009}$^{*}$ \\
 & Equal opp. & 0.002 & -0.009 & \cellcolor{gray!15}-0.024 & -0.014 & -0.004 & 0.021 & 0.006 \\
 & Eq.\ odds & 0.001 & -0.014 & -0.023 & \cellcolor{gray!15}-0.017 & -0.008 & 0.031 & 0.008 \\
 & FPR diff. & 0.001 & -0.016 & -0.023 & -0.017 & \cellcolor{gray!15}-0.009 & 0.030 & 0.008 \\
 & Prec.\ diff. & 0.002 & \textbf{0.017}$^{*}$ & 0.042 & 0.034 & \textbf{0.014}$^{*}$ & \cellcolor{gray!15}-0.001 & -0.006 \\
 & NPV diff. & 0.000 & \textbf{0.026}$^{*}$ & \textbf{0.059}$^{*}$ & 0.049 & \textbf{0.020}$^{*}$ & 0.003 & \cellcolor{gray!15}\textbf{-0.011}$^{*}$ \\
\midrule
HMDA & Full forest & 0.037 & 0.049 & 0.006 & 0.024 & 0.023 & 0.060 & 0.084 \\
 & Acc.\ diff. & \cellcolor{gray!15}-0.005 & 0.000 & 0.002 & 0.003 & 0.003 & -0.001 & 0.027 \\
 & Stat.\ parity & -0.003 & \cellcolor{gray!15}0.000 & 0.002 & 0.001 & 0.000 & -0.001 & 0.021 \\
 & Equal opp. & -0.003 & 0.000 & \cellcolor{gray!15}0.003 & 0.002 & 0.002 & 0.000 & 0.023 \\
 & Eq.\ odds & -0.004 & 0.000 & 0.003 & \cellcolor{gray!15}0.003 & 0.002 & -0.001 & 0.022 \\
 & FPR diff. & -0.003 & 0.000 & 0.002 & 0.002 & \cellcolor{gray!15}0.002 & 0.000 & 0.021 \\
 & Prec.\ diff. & -0.005 & 0.000 & 0.002 & 0.004 & 0.003 & \cellcolor{gray!15}-0.001 & 0.027 \\
 & NPV diff. & -0.005 & 0.000 & 0.002 & 0.001 & 0.000 & -0.001 & \cellcolor{gray!15}0.027 \\
\midrule
LSAC & Full forest & 0.222 & 0.284 & 0.168 & 0.419 & 0.419 & 0.199 & 0.102 \\
 & Acc.\ diff. & \cellcolor{gray!15}0.013 & 0.017 & 0.028 & -0.032 & -0.033 & 0.006 & 0.048 \\
 & Stat.\ parity & 0.019 & \cellcolor{gray!15}\textbf{-0.078}$^{*}$ & -0.047 & \textbf{-0.136}$^{*}$ & \textbf{-0.136}$^{*}$ & 0.035 & 0.033 \\
 & Equal opp. & 0.017 & -0.069 & \cellcolor{gray!15}-0.040 & -0.126 & -0.126 & 0.032 & 0.041 \\
 & Eq.\ odds & 0.018 & \textbf{-0.073}$^{*}$ & -0.043 & \cellcolor{gray!15}\textbf{-0.137}$^{*}$ & \textbf{-0.137}$^{*}$ & 0.033 & 0.042 \\
 & FPR diff. & 0.018 & \textbf{-0.073}$^{*}$ & -0.043 & \textbf{-0.137}$^{*}$ & \cellcolor{gray!15}\textbf{-0.137}$^{*}$ & 0.033 & 0.042 \\
 & Prec.\ diff. & 0.009 & 0.059 & 0.059 & 0.026 & 0.026 & \cellcolor{gray!15}-0.012 & 0.028 \\
 & NPV diff. & 0.013 & 0.021 & 0.030 & -0.016 & -0.016 & 0.004 & \cellcolor{gray!15}0.024 \\
\midrule
TCRED & Full forest & 0.026 & 0.023 & 0.024 & 0.026 & 0.011 & 0.026 & 0.026 \\
 & Acc.\ diff. & \cellcolor{gray!15}0.000 & 0.002 & 0.002 & 0.002 & 0.001 & 0.000 & 0.000 \\
 & Stat.\ parity & 0.003 & \cellcolor{gray!15}-0.004 & -0.003 & -0.004 & -0.001 & 0.001 & 0.003 \\
 & Equal opp. & 0.002 & -0.003 & \cellcolor{gray!15}-0.002 & -0.002 & -0.001 & 0.001 & 0.002 \\
 & Eq.\ odds & 0.003 & -0.004 & -0.003 & \cellcolor{gray!15}-0.003 & -0.001 & 0.002 & 0.003 \\
 & FPR diff. & 0.002 & -0.003 & -0.003 & -0.003 & \cellcolor{gray!15}-0.001 & -0.001 & 0.002 \\
 & Prec.\ diff. & 0.001 & -0.001 & 0.001 & 0.000 & 0.000 & \cellcolor{gray!15}0.002 & 0.001 \\
 & NPV diff. & 0.000 & 0.003 & 0.003 & 0.003 & 0.002 & 0.001 & \cellcolor{gray!15}-0.001 \\
\bottomrule
\end{tabular}
\end{adjustbox}
\end{table}

\begin{table}[htbp]
\centering
\footnotesize
\caption{Change in each fairness measure when Fronts~1--3 are selected for one of them, against the full forest (tuned forest, accuracy objective, trees scored on training rows, means over 150 splits; exploratory). Rows: the measure used for selection; the first row of each dataset gives the violation of the full forest. Columns: the measure evaluated. Negative values are fairer. Shaded: the targeted measure, as in Table~\ref{tab:app_f13}. In bold with $^{*}$: $p<0.05$ in the corrected resampled $t$-test, after Holm correction over the 35 targeted cells or the 210 untargeted cells.}
\label{tab:cross_f13}
\begin{adjustbox}{max width=\textwidth}
\begin{tabular}{llrrrrrrr}
\toprule
Dataset & Selected for & Acc.\ diff. & Stat.\ parity & Equal opp. & Eq.\ odds & FPR diff. & Prec.\ diff. & NPV diff. \\
\midrule
COMPAS & Full forest & 0.046 & 0.235 & 0.142 & 0.147 & 0.103 & 0.159 & 0.167 \\
 & Acc.\ diff. & \cellcolor{gray!15}-0.005 & 0.008 & -0.005 & -0.001 & 0.017 & 0.001 & -0.004 \\
 & Stat.\ parity & 0.006 & \cellcolor{gray!15}-0.005 & -0.001 & -0.001 & -0.005 & -0.004 & 0.005 \\
 & Equal opp. & -0.001 & -0.001 & \cellcolor{gray!15}-0.003 & -0.002 & 0.002 & 0.004 & 0.000 \\
 & Eq.\ odds & 0.000 & -0.002 & -0.002 & \cellcolor{gray!15}-0.001 & -0.001 & 0.001 & 0.002 \\
 & FPR diff. & 0.006 & -0.004 & 0.002 & 0.000 & \cellcolor{gray!15}-0.007 & -0.005 & 0.005 \\
 & Prec.\ diff. & 0.003 & -0.005 & 0.000 & -0.001 & -0.008 & \cellcolor{gray!15}0.000 & 0.003 \\
 & NPV diff. & -0.005 & 0.007 & -0.003 & 0.001 & 0.013 & 0.001 & \cellcolor{gray!15}-0.004 \\
\midrule
Adult & Full forest & 0.107 & 0.159 & 0.057 & 0.069 & 0.054 & 0.028 & 0.109 \\
 & Acc.\ diff. & \cellcolor{gray!15}-0.001 & 0.001 & 0.006 & 0.003 & 0.000 & 0.006 & -0.001 \\
 & Stat.\ parity & 0.000 & \cellcolor{gray!15}\textbf{-0.018}$^{*}$ & -0.029 & -0.023 & \textbf{-0.012}$^{*}$ & 0.018 & \textbf{0.008}$^{*}$ \\
 & Equal opp. & 0.000 & \textbf{-0.012}$^{*}$ & \cellcolor{gray!15}-0.026 & -0.018 & \textbf{-0.007}$^{*}$ & 0.015 & \textbf{0.006}$^{*}$ \\
 & Eq.\ odds & 0.000 & \textbf{-0.016}$^{*}$ & -0.028 & \cellcolor{gray!15}-0.021 & \textbf{-0.011}$^{*}$ & 0.017 & \textbf{0.007}$^{*}$ \\
 & FPR diff. & 0.000 & \textbf{-0.016}$^{*}$ & -0.027 & -0.021 & \cellcolor{gray!15}\textbf{-0.011}$^{*}$ & 0.017 & \textbf{0.007}$^{*}$ \\
 & Prec.\ diff. & -0.001 & \textbf{0.012}$^{*}$ & 0.035 & 0.026 & \textbf{0.008}$^{*}$ & \cellcolor{gray!15}-0.001 & \textbf{-0.006}$^{*}$ \\
 & NPV diff. & -0.001 & \textbf{0.017}$^{*}$ & \textbf{0.042}$^{*}$ & 0.033 & \textbf{0.011}$^{*}$ & 0.000 & \cellcolor{gray!15}\textbf{-0.009}$^{*}$ \\
\midrule
HMDA & Full forest & 0.037 & 0.049 & 0.006 & 0.024 & 0.023 & 0.060 & 0.084 \\
 & Acc.\ diff. & \cellcolor{gray!15}-0.001 & 0.001 & 0.000 & 0.001 & 0.002 & 0.000 & 0.004 \\
 & Stat.\ parity & -0.001 & \cellcolor{gray!15}0.001 & 0.000 & 0.000 & 0.000 & -0.001 & 0.004 \\
 & Equal opp. & -0.001 & 0.000 & \cellcolor{gray!15}0.000 & 0.000 & 0.000 & -0.001 & 0.006 \\
 & Eq.\ odds & -0.002 & 0.000 & 0.000 & \cellcolor{gray!15}0.000 & 0.000 & -0.001 & 0.007 \\
 & FPR diff. & -0.001 & 0.000 & 0.001 & 0.001 & \cellcolor{gray!15}0.000 & 0.000 & 0.005 \\
 & Prec.\ diff. & -0.002 & 0.001 & 0.000 & 0.002 & 0.002 & \cellcolor{gray!15}-0.001 & 0.006 \\
 & NPV diff. & -0.002 & 0.001 & 0.001 & 0.000 & 0.000 & -0.001 & \cellcolor{gray!15}0.006 \\
\midrule
LSAC & Full forest & 0.222 & 0.284 & 0.168 & 0.419 & 0.419 & 0.199 & 0.102 \\
 & Acc.\ diff. & \cellcolor{gray!15}0.002 & 0.018 & 0.018 & 0.004 & 0.004 & -0.004 & 0.012 \\
 & Stat.\ parity & 0.010 & \cellcolor{gray!15}\textbf{-0.067}$^{*}$ & \textbf{-0.046}$^{*}$ & -0.099 & -0.099 & 0.026 & 0.017 \\
 & Equal opp. & 0.008 & \textbf{-0.060}$^{*}$ & \cellcolor{gray!15}\textbf{-0.041}$^{*}$ & -0.089 & -0.089 & 0.023 & 0.019 \\
 & Eq.\ odds & 0.008 & \textbf{-0.060}$^{*}$ & -0.042 & \cellcolor{gray!15}\textbf{-0.094}$^{*}$ & -0.094 & 0.023 & 0.024 \\
 & FPR diff. & 0.008 & \textbf{-0.060}$^{*}$ & -0.042 & -0.094 & \cellcolor{gray!15}\textbf{-0.094}$^{*}$ & 0.023 & 0.024 \\
 & Prec.\ diff. & 0.003 & 0.057 & 0.050 & 0.047 & 0.047 & \cellcolor{gray!15}-0.016 & 0.001 \\
 & NPV diff. & 0.005 & 0.023 & 0.024 & 0.013 & 0.013 & -0.003 & \cellcolor{gray!15}-0.003 \\
\midrule
TCRED & Full forest & 0.026 & 0.023 & 0.024 & 0.026 & 0.011 & 0.026 & 0.026 \\
 & Acc.\ diff. & \cellcolor{gray!15}0.000 & 0.001 & 0.001 & 0.001 & 0.001 & 0.000 & 0.000 \\
 & Stat.\ parity & 0.003 & \cellcolor{gray!15}-0.004 & -0.004 & -0.004 & -0.001 & 0.000 & 0.003 \\
 & Equal opp. & 0.002 & -0.003 & \cellcolor{gray!15}-0.002 & -0.002 & -0.001 & 0.002 & 0.002 \\
 & Eq.\ odds & 0.003 & -0.004 & -0.003 & \cellcolor{gray!15}-0.004 & -0.001 & 0.000 & 0.003 \\
 & FPR diff. & 0.003 & -0.003 & -0.003 & -0.004 & \cellcolor{gray!15}0.000 & 0.000 & 0.002 \\
 & Prec.\ diff. & 0.001 & -0.001 & 0.001 & 0.000 & -0.001 & \cellcolor{gray!15}0.001 & 0.001 \\
 & NPV diff. & 0.000 & 0.002 & 0.002 & 0.002 & 0.002 & 0.000 & \cellcolor{gray!15}-0.001 \\
\bottomrule
\end{tabular}
\end{adjustbox}
\end{table}

\begin{table}[htbp]
\centering
\small
\caption{The reductions approach of Agarwal et al. (2018), \texttt{fairlearn} exponentiated gradient, against the set of forests that one FairFront run offers for the same measure, on the same tuned forest and splits (accuracy objective, means over 150 splits; exploratory). Det.: deterministic version (positive when the probability of a positive is at least 0.5); Rand.: the randomised model that the method returns. Constraint bound 0.01 (the \texttt{fairlearn} default), at most 50 iterations. Fitted: forests fitted by the reductions approach for one model. Set: distinct forests in FairFront's set (Fronts~1, 1--2 and 1--3, Top~10\%, 30\% and 50\%; the full forest is not counted), from one run with no further fitting. Acc.\ and viol.: accuracy and targeted violation of the full forest and of the reductions model. Dominated: share of splits where a forest in the set is strictly better than the reductions model (at least as accurate and as fair, and better on one); Fairer: share where the reductions model is fairer than every forest in the set; Between: the rest. Red.\ $>$ full: share of splits where the reductions model strictly dominates the full forest.}
\label{tab:fairlearn}
\begin{adjustbox}{max width=\textwidth}
\begin{tabular}{lllrrrrrrrrrr}
\toprule
Dataset & Fairness measure & Version & Fitted & Set & Full acc. & Full viol. & Red.\ acc. & Red.\ viol. & Dominated & Fairer & Between & Red.\ $>$ full \\
\midrule
COMPAS & Accuracy diff. & Det. & 9.8 & 4.9 & 0.740 & 0.046 & 0.737 & 0.034 & 0.41 & 0.44 & 0.15 & 0.25 \\
 &  & Rand. & 9.8 & 4.9 & 0.740 & 0.046 & 0.737 & 0.035 & 0.41 & 0.39 & 0.20 & 0.25 \\
 & Statistical parity & Det. & 13.1 & 5.4 & 0.740 & 0.235 & 0.633 & 0.080 & 0.00 & 1.00 & 0.00 & 0.00 \\
 &  & Rand. & 13.1 & 5.4 & 0.740 & 0.235 & 0.631 & 0.075 & 0.00 & 1.00 & 0.00 & 0.00 \\
 & Equal opportunity & Det. & 13.4 & 5.3 & 0.740 & 0.142 & 0.709 & 0.088 & 0.19 & 0.81 & 0.00 & 0.00 \\
 &  & Rand. & 13.4 & 5.3 & 0.740 & 0.142 & 0.707 & 0.083 & 0.06 & 0.94 & 0.00 & 0.00 \\
 & Equalised odds & Det. & 19.1 & 5.2 & 0.740 & 0.147 & 0.691 & 0.097 & 0.15 & 0.85 & 0.00 & 0.00 \\
 &  & Rand. & 19.1 & 5.2 & 0.740 & 0.147 & 0.686 & 0.088 & 0.05 & 0.95 & 0.00 & 0.00 \\
 & FPR diff. & Det. & 11.9 & 5.3 & 0.740 & 0.103 & 0.715 & 0.052 & 0.11 & 0.89 & 0.01 & 0.03 \\
 &  & Rand. & 11.9 & 5.3 & 0.740 & 0.103 & 0.714 & 0.053 & 0.04 & 0.96 & 0.00 & 0.00 \\
\midrule
Adult & Accuracy diff. & Det. & 10.7 & 5.9 & 0.858 & 0.107 & 0.857 & 0.104 & 0.43 & 0.43 & 0.14 & 0.23 \\
 &  & Rand. & 10.7 & 5.9 & 0.858 & 0.107 & 0.836 & 0.045 & 0.00 & 1.00 & 0.00 & 0.00 \\
 & Statistical parity & Det. & 11.6 & 5.9 & 0.858 & 0.159 & 0.845 & 0.033 & 0.00 & 1.00 & 0.00 & 0.00 \\
 &  & Rand. & 11.6 & 5.9 & 0.858 & 0.159 & 0.842 & 0.019 & 0.00 & 1.00 & 0.00 & 0.00 \\
 & Equal opportunity & Det. & 11.5 & 5.9 & 0.858 & 0.057 & 0.858 & 0.045 & 0.51 & 0.17 & 0.33 & 0.40 \\
 &  & Rand. & 11.5 & 5.9 & 0.858 & 0.057 & 0.858 & 0.038 & 0.55 & 0.16 & 0.29 & 0.46 \\
 & Equalised odds & Det. & 12.1 & 5.9 & 0.858 & 0.069 & 0.857 & 0.062 & 0.59 & 0.13 & 0.27 & 0.33 \\
 &  & Rand. & 12.1 & 5.9 & 0.858 & 0.069 & 0.853 & 0.036 & 0.21 & 0.79 & 0.00 & 0.00 \\
 & FPR diff. & Det. & 9.5 & 5.9 & 0.858 & 0.054 & 0.857 & 0.040 & 0.46 & 0.29 & 0.25 & 0.41 \\
 &  & Rand. & 9.5 & 5.9 & 0.858 & 0.054 & 0.855 & 0.024 & 0.00 & 1.00 & 0.00 & 0.03 \\
\midrule
HMDA & Accuracy diff. & Det. & 4.2 & 5.8 & 0.871 & 0.037 & 0.871 & 0.037 & 0.47 & 0.09 & 0.43 & 0.17 \\
 &  & Rand. & 4.2 & 5.8 & 0.871 & 0.037 & 0.871 & 0.038 & 0.51 & 0.09 & 0.39 & 0.15 \\
 & Statistical parity & Det. & 5.2 & 5.9 & 0.871 & 0.049 & 0.866 & 0.039 & 0.29 & 0.39 & 0.33 & 0.15 \\
 &  & Rand. & 5.2 & 5.9 & 0.871 & 0.049 & 0.864 & 0.038 & 0.15 & 0.73 & 0.12 & 0.01 \\
 & Equal opportunity & Det. & 2.9 & 5.9 & 0.871 & 0.006 & 0.871 & 0.006 & 0.34 & 0.16 & 0.50 & 0.27 \\
 &  & Rand. & 2.9 & 5.9 & 0.871 & 0.006 & 0.871 & 0.006 & 0.33 & 0.17 & 0.50 & 0.24 \\
 & Equalised odds & Det. & 3.4 & 5.9 & 0.871 & 0.024 & 0.871 & 0.024 & 0.34 & 0.19 & 0.47 & 0.07 \\
 &  & Rand. & 3.4 & 5.9 & 0.871 & 0.024 & 0.871 & 0.024 & 0.35 & 0.20 & 0.45 & 0.12 \\
 & FPR diff. & Det. & 3.4 & 5.9 & 0.871 & 0.023 & 0.871 & 0.023 & 0.39 & 0.15 & 0.46 & 0.22 \\
 &  & Rand. & 3.4 & 5.9 & 0.871 & 0.023 & 0.871 & 0.022 & 0.41 & 0.15 & 0.45 & 0.25 \\
\midrule
LSAC & Accuracy diff. & Det. & 8.0 & 5.9 & 0.908 & 0.222 & 0.889 & 0.203 & 0.44 & 0.43 & 0.13 & 0.35 \\
 &  & Rand. & 8.0 & 5.9 & 0.908 & 0.222 & 0.850 & 0.159 & 0.19 & 0.75 & 0.06 & 0.11 \\
 & Statistical parity & Det. & 5.8 & 6.0 & 0.908 & 0.284 & 0.901 & 0.014 & 0.00 & 1.00 & 0.00 & 0.00 \\
 &  & Rand. & 5.8 & 6.0 & 0.908 & 0.284 & 0.901 & 0.015 & 0.00 & 1.00 & 0.00 & 0.00 \\
 & Equal opportunity & Det. & 6.3 & 5.9 & 0.908 & 0.168 & 0.904 & 0.037 & 0.02 & 0.95 & 0.03 & 0.11 \\
 &  & Rand. & 6.3 & 5.9 & 0.908 & 0.168 & 0.904 & 0.046 & 0.03 & 0.97 & 0.00 & 0.09 \\
 & Equalised odds & Det. & 8.2 & 5.9 & 0.908 & 0.419 & 0.901 & 0.085 & 0.00 & 1.00 & 0.00 & 0.06 \\
 &  & Rand. & 8.2 & 5.9 & 0.908 & 0.419 & 0.901 & 0.052 & 0.00 & 1.00 & 0.00 & 0.01 \\
 & FPR diff. & Det. & 6.5 & 5.9 & 0.908 & 0.419 & 0.903 & 0.064 & 0.01 & 0.97 & 0.02 & 0.05 \\
 &  & Rand. & 6.5 & 5.9 & 0.908 & 0.419 & 0.903 & 0.060 & 0.00 & 1.00 & 0.00 & 0.04 \\
\midrule
TCRED & Accuracy diff. & Det. & 6.9 & 5.7 & 0.820 & 0.026 & 0.819 & 0.026 & 0.65 & 0.18 & 0.17 & 0.15 \\
 &  & Rand. & 6.9 & 5.7 & 0.820 & 0.026 & 0.819 & 0.026 & 0.68 & 0.20 & 0.12 & 0.07 \\
 & Statistical parity & Det. & 8.1 & 5.9 & 0.820 & 0.023 & 0.820 & 0.020 & 0.52 & 0.16 & 0.32 & 0.29 \\
 &  & Rand. & 8.1 & 5.9 & 0.820 & 0.023 & 0.820 & 0.020 & 0.53 & 0.17 & 0.30 & 0.26 \\
 & Equal opportunity & Det. & 7.1 & 5.8 & 0.820 & 0.024 & 0.821 & 0.023 & 0.45 & 0.21 & 0.34 & 0.29 \\
 &  & Rand. & 7.1 & 5.8 & 0.820 & 0.024 & 0.820 & 0.023 & 0.45 & 0.20 & 0.35 & 0.29 \\
 & Equalised odds & Det. & 6.7 & 5.8 & 0.820 & 0.026 & 0.820 & 0.025 & 0.52 & 0.16 & 0.32 & 0.27 \\
 &  & Rand. & 6.7 & 5.8 & 0.820 & 0.026 & 0.820 & 0.025 & 0.51 & 0.17 & 0.32 & 0.26 \\
 & FPR diff. & Det. & 4.3 & 5.8 & 0.820 & 0.011 & 0.820 & 0.011 & 0.49 & 0.16 & 0.35 & 0.28 \\
 &  & Rand. & 4.3 & 5.8 & 0.820 & 0.011 & 0.820 & 0.011 & 0.49 & 0.16 & 0.35 & 0.28 \\
\bottomrule
\end{tabular}
\end{adjustbox}
\end{table}

\begin{table}[htbp]
\centering
\small
\caption{Front~1 against same-size controls on the tuned forest (accuracy objective, means over 150 splits): the same number of trees with the best accuracy score (Most acc.), with the best fairness score (Fairest) and drawn at random (Random, mean of 100 draws per split). Violation: targeted fairness violation on the test rows. Cost: full-forest accuracy minus the accuracy of the forest, in accuracy points.}
\label{tab:controls}
\begin{adjustbox}{max width=\textwidth}
\begin{tabular}{llrrrrrrrrr}
\toprule
Dataset & Fairness measure & \multicolumn{5}{c}{Violation} & \multicolumn{4}{c}{Accuracy cost (points)} \\ & & Full & Front~1 & Most acc. & Fairest & Random & Front~1 & Most acc. & Fairest & Random \\
\midrule
COMPAS & Accuracy diff. & 0.046 & 0.038 & 0.048 & 0.034 & 0.047 & 0.2 & 0.1 & 0.5 & 0.3 \\
 & Statistical parity & 0.235 & 0.224 & 0.234 & 0.203 & 0.234 & 0.4 & 0.0 & 1.8 & 0.2 \\
 & Equal opportunity & 0.142 & 0.137 & 0.139 & 0.120 & 0.141 & 0.4 & 0.1 & 1.9 & 0.2 \\
 & Equalised odds & 0.147 & 0.144 & 0.145 & 0.130 & 0.147 & 0.3 & 0.1 & 1.9 & 0.2 \\
 & FPR diff. & 0.103 & 0.094 & 0.105 & 0.084 & 0.105 & 0.3 & 0.0 & 1.2 & 0.2 \\
 & Precision diff. & 0.159 & 0.158 & 0.156 & 0.158 & 0.160 & 0.2 & 0.0 & 1.2 & 0.4 \\
 & NPV diff. & 0.167 & 0.163 & 0.169 & 0.157 & 0.171 & 0.1 & 0.1 & 0.3 & 0.5 \\
\midrule
Adult & Accuracy diff. & 0.107 & 0.107 & 0.108 & 0.107 & 0.110 & 0.8 & 0.6 & 0.9 & 1.0 \\
 & Statistical parity & 0.159 & 0.140 & 0.162 & 0.129 & 0.163 & 0.4 & 0.3 & 0.5 & 0.5 \\
 & Equal opportunity & 0.057 & 0.033 & 0.062 & 0.028 & 0.067 & 0.4 & 0.3 & 0.5 & 0.6 \\
 & Equalised odds & 0.069 & 0.051 & 0.074 & 0.043 & 0.078 & 0.5 & 0.4 & 0.6 & 0.7 \\
 & FPR diff. & 0.054 & 0.046 & 0.059 & 0.037 & 0.061 & 0.4 & 0.4 & 0.6 & 0.6 \\
 & Precision diff. & 0.028 & 0.027 & 0.035 & 0.028 & 0.039 & 0.5 & 0.4 & 0.7 & 0.7 \\
 & NPV diff. & 0.109 & 0.098 & 0.107 & 0.092 & 0.109 & 0.6 & 0.4 & 0.8 & 0.7 \\
\midrule
HMDA & Accuracy diff. & 0.037 & 0.032 & 0.033 & 0.033 & 0.034 & 1.9 & 1.9 & 2.1 & 2.2 \\
 & Statistical parity & 0.049 & 0.049 & 0.048 & 0.046 & 0.048 & 1.8 & 1.7 & 2.1 & 2.0 \\
 & Equal opportunity & 0.006 & 0.009 & 0.008 & 0.009 & 0.008 & 1.9 & 1.7 & 2.0 & 2.1 \\
 & Equalised odds & 0.024 & 0.026 & 0.027 & 0.026 & 0.027 & 1.8 & 1.7 & 2.1 & 2.1 \\
 & FPR diff. & 0.023 & 0.025 & 0.026 & 0.025 & 0.026 & 1.8 & 1.7 & 2.0 & 2.0 \\
 & Precision diff. & 0.060 & 0.059 & 0.059 & 0.060 & 0.060 & 2.0 & 1.9 & 2.2 & 2.3 \\
 & NPV diff. & 0.084 & 0.111 & 0.110 & 0.111 & 0.112 & 2.1 & 2.0 & 2.3 & 2.4 \\
\midrule
LSAC & Accuracy diff. & 0.222 & 0.235 & 0.237 & 0.233 & 0.241 & 0.5 & 0.5 & 0.5 & 0.6 \\
 & Statistical parity & 0.284 & 0.206 & 0.294 & 0.158 & 0.281 & 0.2 & 0.2 & 0.3 & 0.2 \\
 & Equal opportunity & 0.168 & 0.127 & 0.185 & 0.094 & 0.178 & 0.3 & 0.2 & 0.4 & 0.3 \\
 & Equalised odds & 0.419 & 0.282 & 0.403 & 0.219 & 0.387 & 0.3 & 0.2 & 0.4 & 0.2 \\
 & FPR diff. & 0.419 & 0.282 & 0.403 & 0.219 & 0.387 & 0.3 & 0.2 & 0.4 & 0.2 \\
 & Precision diff. & 0.199 & 0.187 & 0.204 & 0.173 & 0.211 & 0.3 & 0.3 & 0.4 & 0.4 \\
 & NPV diff. & 0.102 & 0.126 & 0.127 & 0.122 & 0.140 & 0.3 & 0.3 & 0.4 & 0.4 \\
\midrule
TCRED & Accuracy diff. & 0.026 & 0.026 & 0.027 & 0.026 & 0.027 & 0.1 & 0.1 & 0.7 & 0.3 \\
 & Statistical parity & 0.023 & 0.019 & 0.022 & 0.016 & 0.022 & 0.1 & 0.1 & 0.9 & 0.3 \\
 & Equal opportunity & 0.024 & 0.022 & 0.022 & 0.022 & 0.024 & 0.1 & 0.1 & 0.3 & 0.4 \\
 & Equalised odds & 0.026 & 0.022 & 0.025 & 0.022 & 0.026 & 0.1 & 0.1 & 0.5 & 0.3 \\
 & FPR diff. & 0.011 & 0.010 & 0.011 & 0.009 & 0.011 & 0.2 & 0.1 & 1.0 & 0.3 \\
 & Precision diff. & 0.026 & 0.029 & 0.026 & 0.030 & 0.027 & 0.1 & 0.1 & 0.4 & 0.5 \\
 & NPV diff. & 0.026 & 0.025 & 0.027 & 0.024 & 0.026 & 0.2 & 0.1 & 0.6 & 0.3 \\
\bottomrule
\end{tabular}
\end{adjustbox}
\end{table}

\begin{table}[htbp]
\centering
\small
\caption{Replication of the main comparison across the five base seeds (Front~1, tuned forest, accuracy objective, 30 splits per seed). $\Delta$: Front~1 minus the comparison, over all 150 splits ($^{*}$: significant after Holm correction, as in Table~6 of the paper). Seeds: number of the 5 seeds with a negative mean difference (Front~1 fairer). Range: smallest and largest mean difference over the seeds.}
\label{tab:seeds}
\begin{adjustbox}{max width=\textwidth}
\begin{tabular}{llrrrrrr}
\toprule
Dataset & Fairness measure & $\Delta$ vs full & Seeds & Range & $\Delta$ vs random & Seeds & Range \\
\midrule
COMPAS & Accuracy diff. & -0.008 & 5 & -0.010 to -0.006 & -0.009 & 5 & -0.011 to -0.008 \\
 & Statistical parity & -0.011 & 5 & -0.016 to -0.007 & -0.010 & 5 & -0.014 to -0.007 \\
 & Equal opportunity & -0.005 & 4 & -0.010 to 0.000 & -0.004 & 4 & -0.007 to 0.001 \\
 & Equalised odds & -0.004 & 4 & -0.007 to 0.003 & -0.003 & 4 & -0.006 to 0.003 \\
 & FPR diff. & -0.009 & 5 & -0.013 to -0.006 & -0.011 & 5 & -0.013 to -0.009 \\
 & Precision diff. & -0.001 & 3 & -0.003 to 0.001 & -0.002 & 5 & -0.004 to -0.001 \\
 & NPV diff. & -0.004 & 4 & -0.008 to 0.000 & -0.008 & 5 & -0.012 to -0.005 \\
\midrule
Adult & Accuracy diff. & 0.000 & 2 & -0.000 to 0.001 & -0.002 & 5 & -0.003 to -0.001 \\
 & Statistical parity & -0.019$^{*}$ & 5 & -0.020 to -0.018 & -0.023$^{*}$ & 5 & -0.024 to -0.022 \\
 & Equal opportunity & -0.024 & 5 & -0.031 to -0.014 & -0.034 & 5 & -0.041 to -0.026 \\
 & Equalised odds & -0.017 & 5 & -0.020 to -0.015 & -0.027$^{*}$ & 5 & -0.029 to -0.024 \\
 & FPR diff. & -0.009 & 5 & -0.010 to -0.007 & -0.015$^{*}$ & 5 & -0.016 to -0.014 \\
 & Precision diff. & -0.001 & 3 & -0.004 to 0.004 & -0.012 & 5 & -0.015 to -0.007 \\
 & NPV diff. & -0.011$^{*}$ & 5 & -0.012 to -0.009 & -0.011$^{*}$ & 5 & -0.011 to -0.009 \\
\midrule
HMDA & Accuracy diff. & -0.005 & 5 & -0.008 to -0.003 & -0.001 & 4 & -0.004 to 0.001 \\
 & Statistical parity & 0.000 & 2 & -0.003 to 0.002 & 0.000 & 1 & -0.001 to 0.002 \\
 & Equal opportunity & 0.003 & 0 & 0.001 to 0.004 & 0.001 & 0 & 0.000 to 0.002 \\
 & Equalised odds & 0.003 & 1 & -0.001 to 0.005 & -0.001 & 4 & -0.002 to 0.002 \\
 & FPR diff. & 0.002 & 2 & -0.003 to 0.005 & -0.001 & 3 & -0.004 to 0.002 \\
 & Precision diff. & -0.001 & 4 & -0.003 to 0.000 & -0.001 & 5 & -0.003 to -0.000 \\
 & NPV diff. & 0.027 & 0 & 0.019 to 0.035 & -0.000 & 3 & -0.004 to 0.004 \\
\midrule
LSAC & Accuracy diff. & 0.013 & 0 & 0.008 to 0.017 & -0.006 & 4 & -0.016 to 0.002 \\
 & Statistical parity & -0.078$^{*}$ & 5 & -0.083 to -0.071 & -0.076$^{*}$ & 5 & -0.079 to -0.073 \\
 & Equal opportunity & -0.040 & 5 & -0.047 to -0.032 & -0.051$^{*}$ & 5 & -0.055 to -0.041 \\
 & Equalised odds & -0.137$^{*}$ & 5 & -0.151 to -0.131 & -0.104$^{*}$ & 5 & -0.109 to -0.099 \\
 & FPR diff. & -0.137$^{*}$ & 5 & -0.151 to -0.131 & -0.104$^{*}$ & 5 & -0.109 to -0.099 \\
 & Precision diff. & -0.012 & 5 & -0.020 to -0.003 & -0.024 & 5 & -0.030 to -0.017 \\
 & NPV diff. & 0.024 & 1 & -0.001 to 0.043 & -0.014 & 5 & -0.021 to -0.002 \\
\midrule
TCRED & Accuracy diff. & 0.000 & 2 & -0.000 to 0.001 & -0.001 & 4 & -0.001 to 0.000 \\
 & Statistical parity & -0.004 & 5 & -0.005 to -0.004 & -0.004 & 5 & -0.004 to -0.003 \\
 & Equal opportunity & -0.002 & 5 & -0.006 to -0.000 & -0.002 & 4 & -0.004 to 0.000 \\
 & Equalised odds & -0.003 & 5 & -0.008 to -0.001 & -0.004 & 5 & -0.007 to -0.001 \\
 & FPR diff. & -0.001 & 5 & -0.002 to -0.000 & -0.001 & 5 & -0.001 to -0.001 \\
 & Precision diff. & 0.002 & 1 & -0.001 to 0.005 & 0.001 & 1 & -0.002 to 0.003 \\
 & NPV diff. & -0.001 & 5 & -0.001 to -0.001 & -0.002 & 5 & -0.002 to -0.001 \\
\bottomrule
\end{tabular}
\end{adjustbox}
\end{table}

\begin{table}[htbp]
\centering
\small
\caption{Further comparisons of Section~5.8 of the paper, against Front~1 on the same tuned forests and splits (accuracy objective; exploratory). Weighted score: trees ranked by $(1-w)\,a_k - w\,f_k$ on scaled scores, as many trees as Front~1. Greedy selection: forward selection of the subset with the best training accuracy minus $\lambda$ times its training violation, as many trees as Front~1. Deterministic thresholds: one threshold per group on the vote share, chosen on out-of-bag vote shares for the highest accuracy with a violation of at most $\varepsilon$ (cells where no pair of thresholds meets $\varepsilon$ are left out). $\Delta$ viol.\ and $\Delta$ acc.: mean over the cells of the method minus Front~1 (accuracy in points). Fairer, less fair: cells significantly fairer or less fair than Front~1 (corrected resampled $t$-test, Holm over the cells of each row).}
\label{tab:extra}
\begin{adjustbox}{max width=\textwidth}
\begin{tabular}{lrrrrr}
\toprule
Method & Cells & $\Delta$ viol. & $\Delta$ acc. & Fairer & Less fair \\
\midrule
Weighted score, $w=0$ & 35 & 0.0160 & 0.11 & 0 & 4 \\
Weighted score, $w=0.1$ & 35 & 0.0131 & 0.10 & 0 & 2 \\
Weighted score, $w=0.2$ & 35 & 0.0109 & 0.09 & 0 & 1 \\
Weighted score, $w=0.3$ & 35 & 0.0074 & 0.07 & 0 & 0 \\
Weighted score, $w=0.4$ & 35 & 0.0040 & 0.04 & 0 & 0 \\
Weighted score, $w=0.5$ & 35 & -0.0006 & 0.01 & 0 & 0 \\
Weighted score, $w=0.6$ & 35 & -0.0051 & -0.07 & 0 & 0 \\
Weighted score, $w=0.7$ & 35 & -0.0076 & -0.14 & 0 & 0 \\
Weighted score, $w=0.8$ & 35 & -0.0089 & -0.21 & 0 & 0 \\
Weighted score, $w=0.9$ & 35 & -0.0095 & -0.29 & 1 & 0 \\
Weighted score, $w=1$ & 35 & -0.0098 & -0.37 & 0 & 0 \\
\midrule
Greedy selection, $\lambda=1$ & 35 & -0.0062 & -0.18 & 0 & 0 \\
Greedy selection, $\lambda=3$ & 35 & -0.0073 & -0.31 & 0 & 0 \\
\midrule
Deterministic thresholds, $\varepsilon=0$ & 30 & -0.0890 & -16.02 & 21 & 0 \\
Deterministic thresholds, $\varepsilon=0.01$ & 34 & -0.0665 & -0.67 & 20 & 0 \\
Deterministic thresholds, $\varepsilon=0.02$ & 34 & -0.0618 & -0.22 & 18 & 0 \\
Deterministic thresholds, $\varepsilon=0.03$ & 34 & -0.0570 & 0.06 & 18 & 0 \\
Deterministic thresholds, $\varepsilon=0.05$ & 34 & -0.0476 & 0.32 & 15 & 0 \\
Deterministic thresholds, $\varepsilon=0.075$ & 34 & -0.0366 & 0.44 & 13 & 1 \\
Deterministic thresholds, $\varepsilon=0.1$ & 34 & -0.0261 & 0.54 & 9 & 1 \\
Deterministic thresholds, $\varepsilon=0.15$ & 34 & -0.0113 & 0.61 & 7 & 1 \\
Deterministic thresholds, $\varepsilon=0.2$ & 35 & -0.0007 & 0.62 & 1 & 1 \\
Deterministic thresholds, $\varepsilon=1$ & 35 & 0.0338 & 0.69 & 2 & 7 \\
\bottomrule
\end{tabular}
\end{adjustbox}
\end{table}

\begin{table}[htbp]
\centering
\small
\caption{Agreement between training and held-out tree scores and the gain of Front~1, over 5 datasets, 8 tree settings and 7 measures (280 cases; means over 150 splits; exploratory). The test rows of each split are divided into two halves: agreement is the rank correlation, over the 200 trees, between the violation of each tree on the training rows and on half A; the change is that of Front~1 against the full forest and against random subsets of the same size on half B (negative is fairer).}
\label{tab:agreement}
\begin{adjustbox}{max width=\textwidth}
\begin{tabular}{lrrrr}
\toprule
Agreement (half A) & Cases & Front~1 fairer than full & Mean change vs full & Mean change vs random \\
\midrule
$\le 0.1$ & 76 & 30 & 0.003 & -0.001 \\
0.1 to 0.3 & 64 & 48 & -0.007 & -0.007 \\
0.3 to 0.6 & 50 & 44 & -0.023 & -0.021 \\
$> 0.6$ & 90 & 89 & -0.051 & -0.055 \\
\bottomrule
\end{tabular}
\end{adjustbox}
\end{table}

\begin{table}[htbp]
\centering
\small
\caption{Mean number of trees in Front~1, out of 200, by tree setting and dataset (accuracy objective, trees scored on training rows, mean over the 7 measures and 150 splits).}
\label{tab:frontsize}
\begin{adjustbox}{max width=\textwidth}
\begin{tabular}{lrrrrr}
\toprule
Tree setting & COMPAS & Adult & HMDA & LSAC & TCRED \\
\midrule
No limit & 7.2 & 5.2 & 5.6 & 5.1 & 5.8 \\
Leaf 5 & 7.5 & 5.6 & 5.7 & 5.5 & 5.8 \\
Leaf 25 & 9.2 & 5.7 & 6.1 & 6.0 & 5.8 \\
Leaf 100 & 12.8 & 6.0 & 6.6 & 7.2 & 6.6 \\
Depth 3 & 18.9 & 12.9 & 15.0 & 19.5 & 9.0 \\
Depth 5 & 12.6 & 8.4 & 8.3 & 7.8 & 7.7 \\
Depth 10 & 7.5 & 5.9 & 6.3 & 5.8 & 5.9 \\
Depth 5, leaf 5 & 12.6 & 8.4 & 8.3 & 7.7 & 7.6 \\
\bottomrule
\end{tabular}
\end{adjustbox}
\end{table}

\section{Effect of the forest size\label{supp:size}}

\begin{figure}[ht]
\centering
\includegraphics[width=0.95\textwidth]{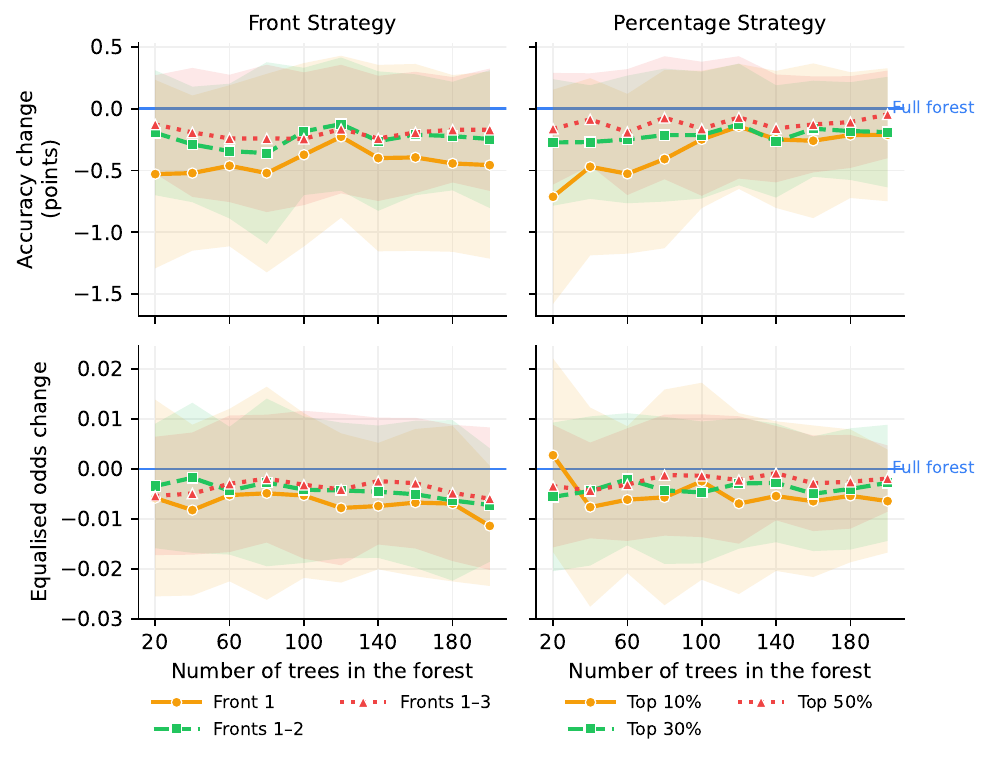}
\caption{Change from the full forest of the same split for the Front Strategy (left) and the Percentage Strategy (right), against the number of trees in the forest, on COMPAS (accuracy objective, equalised odds, 30 splits). Top: accuracy change in points. Bottom: change in equalised odds violation; below zero is fairer. Lines are means and bands are 95\% intervals from the corrected resampled $t$-test.}
\label{fig:compas_size}
\end{figure}

Figure~\ref{fig:compas_size} shows, for COMPAS with accuracy and equalised odds, how the selected forests differ from the full forest as the forest grows from 20 to 200 trees (one base seed, 30 splits, minimum leaf size 5). Each line is the mean change over the 30 splits, and the bands are 95\% intervals from the corrected resampled $t$-test used in the main comparison of the paper.

All six rules lose some accuracy, less than one point at every forest size, and all of them have a slightly lower equalised odds violation than the full forest at almost every size. With 200 trees, for example, the violation of Front~1 is 0.140 against 0.151 for the full forest, and that of Top~10\% is 0.145. The rules that keep fewer trees, Front~1 and Top~10\%, give up more accuracy and usually reduce the violation more, and the size of the forest changes this order little. None of the intervals excludes zero, so on COMPAS these differences cannot be separated from the variation between splits, which agrees with the main comparison, in which no COMPAS cell is significant.

\section*{Highlights}
\begin{itemize}
  \item A trained random forest already holds many alternative models: its trees
  \item Pareto fronts of the trees give a set of forests to choose from after training
  \item Any group fairness measure, no retraining, no sensitive attribute to predict
  \item On Adult and LSAC, violations fell by up to a third for under one accuracy point
  \item Whether selection will help can be checked on held-out data before use
\end{itemize}